\documentclass{article}

\usepackage{arxiv}

\usepackage[utf8]{inputenc}
\usepackage[T1]{fontenc}
\usepackage{hyperref}
\usepackage{url}
\usepackage{nicefrac}
\usepackage{lipsum}
\usepackage{natbib}
\usepackage{doi}
\usepackage{amsmath,amssymb,amsfonts,amsthm}
\usepackage{graphicx,booktabs,array,mathtools}
\usepackage{algorithm,algorithmic}
\usepackage{microtype}
\usepackage{cleveref}

\newcommand{\wT}[1]{w^{\rm TME}_{#1}}
\newcommand{\Chat}{\widehat{\mathcal C}}
\newcommand{\Chatk}{\widehat{\mathcal C}_k}
\newcommand{\ndist}{\operatorname{ndist}}
\newcommand{\R}{\mathbb R}
\newcommand{\E}{\mathbb E}
\newcommand{\Prob}{\mathbb P}
\newcommand{\ind}{\mathbf 1}
\newcommand{\Sph}{\mathbb S}
\newcommand{\Sc}{\mathcal S}
\newcommand{\SNR}{\kappa_1}
\newcommand{\norm}[1]{\lVert #1\rVert}
\newcommand{\abs}[1]{\lvert #1\rvert}
\newcommand{\tr}{\operatorname{tr}}
\newcommand{\diag}{\operatorname{diag}}
\newcommand{\TTE}{\textnormal{TTE}}
\newcommand{\TTEw}{\textnormal{TTE-w}}
\newcommand{\UL}{U_{L_*}}
\newcommand{\ULp}{U_{L_*^\perp}}
\newcommand{\dS}{\delta_{\rm S}}
\newcommand{\Perm}{\mathcal P}
\newcommand{\Align}{\mathcal A}
\newcommand{\Ain}{\mathcal A_{\rm in}}
\newcommand{\Aout}{\mathcal A_{\rm out}}
\newcommand{\lampar}{\lambda_{\parallel}}
\newcommand{\lamperp}{\lambda_{\perp}}
\newcommand{\nFP}{n_{\rm FP}}
\newcommand{\nFN}{n_{\rm FN}}
\newcommand{\fFP}{f_{\rm FP}}
\newcommand{\fFN}{f_{\rm FN}}
\newcommand{\fin}{f_{\rm in}}
\newcommand{\fsel}{f_{\rm sel}}
\newcommand{\famb}{f_{\rm amb}}
\newcommand{\Cin}{\mathcal C_{\rm in}}
\newcommand{\Cout}{\mathcal C_{\rm out}}
\newcommand{\Iin}{I_{\rm in}}
\newcommand{\Iout}{I_{\rm out}}
\newcommand{\Nin}{N_{\rm in}}
\newcommand{\Nout}{N_{\rm out}}

\newtheorem{theorem}{Theorem}[section]
\newtheorem{lemma}[theorem]{Lemma}
\newtheorem{proposition}[theorem]{Proposition}
\newtheorem{corollary}[theorem]{Corollary}
\newtheorem{definition}[theorem]{Definition}

\title{Not a Lottery but LOTTERY:\\ Locally Optimized Trimmed Tyler's Estimator for Robust Multi-View Geometry}
\renewcommand{\shorttitle}{Not a Lottery but LOTTERY}

\author{ {Archisman Bandyopadhyay}\\
	School of Mathematics\\
	University of Minnesota Twin Cities\\
	Minneapolis, MN 55455 \\
	\texttt{bandy053@umn.edu} \\
	\And
    {Teng Zhang} \\
	Department of Mathematics\\
	University of Central Florida\\
	Orlando, FL 32816 \\
	\texttt{teng.zhang@ucf.edu} \\
	\And
	{Gilad Lerman} \\
	School of Mathematics\\
	University of Minnesota Twin Cities\\
	Minneapolis, MN 55455 \\
    \texttt{lerman@umn.edu} \\
}

\date{}

\renewcommand{\undertitle}{}

\begin{document}
\maketitle

\begin{abstract}
	Estimating multi-view tensors (including fundamental matrices) from point correspondences with mismatches usually relies on random sample consensus (RANSAC). We propose LOTTERY, a global and deterministic alternative that uses all correspondences at once, combining a trimmed Tyler’s estimator (TTE) with local optimization (LO). Since the tensor satisfies linear equations given by the correct correspondences, its linear estimation is robust subspace recovery from the equations’ coefficient vectors, with one twist: inliers and outliers are whole correspondences, each contributing a group of vectors. TTE iterates Tyler-weighted least squares and down-weights by a factor $\gamma<1$ the correspondences currently estimated as mismatches. With noiseless inliers and a good initialization, it provably converges to the true tensor up to scale under suitable data conditions, including inlier fractions in the known worst-case hardness regime for robust subspace recovery. The local optimization pipeline refines the camera configurations obtained for several values of $\gamma$ before selecting the best one. We demonstrate state-of-the-art performance for the fundamental matrix and the trifocal and quadrifocal tensors.
\end{abstract}


\section{Introduction}
\label{sec:intro}
Structure from motion starts by relating pairs, triplets or quadruplets of views through a multi-view tensor: the fundamental matrix, the trifocal tensor or the quadrifocal tensor \citep{Hartley_Zisserman_2004}. These have $9$, $27$ and $81$ entries respectively and are defined up to scale, and each point correspondence imposes linear equations on their entries: one epipolar equation for a pair, nine trilinearities (four independent) for a triplet, and $81$ quadrilinearities (sixteen independent) for a quadruplet. Feature matching produces many mismatches, so the tensor has to be estimated robustly, and the standard tool is RANSAC \citep{fischler1981ransac} and its descendants \citep{LO_RANSAC,raguram2013usac,barath2018gcransac,barath2020magsac}: draw minimal samples, solve for a tensor from each, and keep the one that agrees with the most correspondences. The number of samples grows quickly with the size of the minimal sample and with the fraction of mismatches, and successful estimation depends on sampling hypotheses that lead to an accurate solution. Estimation by sampling is a lottery: every minimal sample is a ticket, and the method wins only if one ticket contains no mismatch.

We develop a global alternative, which uses all correspondences at once rather than the best of many minimal samples. Each equation reads $a^\top v_*=0$, where $v_*\in\R^D$ stacks the tensor entries ($D=9$, $27$ or $81$), so the coefficient vectors $a$ of correct correspondences lie in the hyperplane $L_*=v_*^\perp$, while those of mismatches generically do not. Estimating the tensor is therefore robust subspace recovery (RSR) \citep{lerman2018overview}: $v_*$ is the unit normal of $L_*$, and without mismatches the direct linear transform finds it by least squares. RANSAC is itself an RSR method based on sampling \citep{lerman2018overview}; we follow global RSR methods. Among them, Tyler's M-estimator (TME) \citep{tyler1987}, a robust scatter matrix computed by iterative reweighting, provably recovers the hyperplane from noiseless data only in the high-inlier regime \citep{lerman2026sharp}, requiring inlier fractions of at least $8/9$, $26/27$, and $80/81$ for two, three, and four views, respectively, which real data rarely meet. Below this threshold, recovery from arbitrary data is hard in the worst case as the dimension grows \citep{hardt2013algorithms}, and exhaustive search over minimal samples, though polynomial in the number of correspondences for a fixed dimension, is far too slow; guarantees must therefore assume more, such as a good initialization. The subspace-constrained Tyler's estimator (STE) \citep{yu2024ste,lerman2026ste}, which sets the small eigenvalues of the Tyler scatter matrix to $\gamma$ times their mean, gives such guarantees and has been used for fundamental matrices in structure from motion \citep{yu2024ste}.

We present LOTTERY, a global method for two, three and four views. Its name lists its two components and purpose: Locally Optimized (LO) Trimmed Tyler's Estimator (TTE) for Robust geometrY (RY). Despite its name, LOTTERY involves no lottery: unlike RANSAC, it is deterministic and uses every correspondence at every iteration.

\textbf{TTE.} TTE is an iteratively reweighted direct linear transform, built on the ideas of STE: a factor $\gamma$ applied to Tyler's iteration, guarantees from a good initialization, and an analysis based on the same signal-to-noise ratio of the scatter matrix \citep{lerman2026ste}. It differs in what the factor is applied to, and three and four views need this difference: there the vectors come in groups, one per correspondence, and it is whole correspondences, not single vectors, that are inliers or outliers. At every iteration, TTE reads off the tensor as the eigenvector of the smallest eigenvalue of a weighted scatter matrix of the vectors, ranks the correspondences by how well their equations fit this tensor, keeps the Tyler weights of the $m$ best-ranked ones, $m$ being an estimate of the number of inliers, and multiplies the weights of all others by $\gamma\in(0,1)$. Down-weighting the mismatches enough lets the inliers dominate, and a better tensor gives a better ranking at the next iteration. This is a soft form of the trimming of least trimmed squares \citep{rousseeuw1984lms}: the worst-ranked correspondences are down-weighted and not discarded, since the ranking can be wrong, and the ranking is redone at every iteration. Grouping has been used in RSR before, for homography estimation \citep{ding2020homography}; TTE brings it to Tyler-type estimation. Both $m$ and $\gamma$ are set automatically (\Cref{sec:lottery}).

\textbf{Weights by design.} In Tyler's estimator, as in other robust estimators that iterate weighted least squares, the weights follow from a robust energy that the iteration minimizes, and the weight of a vector depends only on its own fit. The weights of TTE do not: they depend on how a correspondence ranks among all others, and they are chosen so that every iteration brings the estimate closer to the true tensor in terms of the scatter matrix SNR \eqref{eq:snr}. We show that the weights TTE aims at, full Tyler weights for the inliers and the factor $\gamma$ for the mismatches, maximize the improvement guaranteed for one iteration (\Cref{prop:oracle}), and that its ranking finds them once the estimate is accurate enough and $m$ is the number of inliers.

\textbf{Guarantees.} With noiseless inliers, TTE converges linearly to the true tensor from a sufficiently accurate initialization, provided that $\gamma$ is small enough (\Cref{thm:residual-det,thm:coordinates}). \emph{Accurate} means that all but a few mismatches are farther from the true hyperplane than a multiple of the initial error (\Cref{sec:schur}). \emph{Small} means below the dimension-scaled ratio of inliers to outliers \citep{yu2024ste,lerman2026ste}, which is $\dS=\fin/((1-\fin)(D-1))$ for a multi-view tensor with inlier fraction $\fin$, with a margin for those few mismatches. This ratio may be smaller than one, that is, the inlier fraction may be below the $(D-1)/D$ that TME requires. The guarantee assumes no model of the data and covers groups of dependent vectors, hence all three tensors. In a Gaussian model, the guarantee holds up to an explicit fraction of mismatches and when the selected fraction matches the inlier fraction (\Cref{thm:residual-prob,cor:default-init}). When $m$ is the number of inliers, the asymptotic convergence rate is at most $\gamma/\dS$ per iteration (\Cref{cor:asymptotic-rate}), as for STE \citep{lerman2026ste}. Compared with STE, which also allows $\dS<1$, our guarantee treats whole correspondences, not single points, and for Gaussian data it allows a much larger initialization angle (\Cref{sec:STE-details}).

\textbf{Local optimization.} A robust scatter matrix is not yet a camera geometry: its bottom eigenvector need not satisfy the internal constraints of a tensor \citep{Hartley_Zisserman_2004,Shashua_Wolf}, and algebraic residuals do not measure geometric error. LOTTERY runs the robust estimator for a few values of $\gamma$, converts every candidate into cameras, refines each on its best-ranked correspondences, and only then selects the candidate with the smallest robust geometric score. Refining before scoring is also the idea of LO-RANSAC \citep{LO_RANSAC}, but LO-RANSAC refines a hypothesis only when its unrefined score is the best so far, so a hypothesis that would win after refinement can be discarded before it is refined. Refining every candidate is affordable for LOTTERY because its candidates are a few runs of a global estimator rather than thousands of random samples (\Cref{sec:pipeline}). The same pipeline can wrap any other estimator that has a robustness hyperparameter and ranks the correspondences, and the group-wise selection can be added to such estimators: \Cref{sec:experiments} evaluates grouped versions of STE and of RANSAC, the latter as in \cite{ding2020homography}.

\textbf{Related work.} RSR methods \citep{lerman2018overview} include sampling methods and global methods, which use all the data at once.

\emph{Sampling.} RANSAC \citep{fischler1981ransac} has been improved in its sampling \citep{chum2005prosac,brachmann2019ngransac}, scoring \citep{torr2000mlesac,barath2019magsac,barath2020magsac} and accuracy \citep{LO_RANSAC,lebeda2012fixing,barath2018gcransac}; USAC \citep{raguram2013usac} and VSAC \citep{ivashechkin2021vsac} combine these improvements, and \citet{torr1997trifocal} applies RANSAC to three views. Three ideas are close to our pipeline: local optimization, which refines only the hypothesis that is best so far \citep{LO_RANSAC,lebeda2012fixing,barath2018gcransac}; preemptive schemes, which refine a pool of hypotheses while pruning it \citep{shotton2013scene,brachmann2017dsac}; and choosing the inlier threshold by several runs \citep{choi2009starsac} or by marginalization \citep{barath2019magsac}. All three act on sampled hypotheses or on the threshold of RANSAC, not on the hyperparameter of a global estimator. GroupSAC \citep{ni2009groupsac} also uses groups, but they are clusters of correspondences that tend to share their inlier status and guide sampling; ours are the vectors of one correspondence. A recent deterministic method searches the residual space instead of sampling \citep{thapa2026dssac}.

\emph{Global methods.} One direction minimizes the least absolute deviations energy \citep{lerman2011lp}, by convex relaxation \citep{xu2012outlier,zhang2014gms,lerman2015reaper} or by non-convex methods such as iteratively reweighted least squares (IRLS), which is the FMS algorithm~\citep{lerman2018fms,lerman2026globalconvIRLS}, and gradient descent \citep{maunu2019well}. Dual principal component pursuit (DPCP) \citep{tsakiris2018dpcp} is this energy written for a basis of $L^\perp$ \citep{lerman2018overview}, and its IRLS solver is the FMS iteration in that parametrization: both use the same weights and solve the same weighted least-squares problem. DPCP has been applied to the trifocal tensor, vector by vector, where its authors report better outlier detection than RANSAC \citep{tsakiris2018dpcp}, and in a grouped form, with one group of vectors per correspondence as here, to homography estimation, with a condition under which its global minimizers recover the subspace \citep{ding2020homography}. Another direction uses robust scatter matrices, TME \citep{tyler1987,zhang2016} and STE \citep{yu2024ste}, which tolerate larger fractions of outliers \citep{lerman2026sharp,lerman2026ste}; we follow it. In multi-view geometry, global estimation has also used M-estimators and IRLS for the fundamental matrix \citep{torr1997fundamental,zhang1998epipolar}, without guarantees for large fractions of mismatches, $L_\infty$ optimization for problems with quasiconvex residuals \citep{kahl2008linf,sim2006removing,olsson2010outlier}, and branch and bound for consensus maximization \citep{li2009consensus,chin2017maximum}, at a cost that is exponential in the worst case. TTE brings the grouping to Tyler-type estimators and proves that the iteration itself converges from a good initialization, for two, three and four views.

\emph{Multi-view tensors.} Corresponding image points and lines in two, three and four views satisfy bilinear, trilinear and quadrilinear constraints, whose coefficients form the fundamental matrix, the trifocal tensor and the quadrifocal tensor, respectively \citep{fagueras1995geometry,triggs1995constraints,hartley1995multilinear,shashua1995algebraic}; no independent multilinear constraints appear beyond four views. The quadrifocal tensor has been used with a calibrated stereo rig for visual odometry \citep{comport2010odometry} and in four-view geometry with radial distortion \citep{hruby2023fourview}.

\textbf{Contributions.} (i) \emph{Weights by design}: instead of deriving the weights from a robust energy, we choose them so that the iteration converges to the true tensor, and we prove that the weights TTE aims at maximize the progress guaranteed per iteration (\Cref{sec:algorithms,sec:deterministic}). (ii) \emph{Correspondences as the unit of robustness}: a mismatch may satisfy some of its equations, so TTE ranks and down-weights whole correspondences, whereas TME and STE weight single vectors; our guarantees cover these groups of dependent vectors (\Cref{sec:setting,sec:theory}). (iii) \emph{Guarantees in the hard regime}: With noiseless inliers, TTE converges linearly to the true tensor from a sufficiently accurate initialization, provided that $\gamma$ is small enough (\Cref{thm:residual-det,thm:coordinates}). (iv) \emph{Refine, then select}: LOTTERY chooses the hyperparameter of a global estimator by comparing fully refined camera configurations (\Cref{sec:lottery}); we show state-of-the-art results with experiments covering two, three and four views (\Cref{sec:experiments}).

\section{Multi-view tensors as grouped equations}
\label{sec:setting}
\subsection{Equations from correspondences}
\label{sec:multi-view-constraints}
Let $v_*\in\Sph^{D-1}$ be the true tensor, stacked into a unit vector with $D=9$, $27$ or $81$ entries for two, three or four views. A correspondence $j\in\{1,\dots,N\}$, a tuple of matching image points in homogeneous coordinates, gives $p$ linear equations in $v_*$, which hold for a correct correspondence. We number the $pN$ equations of all correspondences by $i=1,\dots,pN$, write $I_j$ for the indices of the $p$ equations of correspondence $j$, and write equation $i$ as $a_i^\top v_*=0$, with $a_i\in\R^D \setminus \{0\}$. For two views, $v_*=\operatorname{vec}(F)/\norm F_F$ for the fundamental matrix $F$, with $\operatorname{vec}$ stacking columns, and the epipolar equation $x'^\top Fx=0$ reads $\operatorname{vec}(x'x^\top)^\top\operatorname{vec}(F)=0$, so $a_i=\operatorname{vec}(x'x^\top)$ and $p=1$. For three views, the $a_i$, $i\in I_j$, are the coefficient vectors of the nine trilinearities of a point triplet, so $p=9$; for four views, they are an orthonormal basis  of the span of the coefficient vectors of the $81$ quadrilinearities , so $p=16$. We form the orthonormal basis from a Kronecker product of the orthonormal bases (from SVD) of the lines through the point. The number of independent equations, the dimension $r$ of the span of the $a_i$, $i\in I_j$, is $1$, $4$ and $16$. \Cref{sec:constructions} gives the details.

We normalize each coefficient vector to unit length:
\begin{equation}
 x_i = {a_i}/{\norm{a_i}}, \qquad X_j = [\,x_i\,]_{i\in I_j} \in \R^{D\times p}.
 \label{eq:normalization}
\end{equation}
Normalization makes TTE invariant to the scale of each equation (\Cref{prop:scale-invariance}).
The resulting $p$ unit vectors $x_i$ ($i\in I_j$) form the \emph{group} of correspondence $j$. Geometrically, $a_i^\top v_*=0$ for $i\in I_j$ means that for a correct correspondence, all $p$ vectors lie in the hyperplane $L_*=v_*^\perp$ of dimension $d=D-1$. For a mismatch, some vectors may still lie in $L_*$; if all $p$ do, the correspondence counts as an inlier.

\subsection{\texorpdfstring{Grouped data: the general model and notation}{Grouped data: the general model and notation}}
\label{sec:model}
\begin{definition}[Grouped data]
\label{def:groups}
Grouped data consist of nonzero vectors $x_1,\dots,x_{pN}\in\R^D$ and a partition of their indices into $N$ sets $I_1,\dots,I_N$ of a common size $p\ge1$. Group $j$ consists of the vectors $x_i$ with $i\in I_j$, which form the columns of $X_j\in\R^{D\times p}$. Given a subspace $L_*\subset\R^D$ of dimension $d<D$, a group is an \emph{inlier} if all its vectors lie in $L_*$ and an \emph{outlier} otherwise.
\end{definition}
The multi-view data \eqref{eq:normalization} are grouped data with unit vectors, $d=D-1$ and $L_*^\perp$ spanned by $v_*$; the case $p=1$, one vector per group, is the ungrouped setting of TME and STE. We keep the multi-view words (correspondence, mismatch, tensor) below, but the algorithm (\Cref{sec:algorithms}) and the guarantees (\Cref{sec:theory}) use only the group structure; unit length is assumed only in \Cref{sec:probabilistic}. We write $\Cin$ and $\Cout$ for the sets of inlier and outlier groups, $\Nin=|\Cin|$ and $\Nout=|\Cout|$ for their numbers, $\dS=(\Nin/d)/(\Nout/(D-d))$ for the dimension-scaled SNR \citep{yu2024ste,lerman2026ste}, and $\Iin=\bigcup_{j\in\Cin}I_j$ and $\Iout=\bigcup_{j\in\Cout}I_j$ for the indices of their vectors. We assume that the inlier vectors span $L_*$ and that all vectors together span $\R^D$.

For a subspace $L$, $P_L$ is the orthogonal projector onto $L$, and $U_L$ is a fixed matrix with orthonormal columns such that $U_LU_L^\top=P_L$. The coordinates of a vector $x$ in $L_*$ and in $L_*^\perp$ are $\UL^\top x$ and $\ULp^\top x$; for a hyperplane, $\ULp=v_*$, and $v_*^\top x$ is the corresponding algebraic residual. Matrix norms $\norm\cdot$ without subscript are spectral norms, $\lambda_1(\cdot)\ge\dots$ are eigenvalues in decreasing order, and $\lambda_{\min}$ is the smallest one. For two subspaces of the same dimension, $\sin\angle(L,L_*)=\norm{P_L-P_{L_*}}$ is the sine of the largest principal angle between them; for hyperplanes it is the sine of the angle between their normals, here between the estimated and the true tensor.

The \emph{normalized distance} of correspondence $j$ from a subspace $L$, or simply its \emph{distance}, is
\begin{equation}
 \ndist(X_j,L)={\norm{P_{L^\perp}X_j}_F}/{\norm{X_j}_F}.
 \label{eq:residual-score}
\end{equation}
For a unit vector it is the usual distance of RSR \citep{lerman2018overview};
for a group of unit vectors it is the root mean square of the distances of its vectors,
$\ndist(X_j,L)^2=\tfrac1p\sum_{i\in I_j}\norm{P_{L^\perp}x_i}^2$.
TTE ranks the correspondences by their distances from its current estimate of $L_*$ (\Cref{sec:algorithms}). For such a group and the true hyperplane, $\ndist(X_j,L_*)=\norm{v_*^\top X_j}/\sqrt p$. We call the angle in $[0,\pi/2]$ whose sine is $\ndist(X_j,L_*)$ the \emph{angle between correspondence $j$ and $L_*$}.

\section{TTE for grouped data}
\label{sec:algorithms}
TTE takes grouped data (\Cref{def:groups}), the dimension $d$ of $L_*$, and two hyperparameters, fixed during a run: the number $m\le N$ of correspondences that it selects, an estimate of $\Nin$, and the down-weighting factor $\gamma\in(0,1)$. We write $m=\lfloor\fsel N\rfloor$ and call $\fsel$ the \emph{selected fraction}.

If all correspondences were correct, the tensor would be found by least squares: the unit vector $v$ minimizing $\sum_i(x_i^\top v)^2$ is the bottom eigenvector of the scatter matrix $\sum_ix_ix_i^\top$ \citep{Hartley_Zisserman_2004},
but this estimate is not robust to mismatches.
Tyler's M-estimator (TME) \citep{tyler1987} instead iterates
\begin{equation*}
\Sigma_{k+1}\propto\sum_{i=1}^{pN}\wT{i}(\Sigma_k)\,x_ix_i^\top, 
\end{equation*}
where the TME weight $\wT{i}(\Sigma)=(x_i^\top\Sigma^{-1}x_i)^{-1}$ is the inverse squared Mahalanobis length of $x_i$ in the metric of $\Sigma$. Therefore, outlying vectors far from the bulk of the data are down-weighted. For $\dS\ge1$ the iterates converge to a matrix of rank $d$ with range $L_*$ \citep{zhang2016,lerman2026sharp}, a condition that multi-view data rarely meet (\Cref{sec:rates-endpoints}). To enhance robustness, TTE adds correspondence-level selection and
down-weighting.

At iteration $k$, let $V_k$ contain orthonormal eigenvectors
corresponding to the $D-d$ smallest eigenvalues of $\Sigma_k$,
and set $\widehat L_k=\operatorname{span}(V_k)^\perp$.
TTE selects the set $\Chatk$ of the $m$ correspondences with the
smallest distances
$\ndist(X_j,\widehat L_k)=\norm{V_k^\top X_j}_F/\norm{X_j}_F$
and applies the Tyler-weighted update
\begin{align}
&T_k=\sum_{j\in\Chatk}M_j(\Sigma_k)
     +\gamma\sum_{j\notin\Chatk}M_j(\Sigma_k), \quad
 \Sigma_{k+1}=\frac{T_k}{\tr(T_k)}, \nonumber\\
 &\text{where } M_j(\Sigma)=\sum_{i\in I_j}\wT{i}(\Sigma)x_ix_i^\top.
 \label{eq:common-update}
\end{align}
Unselected correspondences are down-weighted,
allowing imperfect selection and an inaccurate inlier count.

\Cref{alg:residual} is the implementation. It is initialized with a positive-definite matrix $\Sigma_0$, by default
the scatter matrix $\sum_i x_i x_i^\top/\norm{x_i}^2$.
Up to scale, this is the same as one TME update from $I_D/D$ (without TTE 
selection). For hyperplanes, its bottom eigenvector gives the direct
linear transform estimate with each equation's coefficient vector
normalized to unit length.  It stops after at most $K$ iterations, or earlier when two successive iterates differ by less than a tolerance $\varepsilon_{\rm stop}$. Each iteration costs $O(pND^2+D^3)$ operations. It returns the subspace estimate $\widehat L=\operatorname{span}(V)^\perp$, for a hyperplane the tensor estimate $v=V$.

\textbf{Weights by design.} In \eqref{eq:common-update}, a vector $x_i$ of correspondence $j$ has the weight $c_j\,\wT{i}(\Sigma_k)$, with $c_j=1$ if $j$ is selected and $c_j=\gamma$ otherwise, so each iteration is a weighted direct linear transform. Unlike TME or FMS, whose weights arise from an underlying objective, the factors \(c_j\) in TTE are not derived from an objective function. Instead, they depend on the relative ranking of the correspondences and are designed to improve SNR, thereby driving the iteration toward \(L_*\). Among all factors in $[\gamma,1]$, the oracle factors, one on inlier and $\gamma$ on outlier correspondences, give the best guaranteed progress per iteration (\Cref{prop:oracle}); the selection is an estimate of them, every error is charged in the rate \eqref{eq:common-q}, and for $m=\Nin$ the estimate becomes exact near the solution. STE \citep{lerman2026ste} instead replaces the $D-d$ smallest eigenvalues of the scatter matrix by $\gamma$ times their mean and leaves the weights unchanged.

\textbf{Setting $m$ and $\gamma$.} LOTTERY sets $m$ by a pilot run of TTE and $\gamma$ by local optimization over a few values (\Cref{sec:lottery}). In the Gaussian model with matched selected and inlier fractions, the sufficient condition reduces to $\gamma<\dS$. The allowed error in the selected fraction is quantified in \Cref{sec:probabilistic}.
\begin{algorithm}[t]
\caption{\TTE{}: (grouped) trimmed Tyler's estimator}
\label{alg:residual}
\begin{algorithmic}[1]
\REQUIRE  Nonzero vectors $\{x_i\}_{i=1}^{pN} \subset \R^D$, grouped by index sets $\{I_j\}_{j=1}^N$ of size $p$ (\Cref{def:groups}), subspace dimension $d$, down-weighting factor $0<\gamma<1$, estimated number of inliers $0\le m\le N$, maximum number of iterations $K\ge1$, tolerance $\varepsilon_{\rm stop}\ge0$, initialization $\Sigma_0\succ0$ (default $\sum_ix_ix_i^\top/\norm{x_i}^2$).
\STATE $\Sigma_0\gets\Sigma_0/\tr(\Sigma_0)$.
\FOR{$k=0,\dots,K-1$}
 \STATE $\wT{i}\gets(x_i^\top\Sigma_k^{-1}x_i)^{-1}$ for all $1\leq i\leq pN$.
 \STATE $V\gets$ matrix of orthonormal eigenvectors of the $D-d$ smallest eigenvalues of $\Sigma_k$.
 \STATE $\Chat\gets$ the $m$ groups with the smallest normalized distances \eqref{eq:residual-score}, $\norm{V^\top X_j}_F/\norm{X_j}_F$.
 \STATE 
 Compute $\Sigma_{k+1}$ following \eqref{eq:common-update}.
 \IF{$\norm{\Sigma_{k+1}-\Sigma_k}_F<\varepsilon_{\rm stop}$}
  \STATE \textbf{break}
 \ENDIF
\ENDFOR
\STATE Let $\Sigma$ be the last iterate; recompute $V$ from $\Sigma$ and set $\widehat L\gets\operatorname{span}(V)^\perp$.
\RETURN $\widehat L$.
\end{algorithmic}
\end{algorithm}

\textbf{Ranking by distance.}
We rank whole correspondences by increasing normalized distance;
for $p=1$ this is the ranking of SFMS (spherical fast median subspace)
weights \citep{lerman2018fms}. Unlike TME weights, the distance ranking depends only on the estimated subspace, not on the eigenvalues of $\Sigma$ within it. Thus, with noiseless inliers, an exact estimate separates inlier and outlier correspondences; \Cref{lem:residual-ranking} extends this to inexact estimates. The TME weights remain in \eqref{eq:common-update}, where each term $\wT{i}(\Sigma)x_ix_i^\top$ is invariant to rescaling of $x_i$, so the lengths of the vectors
affect TTE only through the ranking. A weight-ranked variant that does not use $d$ and admits a trimmed Tyler energy is studied in
\Cref{sec:weight-variant}.

\section{Recovery guarantees}
\label{sec:theory}
\subsection{The SNR of a scatter matrix}
\label{sec:schur}
The analysis follows one scalar, $\kappa_1$, which \citet{lerman2026ste} introduced to measure an initialization of STE. For $\Sigma\succ0$, with blocks $\Sigma_{L_1,L_2}=U_{L_1}^\top\Sigma U_{L_2}$ in a basis of $L_*$ followed by one of $L_*^\perp$, let
$\Sc(\Sigma)=\Sigma_{L_*,L_*}-\Sigma_{L_*,L_*^\perp}\Sigma_{L_*^\perp,L_*^\perp}^{-1}\Sigma_{L_*^\perp,L_*}$
be the Schur complement of $\Sigma_{L_*^\perp,L_*^\perp}$ in $\Sigma$, the part of the scatter inside $L_*$ that is not explained by the perpendicular directions. Let 
\begin{align}
 \lampar(\Sigma)&=\lambda_{\min}\bigl(\Sc(\Sigma)\bigr),\qquad
 \lamperp(\Sigma)=\norm{\Sigma_{L_*^\perp,L_*^\perp}},\notag\\
 \SNR(\Sigma)&=\frac{\lampar(\Sigma)}{\lamperp(\Sigma)}.
 \label{eq:snr}
\end{align}
$\SNR(\Sigma)$ is the \emph{SNR of $\Sigma$} \citep{lerman2026ste}.
By \Cref{lem:schubasic}, if $\widehat L$ is spanned by the top $d$ eigenvectors of $\Sigma$, then
\begin{equation}
 \sin^2\angle(\widehat L,L_*)\le\min\{1,1/\SNR(\Sigma)\}.
 \label{eq:angle-bound}
\end{equation}
We express the initialization requirement in terms of an
\emph{angular accuracy} $\theta_0$: the condition
$\SNR(\Sigma_0)\ge 1/\sin^2\theta_0$ guarantees that the subspace
estimated from $\Sigma_0$ makes an angle of at most $\theta_0$
with $L_*$. This SNR condition is stronger than an angular-accuracy condition alone:
it also controls the spectral separation of $\Sigma_0$, which is used
in the analysis.

\subsection{Deterministic recovery guarantees}
\label{sec:deterministic}

\textbf{Permeance and alignment.}
The recovery theory of RSR rests on two principles \citep{lerman2018overview}: the inliers must permeate $L_*$, and the outliers must not align along a few directions. 
We quantify inlier coverage of $L_*$ and outlier concentration in
$L_*^\perp$ \citep{lerman2015reaper,lerman2018overview} by
\begin{equation}
 \begin{gathered}
 \Perm=\lambda_{\min}\Bigl(
 \sum_{i\in\Iin}
 \frac{\UL^\top x_ix_i^\top\UL}{\norm{x_i}^2}
 \Bigr),\\
 \Align=\Bigl\lVert
 \sum_{\substack{i\in\Iout\\ \ULp^\top x_i\ne0}}
 \frac{\ULp^\top x_ix_i^\top\ULp}
 {\norm{\ULp^\top x_i}^2}
 \Bigr\rVert.
 \end{gathered}
 \label{eq:frame-eigenvalues}
\end{equation}
If no vector of an outlier correspondence lies in $L_*$, then
\begin{equation}
 \frac{\Perm}{\Align}
 \le \frac{\Nin/d}{\Nout/(D-d)}=\dS,
 \label{eq:frame-vs-dssnr}
\end{equation}
where equality holds exactly when
both scatters are isotropic.

\textbf{Selection errors.}
Fix an angle $0<\theta_0<\pi/4$. The theorem below (proved in \Cref{sec:proof_41}) assumes
$\SNR(\Sigma_0)\ge1/\sin^2\theta_0$, which places the initial estimate within
angle $\theta_0$ of $L_*$, and shows that every iterate stays so. At each
iteration, the \emph{false positives} of the selection are the selected outlier
correspondences, and its \emph{false negatives} are the inlier correspondences
left out. Their numbers change with the iteration, so the analysis needs
bounds that hold at every iteration, and these come from the outliers close
to $L_*$. We call an outlier correspondence \emph{ambiguous} if it lies within
angle $2\theta_0$ of $L_*$, i.e., $\ndist(X_j,L_*)\le\sin(2\theta_0)$. 
An estimate within angle $\theta_0$ of $L_*$ ranks every non-ambiguous outlier
behind every inlier (\Cref{lem:residual-ranking}). Hence a selection that leaves
out some inlier contains only ambiguous outliers, and a selection that contains
all inliers contains exactly $m-\Nin$ outliers. If at most $t$ outlier correspondences are ambiguous, the selection-error bounds are
\begin{align}
 \nFP(t)&=\min\{m,\Nout,\max\{m-\Nin,t\}\},
 \label{eq:group-out-in-count}\\
 \nFN(t)&=\Nin-m+\nFP(t),
 \label{eq:group-in-out-count}
\end{align}
where the second bound follows from the first, because the $m$ selected
correspondences are the selected inliers and the false positives. When
$m=\Nin$, both bounds equal $\min\{\Nin,t\}$, so the selection is exact if no
outlier is ambiguous.

The damage that $s$ errors can do is bounded by the worst-case directional
contributions of $s$ correspondences,
\begin{align}
 \Ain(s)
 &=\max_{\substack{S\subseteq\Cin\\|S|\le s}}
 \Bigl\lVert
 \sum_{j\in S}\sum_{i\in I_j}
 \frac{\UL^\top x_ix_i^\top\UL}{\norm{x_i}^2}
 \Bigr\rVert,
 \label{eq:in-profile}\\
 \Aout(s)
 &=\max_{\substack{S\subseteq\Cout\\|S|\le s}}
 \Bigl\lVert
 \sum_{j\in S}
 \sum_{\substack{i\in I_j\\ \ULp^\top x_i\ne0}}
 \frac{\ULp^\top x_ix_i^\top\ULp}
 {\norm{\ULp^\top x_i}^2}
 \Bigr\rVert.
 \label{eq:out-profile}
\end{align}
Both profiles are nondecreasing, vanish at zero and are bounded by $ps$, and
$\Aout(\Nout)=\Align$. The resulting bound on the convergence rate of TTE is
\begin{equation}
 q(t)=
 \frac{\gamma\Align+(1-\gamma)\Aout(\nFP(t))}
 {\Perm-(1-\gamma)\Ain(\nFN(t))},
 \label{eq:common-q}
\end{equation}
so the \emph{stability condition}
\begin{equation}
 \Perm>
 \gamma\Align+(1-\gamma)
 \bigl[\Ain(\nFN(t))+\Aout(\nFP(t))\bigr]
 \label{eq:frame-condition}
\end{equation}
ensures a positive denominator and $q(t)<1$: inlier permeance must dominate
discounted outlier alignment. It resembles the form of the stability
conditions of RSR \citep{lerman2018overview}.

\begin{theorem}[Recovery of TTE on fixed data]
\label{thm:residual-det}
Assume the model of \Cref{sec:model}. Choose $0\le m\le N$, $0<\gamma<1$ and $\Sigma_0\succ0$, and suppose there are an angle $0<\theta_0<\pi/4$ and an integer $0\le t\le\Nout$ such that
\begin{equation}
 \begin{gathered}
 \SNR(\Sigma_0)\ge 1/{\sin^2\theta_0},\\
 \#\bigl\{j\in\Cout:\ \ndist(X_j,L_*)\le\sin(2\theta_0)\bigr\}\le t.
 \end{gathered}
 \label{eq:residual-init}
\end{equation}
If the stability condition \eqref{eq:frame-condition} holds for this $t$, then 
\begin{equation*}
 \SNR(\Sigma_{k+1})\ge {\SNR(\Sigma_k)}/{q(t)},\qquad \SNR(\Sigma_k)\ge {\SNR(\Sigma_0)}/{q(t)^k},
\end{equation*}
with $q(t)<1$ from \eqref{eq:common-q}, and hence, by \eqref{eq:angle-bound}, the estimated subspace converges to $L_*$ with $\sin^2\angle(\widehat L_k,L_*)\le q(t)^k\sin^2\theta_0$.
\end{theorem}

\textbf{Interpretation.}
For a hyperplane, $\ndist(X_j,L_*)$ is the normalized algebraic residual of
correspondence $j$ under the true tensor, so the ambiguous outliers are the
mismatches that nearly satisfy the true epipolar or trilinear equations. 
If $\gamma=1$, or if $m\in\{0,N\}$, all groups receive the same factor and TTE reduces to TME. The same argument then gives the rate $\Align/\Perm$, so TME needs $\Perm>\Align$. Under the additional hypothesis of \eqref{eq:frame-vs-dssnr}, this condition requires $\dS>1$ and in the isotropic case is the condition of \citet{zhang2016}. Trimming replaces $\Align$ by $\gamma\Align$ plus the cost of the selection errors, which is how $\dS<1$ becomes admissible.

\textbf{Convergence after separation and anisotropic data.}
Under the assumptions of \Cref{thm:residual-det}, every inlier ranks ahead of
every outlier after finitely many iterations (\Cref{sec:rates-endpoints}). The
only selection errors left are then the $\abs{m-\Nin}$ forced by a wrong count,
and the rate improves to $q(0)\le q(t)$. For $m=\Nin$, the selection is then
exactly the set of inliers, and $q(0)=\gamma\Align/\Perm$. Under the additional hypothesis of
\eqref{eq:frame-vs-dssnr}, this is at least $\gamma/\dS$, with equality for isotropic
data. Asymptotically, anisotropy costs nothing: if $\gamma<\dS$ and the inlier
and the perpendicular outlier directions admit Tyler scatter matrices, the
analysis applies in coordinates that whiten these directions
(\Cref{thm:coordinates}), and the angle eventually decreases at rate at most
$\gamma/\dS$ (\Cref{cor:asymptotic-rate}), the same asymptotic rate bound as STE
\citep[Corollary~3.3]{lerman2026ste}.

\subsection{Probabilistic recovery guarantees}
\label{sec:probabilistic}
The conditions of \Cref{thm:residual-det} become explicit in probabilistic models. We state the result for the simplest one,
the asymptotic Gaussian haystack model
\citep{lerman2015reaper,lerman2018overview}, and list extensions below.
All vectors are independent and of unit length: those of inliers are uniform on
the unit sphere of $L_*$, and those of outliers are uniform on
$\mathbb S^{D-1}$.
Fix $1\le d<D$ and the group size $p$, and let $N\to\infty$ with
\begin{equation}
{\Nin}/{N}\to\fin\in(0,1),
 \qquad
 {m_N}/{N}\to\fsel.
 \label{eq:proportional}
\end{equation}
Write $f_{\rm out}=1-\fin$; in this model, $\dS$ denotes the limit $\fin(D-d)/((1-\fin)d)$ of the ratio of \Cref{sec:model}.

\begin{theorem}[Gaussian recovery with underselection]
\label{thm:residual-prob}
Assume the model above, $0<\gamma<1$, and
$\fsel=\alpha\fin$ for a fixed $0<\alpha\le1$. If
\begin{equation}
\dS>\bar\gamma_\alpha:={\gamma}/{(\gamma+(1-\gamma)\pi\alpha^3/6)},
 \label{eq:underselection-outlier-bound}
\end{equation}
then there exists $\theta^\star\in(0,\pi/4)$ such that,
for every fixed $0<\theta_0<\theta^\star$, with probability
tending to one as $N\to\infty$, every initialization
$\Sigma_0\succ0$ with $\SNR(\Sigma_0)\ge1/\sin^2\theta_0$
generates iterates of \eqref{eq:common-update} satisfying
$\angle(\widehat L_k,L_*)\to0$ as $k\to\infty$.
\end{theorem}

Condition \eqref{eq:underselection-outlier-bound} bounds the fraction of mismatches: $f_{\rm out}<(D-d)/(D-d+\bar\gamma_\alpha d)$, which is $1/[1+\bar\gamma_\alpha(D-1)]$ for hyperplanes. 
The factor $\bar\gamma_\alpha$ accounts for down-weighting
some true inliers: stronger underselection increases this factor
and reduces the certified outlier tolerance. The limiting analysis also allows a small amount of overselection (\Cref{sec:count-specializations}). 
The bound is conservative; when $\alpha=1$, the condition
sharpens to $\dS>\gamma$. In the independent Gaussian benchmark, with matched selected and inlier fractions and  $\gamma=1/50$, our TTE condition permits mismatch fractions of approximately $86\%$, $66\%$ and $38\%$  for two, three and four views, against $11\%$, $4\%$ and $1\%$ for TME. For $\fsel=\fin$ it also needs no prior estimate: the default initialization of \Cref{alg:residual} reaches the required accuracy after a fixed number of iterations (\Cref{cor:default-init}). The formula for $\theta^\star$ is given in \Cref{sec:limits}.

\textbf{Beyond the haystack model.}
The conclusion holds, with another angle $\theta^\star$, for anisotropic Gaussian inliers and outliers (\Cref{cor:generalized-haystack}), and, under an analogous condition, for independent correspondences whose $p$ vectors are dependent, as in multi-view data (\Cref{cor:dependent}). \Cref{cor:finite-residual} is a finite-sample version.

\textbf{Relation to STE.}
STE \citep{yu2024ste,lerman2026ste} modifies the scatter spectrum
rather than correspondence weights. Both methods admit local
recovery guarantees for $\gamma<\dS<1$ and share the asymptotic rate bound $\gamma/\dS$, but STE's
Gaussian guarantee \citep[Theorem~3.7]{lerman2026ste} excludes
hyperplanes, the case of every multi-view tensor.
When both guarantees apply to Gaussian data with $p=1$, TTE allows a larger initialization angle: $19.4^\circ$, compared with $0.6^\circ$ for STE, at $d=5$, $D=20$, $\dS=1/2$, and $\gamma=0.4$ (\Cref{sec:STE-details}). This comparison concerns sufficient theoretical conditions rather than empirical basins of attraction or convergence speed.

\section{LOTTERY: from scatter matrices to cameras}
\label{sec:lottery}
TTE has two hyperparameters, the estimated number of inliers $m=\lfloor\fsel N\rfloor$ and the down-weighting factor $\gamma$. LOTTERY sets $m$ with \Cref{alg:pi-selection} and chooses $\gamma$ by local optimization over a small set of candidates.

\subsection{Choosing the selected fraction}
\label{sec:pi-selection}
\Cref{alg:pi-selection} runs TTE once with a conservative pilot fraction $f_0$,
sorts the logarithms of the squared distances $\ndist(X_j,\widehat L)^2$ from the
returned estimate $\widehat L$, and splits them into a low and a high cluster,
the presumed inliers and mismatches, by Otsu's criterion \citep{Otsu_Method},
which maximizes the variance between the clusters. The split is searched only
among fractions that leave at least $k_{\min}$ correspondences on each side,
where $k_{\min}$ exceeds the number $\lceil d/r\rceil$ of correspondences, a dimension-counting lower bound for linear tensor recovery; if $N\le2k_{\min}$, the rule returns $f_0$. The size of the
low cluster gives a tentative fraction $\tilde f$, which is shrunk and floored
at $f_0$: $\hat f=\max\{f_0,0.8\tilde f\}$. The shrinkage errs toward
underselection, since $\tilde f$ can count ambiguous mismatches
(\Cref{lem:residual-ranking}) and the guarantees tolerate far less
overselection than underselection (\Cref{sec:count-specializations}). The final
run of TTE uses $m=\lfloor\hat fN\rfloor$. The constants are practical choices,
and $\hat f$ comes with no guarantee of being close to the inlier fraction.

\begin{algorithm}[t]
\caption{Pilot rule for the selected fraction $\fsel$}
\label{alg:pi-selection}
\begin{algorithmic}[1]
\REQUIRE Vectors and index sets as in \Cref{alg:residual}; rank $r$ of the vectors of one correspondence; subspace dimension $d$, down-weighting factor $\gamma$, maximum number of iterations $K$, tolerance $\varepsilon_{\rm stop}$, initialization $\Sigma_0$.
\ENSURE Selected fraction $\hat f$.
\STATE $k_{\min}\gets\max\{\lceil d/r\rceil+1,\ \lfloor0.02N\rfloor\}$;\quad $f_0\gets\min\{0.5,\max\{0.05,\,2D/(rN)\}\}$.
\STATE Run \Cref{alg:residual} with $m_0=\lfloor f_0N\rfloor$; obtain $\widehat L$.
\STATE Sort $\ell_j=\log\max\{\ndist(X_j,\widehat L)^2,10^{-16}\}$ as $\ell_{(1)}\le\dots\le\ell_{(N)}$.
\IF{$N>2k_{\min}$}
 \STATE $k^\star\gets\arg\max_{k_{\min}\le k\le N-k_{\min}}\ k(N-k)\bigl(\bar\ell_{\le k}-\bar\ell_{>k}\bigr)^2$, where $\bar\ell_{\le k}$ and $\bar\ell_{>k}$ are the means of the $k$ smallest and of the $N-k$ largest $\ell_j$ (fixed tie rule).
 \STATE $\tilde f\gets k^\star/N$.
\ELSE
 \STATE $\tilde f\gets f_0$.
\ENDIF
\RETURN $\hat f=\max\{f_0,\ 0.8\,\tilde f\}$.
\end{algorithmic}
\end{algorithm}

\begin{figure*}[h]
  \centering
  \includegraphics[width=0.95\textwidth]{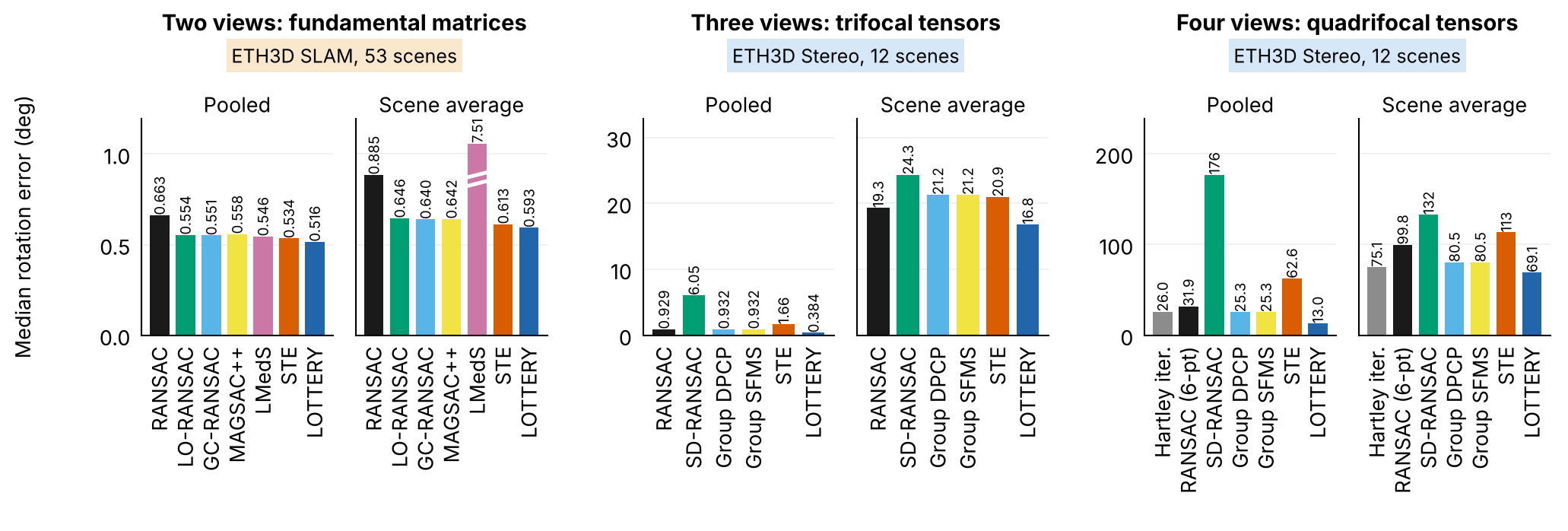}
  \caption{Median rotation error in degrees for two, three and four views, pooled over all camera pairs (left panel of
  each problem) and averaged (arithmetic mean) over scenes (right panel); failures count as $180^\circ$.}
  \label{fig:views-median}
\end{figure*}
\subsection{Local optimization (LO)}
\label{sec:pipeline}
A robust estimate of $v_*$ is neither the final answer nor a fair basis for choosing $\gamma$. It need not satisfy the internal constraints of a tensor \citep{Hartley_Zisserman_2004,Shashua_Wolf}, and its algebraic residuals do not measure geometric error. LOTTERY therefore postpones the choice of $\gamma$ until every candidate has been turned into a valid camera configuration and refined as such:
\begin{enumerate}
 \item \textbf{Candidates.} Run the robust estimator for a few values of its robustness hyperparameter, $\gamma$ for TTE (five values in our experiments, call the set $\Gamma$). Each run returns a tensor estimate, and the correspondences are ranked by their distances \eqref{eq:residual-score} from it. Note that for each $\gamma$, we use \Cref{alg:pi-selection} to select $\hat{f}$, and then run TTE with $m=\lfloor \hat{f}N \rfloor$ to get the tensor estimate.
 \item \textbf{Valid geometry.} Convert each candidate into cameras, or for two views into a rank-two fundamental matrix. There may be one camera configuration per solution branch.
 \item \textbf{Refinement.} Refine each configuration by minimizing geometric error over the best-ranked $40\%$ of the correspondences (using the same fixed fraction in all experiments), then refit it twice on all correspondences whose error is below $2$\,px.
 \item \textbf{Selection.} Return the refined configuration with the smallest robust score
 \begin{equation}
  \mathrm{score}=\sum_{j=1}^N\min\{e_j,\tau\}^2,\qquad \tau=1\,\text{px},
  \label{eq:score}
 \end{equation}
 where $e_j$ is the geometric error of correspondence $j$: the Sampson error for two views and the RMS reprojection error after triangulation for three and four views (camera intrinsics are known in the latter two cases). There, only configurations with at least half of the triangulated points in front of all cameras are eligible.
\end{enumerate}
Our LO pipeline works with any estimator that has a robustness hyperparameter and
ranks the correspondences. We give a more detailed description of steps 2 and 3 in \Cref{valid_cameras}.

\textbf{Differences from LO-RANSAC.}
LO-RANSAC \citep{LO_RANSAC} also refines hypotheses before scoring them, but the
pipelines differ in two respects.

LO-RANSAC and its variants
\citep{LO_RANSAC,lebeda2012fixing,barath2018gcransac}
use unrefined scores to decide which hypotheses to refine.
LOTTERY instead refines every candidate in a small deterministic
set indexed by $\gamma$ and selects using the refined geometric
scores. Unlike preemptive schemes
\citep{shotton2013scene,brachmann2017dsac}, which refine and prune sampled hypotheses, its candidates are global estimates obtained
at different hyperparameter values.

\section{Experiments}
\label{sec:experiments}

\textbf{Data.} For two views we use pairs of consecutive frames from 53 of the
58 scenes of ETH3D SLAM \citep{ETH3DSLAM}; in the other five, many pairs have too
few correspondences (\Cref{sec:eth3dslamdetails}). For three and four views we
use the 12 scenes of ETH3D Stereo \citep{ETH3D}, with all image triplets and 500
random image quadruples per scene, respectively.

\textbf{Correspondences.} We use SIFT \citep{Lowe2004Distinctive} for feature detection and matching between pairs of images. Beyond two views, we chain pairwise matches: if pixel $A$ in image~1 matches pixel $B$ in image~2, and $B$ matches pixel $C$ in image~3, then $(A,B,C)$ is a three-view correspondence. We keep only loop-consistent chains, whose endpoints are also matched directly, so that every loop of the view graph closes. We use full-resolution SIFT features so that pairwise matches reference a fixed set of keypoints in each
image, enabling loop-consistent multi-view tracks.

\textbf{Baselines.} For two views we compare with RANSAC \citep{fischler1981ransac}, LO-RANSAC \citep{LO_RANSAC}, GC-RANSAC \citep{barath2018gcransac}, MAGSAC++ \citep{barath2020magsac}, LMedS \citep{rousseeuw1984lms} and STE \citep{yu2024ste}. For three and four views we compare with RANSAC, SD-RANSAC and Group DPCP \citep{ding2020homography}, Group SFMS, the grouped version of SFMS \citep{lerman2018fms}, and STE, and for four views also with the iterative algorithm of \citet{hartley1998quadrifocal}. \Cref{sec:baseline-details} gives the implementation details. The baselines do not use our local optimization; the supplementary ablations apply it to STE and, without the selection step, to RANSAC.

\textbf{Implementation and metrics.} We use $\Gamma=\{1/2,1/4,1/10,1/20,1/50\}$ and
$\varepsilon_{\mathrm{stop}}=10^{-10}$. Each TTE run uses at
most $K=1000$ iterations for two and three views and $K=300$ for
four views. For each $\gamma\in\Gamma$, Algorithm~2 determines
the selected fraction $\widehat f$, and we set
$m=\lfloor\widehat f N\rfloor$ for the final run. It is implemented in MATLAB and run on CPU nodes of a computing cluster, after being split into single-threaded jobs. We report the relative rotation and translation (direction) errors and the mean average accuracy (mAA) at $5^\circ$, $10^\circ$ and $20^\circ$ \citep{Jin2021Image,yi2018correspondences}, pooled over all camera pairs or averaged over scenes. A method that returns no valid configuration fails with error $180^\circ$.

\textbf{Results.} According to \Cref{fig:views-median}, LOTTERY has the lowest median rotation error for fundamental matrices, trifocal tensors and quadrifocal tensors, both pooled over all camera pairs and averaged over scenes. For two views the median rotation error is $0.516^\circ$ against $0.534^\circ$ for the best baseline; for three and four
views it is $0.384^\circ$ against $0.929^\circ$ and $13.0^\circ$ against $25.3^\circ$, about half or less. Quadrifocal estimation is ill-conditioned and all methods fail often, which is why its errors are much higher than for two and three views. Detailed results per scene including mAA's are in the supplemental material. It also includes building quadrifocal tensors from estimated trifocal tensors, as in \cite{Miao_2026_CVPR}. 

\textbf{Where the accuracy comes from.} For three views, the pooled median rotation error is $0.384^\circ$ for LOTTERY, $0.447^\circ$ for STE with our local optimization pipeline and $0.452^\circ$ for RANSAC with refinement (\Cref{tab:ablations}). The picture is the same in pose mAA@10 (here pose refers to maximum of rotation and translation error): with the same refinement, STE and RANSAC reach $59.7\%$ and $58.3\%$, against $62.5\%$ for LOTTERY. Under the common refinement procedure, the baseline rotation errors are approximately 16--18\%
higher than LOTTERY’s. The selected $\gamma$ varies across instances, with each grid value selected in 17--27\% of cases. We give detailed ablations for LOTTERY in the two, three and four-view cases in \Cref{sec:all_results}, including ablations for using the local optimization pipeline for STE and RANSAC, initializing LOTTERY with RANSAC, and refining only a candidate chosen based on unrefined scores.

\textbf{Runtime.} LOTTERY runs TTE $2 \times |\Gamma|=10$ times, a pilot run and a final run for each $\gamma$, and refines up to
$20$ camera configurations ($5$ for two and three views, $20$ for four).  The median single-threaded wall-clock times for LOTTERY are
$0.182$\,s per image pair, $3.26$\,s per triplet and $4.88$\,s
per quadruple. The corresponding times for RANSAC are $0.0008$\,s, $0.282$\,s and $0.326$\,s, respectively
(\Cref{tab:runtime} in \Cref{sec:runtime}). Note that for LOTTERY, the candidates are independent and can run in parallel, and we leave the parallelized implementation to future work.

\section{Conclusion}
\label{sec:conclusion}

Robust multi-view geometry need not be a lottery. LOTTERY replaces sampling by a deterministic estimator with a convergence guarantee, followed by local optimization in the space of camera configurations, and matches or beats sampling-based estimation for two, three and four views on ETH3D. Its estimator, TTE, ranks whole correspondences by their distance from the current tensor and down-weights the worst-ranked ones inside Tyler's iteration. With noiseless inliers, it converges linearly to the true tensor from a sufficiently accurate initialization, also at the low inlier fractions of the worst-case hardness regime of robust subspace recovery.

\textbf{Limitations and future work.} The guarantees assume noiseless inliers and an initialization whose required accuracy is demanding for hyperplanes (\Cref{tab:fmatrix} in \Cref{sec:comparisons}), and quadrifocal estimation remains ill-conditioned for all methods. Furthermore, the current implementation is relatively slow. Future work includes guarantees for noisy inliers following \citet{lerman2026ste}, degeneracy checks, running the candidates in parallel, and using learning-based feature matchers despite keypoint quantization which affects epipolar accuracy, and the absence of fixed keypoints in the detector-free matchers.

\section*{LLM Usage Statement}
\label{sec:llm_usage} 

The algorithm and theory for TTE, and the ideas behind the local optimization pipeline were completely developed by the authors. LLMs were used for editing the writing and grammar of the paper, generating code for experiments and visualization of results. The code was verified independently by the authors. Claude (Anthropic) was used to generate the code, and Claude (Anthropic) and ChatGPT (OpenAI) were used for editing the writing.

\section*{Acknowledgments}

A.B. and G.L. were supported in part by NSF award DMS 2427955. T.Z. was supported in part by NSF award DMS 2318926.

We thank Daniel Miao for helpful discussions regarding trifocal and quadrifocal tensor experiments. We also thank Michael Thomas for helpful discussions on processing ETH3D datasets. We thank Shaohan Li and Feng Yu  for helpful suggestions on processing datasets shared by email.

\bibliographystyle{apalike}
\bibliography{main} 

\newpage 

\appendix

\begin{center}
 {\Large\bfseries Not a Lottery but LOTTERY: Locally Optimized Trimmed Tyler's Estimator for Robust Multi-View Geometry\par}
 \vspace{0.5em}
 {\Large Supplementary Material \par}
 \vspace{1em}
\end{center}

The supplementary material is organized as follows: \Cref{sec:constructions} shows that the standard multi-view equations form tight
frames and that TTE is scale invariant; \Cref{sec:proof-deterministic} and \Cref{sec:population-proofs} develop the deterministic and probabilistic recovery theory of
TTE, with the proofs of the main-paper theorems, extensions beyond the isotropic model, initialization conditions and a
finite-sample guarantee; \Cref{sec:weight-variant} analyzes the weight-ranked variant TTE-w; \Cref{sec:STE-details} compares our initialization
condition with the guarantee of STE; and \Cref{sec:detail-experiments} gives the experimental details, namely the data, the extraction and
refinement of cameras, the baselines, detailed results, ablations, runtimes, quadrifocal tensors estimated from
trifocal tensors, additional experiments with SuperPoint+LightGlue, and synthetic experiments.

\section{Multi-view equations and scale invariance}
\label{sec:constructions}
\subsection{The standard constructions are tight frames}

We write $A_j\in\R^{p\times D}$ for the matrix with rows $a_i^\top$, $i\in I_j$, of correspondence $j$ (\Cref{sec:multi-view-constraints}), $\otimes$ for the Kronecker product and $[x]_\times$ for the $3\times3$ matrix of the cross product, $[x]_\times y=x\times y$, whose rows are lines through $x$. 
For subspaces $L\subseteq\R^{n}$ and $L'\subseteq\R^{n'}$, $L\otimes L'\subseteq\R^{nn'}$ denotes the span of all $y\otimes y'$ with $y\in L$ and $y'\in L'$, and likewise for more factors.
The three constructions follow one pattern: each image point enters either directly, as the row $x^\top$, or through the lines through it, as $[x]_\times$. For two views, the epipolar equation is $x'^\top Fx=(x^\top\otimes x'^\top)\operatorname{vec}(F)=0$, where $\operatorname{vec}$ stacks columns, so $A_j=x^\top\otimes x'^\top=\operatorname{vec}(x'x^\top)^\top$ and $p=1$. For three views, the trilinearities pair $x$ with lines through $x'$ and $x''$, taken from the rows of $[x']_\times$ and $[x'']_\times$, and $A_j$ consists of all nine of them, so $p=9$. For four views, the quadrilinearities pair lines through all four points. There are $81$ quadrilinearities, but for four views $A_j$ consists of an orthonormal basis of their span (\Cref{sec:multi-view-constraints}). 
For nonzero $y\in\R^3$, let $U_{y^\perp}\in\R^{3\times2}$ be a matrix with orthonormal columns that span $y^\perp$, in the notation $U_L$ of \Cref{sec:model}; $y^\perp$ consists of the lines $l$ through $y$, since these satisfy $l^\top y=0$, and our code takes for $U_{y^\perp}$ the right singular vectors of $[y]_\times$ that belong to its two nonzero singular values. 
Then $A_j=U_{x^\perp}^\top\otimes U_{x'^\perp}^\top\otimes U_{x''^\perp}^\top\otimes U_{x'''^\perp}^\top\in\R^{16\times81}$, so $p=16$; by \Cref{prop:tight-frames}, its rows span the same subspace as the $81$ quadrilinearities. The entries of the trifocal and quadrifocal tensors are ordered, up to fixed signs, to match the Kronecker products below.

For three and four views a correspondence contributes more equations than independent ones: only $r=4$ of the $p=9$ trilinearities and only $r=16$ of the $81$ quadrilinearities are linearly independent. A redundant system of this kind can still behave like an orthonormal one, and the notion that makes this precise is that of a tight frame. Vectors $a_1,\dots,a_p\in\R^D$ form a \emph{tight frame} of a subspace $W\subseteq\R^D$ with \emph{frame bound} $\alpha>0$ if they lie in $W$ and $\sum_{i=1}^p(a_i^\top w)^2=\alpha\,\norm w^2$ for all $w\in W$. Let $A$ be the matrix with rows $a_i^\top$ and $P_W$ the orthogonal projector onto $W$. Then the $a_i$ form a tight frame of $W$ with frame bound $\alpha$ if and only if $A^\top A=\alpha\,P_W$. Indeed, for a tight frame, $a_i^\top v=a_i^\top P_Wv$ because $a_i\in W$, so $\norm{Av}^2=\sum_i(a_i^\top P_Wv)^2=\alpha\,\norm{P_Wv}^2$ for all $v\in\R^D$; thus $A^\top A$ and $\alpha\,P_W$ have the same quadratic form, and a symmetric matrix is determined by its quadratic form. The converse is immediate. Equivalently, all nonzero singular values of $A$ are equal to $\sqrt\alpha$ and its rows span $W$. An orthonormal basis of $W$ is a tight frame with $\alpha=1$ and $p=\dim W$, as for the four-view groups; a tight frame with $p>\dim W$ is redundant, as for the nine trilinearities, but its matrix $A^\top A$ is still that of an orthonormal basis of $W$ scaled by $\sqrt\alpha$.

Below, $A$ denotes the matrix $A_j$ of one correspondence, $W$ the span of its rows and $r=\dim W$. The tight-frame property matters for two reasons. First, wherever the equations enter only through $A^\top A$, in particular in the algebraic residual $\norm{Av}^2=\alpha\,\norm{P_Wv}^2$ of a vector $v\in\R^D$, the vectors of a tight frame act exactly like an orthonormal basis of $W$ scaled by $\sqrt\alpha$. No direction of $W$ is weighted more than another, and, since $\ker A=W^\perp$, the residual $\norm{Av}$ is $\sqrt\alpha$ times the Euclidean distance from $v$ to the solutions of the equations of the correspondence. The four-view groups rest on this: by \Cref{prop:tight-frames}, the $81$ quadrilinearities form a tight frame of the subspace spanned by our $16$ orthonormal vectors, so the two systems have the same solutions and the same matrix $A^\top A$ up to the factor $\alpha$. Second, a tight frame enters $A^\top A$ only through the subspace $W$ and the scalar $\alpha$, and $W$ depends on the image points only as projective points. The normalized distance \eqref{eq:residual-score} of the raw group is a ratio in which $\alpha$ cancels, so it depends only on $W$, and neither on the scale of the homogeneous image points nor on the particular rows (\Cref{sec:tight-frame-details}). For three views, where the nine trilinearities have different norms, this raw distance differs from the distance of the normalized vectors of \eqref{eq:normalization}; \Cref{sec:tight-frame-details} compares the two and states which one our implementation uses.

\begin{proposition}[Tight frames]
\label{prop:tight-frames}
For nonzero homogeneous image points $x,x',x'',x'''\in\R^3$ and nonzero $y\in\R^3$, let $\Pi_y=I_3-yy^\top/\norm y^2$ be the orthogonal projector onto $y^\perp$ and $\Pi_y^\parallel=yy^\top/\norm y^2$ the projector onto the line of $y$, and let $U_{y^\perp}\in\R^{3\times2}$ have orthonormal columns that span $y^\perp$, so that $U_{y^\perp}^\top U_{y^\perp}=I_2$ and $U_{y^\perp}U_{y^\perp}^\top=\Pi_y$.
\begin{enumerate}
 \item[(a)] \textbf{Trifocal tensor.} The nine trilinearities of a point triplet are the rows of $A=x^\top\otimes[x']_\times\otimes[x'']_\times\in\R^{9\times27}$, up to a fixed signed permutation of the $27$ coordinates, and
 \[
  A^\top A=\norm x^2\norm{x'}^2\norm{x''}^2\,\Pi_x^\parallel\otimes\Pi_{x'}\otimes\Pi_{x''},
 \]
 which is a positive multiple of the orthogonal projector onto $W=\operatorname{span}(x)\otimes x'^\perp\otimes x''^\perp$, a subspace of dimension $r=4$.
 \item[(b)] \textbf{Quadrifocal tensor.} The $81$ quadrilinearities are the rows of $\widetilde A=[x]_\times\otimes[x']_\times\otimes[x'']_\times\otimes[x''']_\times\in\R^{81\times81}$, and
 \[
  \widetilde A^\top\widetilde A=\norm x^2\norm{x'}^2\norm{x''}^2\norm{x'''}^2\;\Pi_x\otimes\Pi_{x'}\otimes\Pi_{x''}\otimes\Pi_{x'''},
 \]
 a positive multiple of the orthogonal projector onto $W=x^\perp\otimes x'^\perp\otimes x''^\perp\otimes x'''^\perp$, a subspace of dimension $r=16$. The $16$ rows of the matrix $A=U_{x^\perp}^\top\otimes U_{x'^\perp}^\top\otimes U_{x''^\perp}^\top\otimes U_{x'''^\perp}^\top\in\R^{16\times81}$ used for four views are an orthonormal basis of the same subspace: $AA^\top=I_{16}$ and $A^\top A=P_W$.
\end{enumerate}
In (a), $A^\top A=\alpha\,P_W$, and in (b), $\widetilde A^\top\widetilde A=\alpha\,P_W=\alpha\,A^\top A$, with $P_W$ the orthogonal projector onto $W$ and $\alpha$ the product of the squared norms of the image points. That is, the trilinearities and the quadrilinearities form tight frames of their spans $W$ with frame bound $\alpha$, and the orthonormal rows of (b) form a tight frame of the same $W$ with frame bound one, for every choice of the image points. The same holds trivially for two views, where $A=x^\top\otimes x'^\top$ is a single row, $A^\top A=\norm x^2\norm{x'}^2\,\Pi_x^\parallel\otimes\Pi_{x'}^\parallel$, $W=\operatorname{span}(x\otimes x')$ and $r=1$. See \citet{Hartley_Zisserman_2004} for the constructions.
\end{proposition}
\begin{proof}
Let the entries of the trifocal and quadrifocal tensors be stacked in lexicographic order of their indices. For a point $x$ in the first view and lines $l'$ and $l''$ in the second and third views, the point--line--line relation of the trifocal tensor then reads $(x\otimes l'\otimes l'')^\top v_*=0$, and the trilinearities of a point triplet are these relations with $l'$ and $l''$ running over the rows of $[x']_\times$ and $[x'']_\times$, which are lines through $x'$ and $x''$ \citep{Hartley_Zisserman_2004}. For four lines $l,l',l'',l'''$, one in each view, the relation of the quadrifocal tensor reads $(l\otimes l'\otimes l''\otimes l''')^\top v_*=0$, and the quadrilinearities of a point quadruplet are these relations with the four lines running over the rows of the four cross-product matrices \citep{Hartley_Zisserman_2004}. Since the rows of a Kronecker product are the Kronecker products of the rows of its factors, the trilinearities are the rows of $x^\top\otimes[x']_\times\otimes[x'']_\times$ and the quadrilinearities are the rows of $[x]_\times\otimes[x']_\times\otimes[x'']_\times\otimes[x''']_\times$. Another ordering of the entries or of the equations, or another sign convention, replaces such a matrix $A$ by $S_1AS_2$ with signed permutation matrices $S_1$ and $S_2$, which we treat at the end of the proof.

For nonzero $y\in\R^3$, $[y]_\times^\top[y]_\times=\norm y^2I_3-yy^\top=\norm y^2\Pi_y$, since $[y]_\times^\top=-[y]_\times$ and $y\times(y\times z)=(y^\top z)\,y-\norm y^2z$, and a factor $y^\top$ gives $(y^\top)^\top y^\top=yy^\top=\norm y^2\Pi_y^\parallel$. Here $\Pi_y$ and $\Pi_y^\parallel$ are orthogonal projectors of ranks $2$ and $1$. By the rules $(B\otimes C)^\top=B^\top\otimes C^\top$ and $(B_1\otimes C_1)(B_2\otimes C_2)=(B_1B_2)\otimes(C_1C_2)$, applied factor by factor, the matrices $A^\top A$ of (a) and of two views and the matrix $\widetilde A^\top\widetilde A$ of (b) are the Kronecker products of the matrices $[y]_\times^\top[y]_\times$ and $yy^\top$ of their factors, so they are as stated, with $\alpha$ the product of the squared norms of the image points. In the same way, $U_{y^\perp}^\top U_{y^\perp}=I_2$ and $U_{y^\perp}U_{y^\perp}^\top=\Pi_y$ give $AA^\top=I_{16}$ and $A^\top A=\Pi_x\otimes\Pi_{x'}\otimes\Pi_{x''}\otimes\Pi_{x'''}$ for the matrix $A$ of (b).

Let $P$ and $P'$ be orthogonal projectors. By the same rules, $P\otimes P'$ is symmetric and idempotent, hence an orthogonal projector. Its range contains $y\otimes y'=(P\otimes P')(y\otimes y')$ for all $y\in\operatorname{range}P$ and $y'\in\operatorname{range}P'$, and it is spanned by the images $Pe\otimes P'e'$ of the vectors $e\otimes e'$, where $e$ and $e'$ run over the standard bases. Hence $\operatorname{range}(P\otimes P')=\operatorname{range}P\otimes\operatorname{range}P'$ and $\operatorname{rank}(P\otimes P')=\tr(P\otimes P')=\tr P\,\tr P'=\operatorname{rank}P\,\operatorname{rank}P'$, and by induction the same holds for more factors. Applied to the Kronecker products of $\Pi_y$ and $\Pi_y^\parallel$ in the statement, this shows that they are the orthogonal projectors $P_W$ onto the stated subspaces $W$, of dimension $1\cdot1=1$, $1\cdot2\cdot2=4$ and $2^4=16$.

Let now $A$ stand for any of the matrices of the statement, $\widetilde A$ included, so that $A^\top A=\alpha\,P_W$, with $\alpha=1$ for the orthonormal rows of (b). Since $v^\top A^\top Av=\norm{Av}^2$, we have $\ker A^\top A=\ker A$, so the row space of $A$ is $(\ker A)^\perp=(\ker A^\top A)^\perp=\operatorname{range}A^\top A=W$. Thus the rows of $A$ lie in $W$ and span it, and $\sum_i(a_i^\top w)^2=w^\top A^\top Aw=\alpha\,\norm w^2$ for all $w\in W$, which is the tight-frame property; no assumption on the image points is needed beyond their being nonzero. In particular $\operatorname{rank}A=\dim W$: exactly $\dim W$ of the trilinearities and of the quadrilinearities are linearly independent, and the $16$ rows of (b), being orthonormal, form an orthonormal basis of $W$.

Finally, if $S_1$ and $S_2$ are signed permutation matrices, then $(S_1AS_2)^\top(S_1AS_2)=S_2^\top A^\top AS_2=\alpha\,S_2^\top P_WS_2$, and $S_2^\top P_WS_2$ is the orthogonal projector onto $S_2^\top W$, a subspace of the same dimension. Hence the rows of $S_1AS_2$ form a tight frame of $S_2^\top W$ with the same frame bound $\alpha$, for any ordering of the entries and any sign convention.
\end{proof}

\subsection{Scale invariance of TTE}
\begin{proposition}[Invariance under scaling of single vectors]
\label{prop:scale-invariance}
Fix the initialization and the grouping. Replacing any raw vector $a_i$ of any correspondence by $\alpha a_i$ with $\alpha\ne0$ changes none of the distances, TME weights, selected sets and scatter matrices computed by \Cref{alg:residual} or by \Cref{alg:weight}.
\end{proposition}
\begin{proof}
After normalization, the corresponding $x_i$ becomes $\operatorname{sign}(\alpha)x_i$. All quadratic forms, outer products, squared residuals and group distances are unchanged, and induction over the iterations proves the claim. Where a step leaves a choice, because of equal distances, equal weights or equal eigenvalues, the possible choices are the same for both data sets, so the set of possible runs is unchanged.
\end{proof}

The raw ratio $\norm{V^\top Y}_F^2/\norm Y_F^2$ of a group matrix $Y$ is invariant under one common scaling of the group but not under different scalings of its columns: in $\R^2$ with $V=e_2$ and $Y=[e_1,e_2]$ the ratio is $1/2$, and it becomes $1/5$ when the first column is replaced by $2e_1$. This is why the normalization \eqref{eq:normalization} is applied to every vector. \Cref{sec:tight-frame-details} describes the one case, three views, in which our implementation uses the raw ratio instead.

\subsection{\texorpdfstring{Tight frames and the group distance}{Tight frames and the group distance}}
\label{sec:tight-frame-details}
Let $Y_j=A_j^\top\in\R^{D\times p}$ be the raw group matrix of a correspondence, $W_j$ its column span and $r=\dim W_j$. If the rows of $A_j$ form a tight frame, i.e., $Y_jY_j^\top=\alpha_jP_{W_j}$ for some $\alpha_j>0$ as in \Cref{prop:tight-frames}, then $\norm{Y_j}_F^2=\alpha_jr$, and the cyclic property of the trace gives, for every subspace $L$,
\begin{equation}
 \ndist(Y_j,L)^2=\frac{\norm{P_{L^\perp}Y_j}_F^2}{\norm{Y_j}_F^2}=\frac{\tr(P_{L^\perp}P_{W_j})}{r}.
 \label{eq:tight-frame-score}
\end{equation}
The distance of the raw group thus depends only on the subspace $W_j$ spanned by the vectors of the correspondence, and neither on the frame bound nor on the particular rows. For a hyperplane with unit normal $v$, as for a tensor estimate, it is $\norm{P_{W_j}v}^2/r$, where $\norm{P_{W_j}v}^2$ is the fraction of the energy of $v$ that falls inside $W_j$.

The distance of the normalized group $X_j$ of \eqref{eq:normalization} can differ from it. For every group and every subspace $L$,
\[
 \ndist(Y_j,L)^2=\sum_{i\in I_j}\frac{\norm{a_i}^2}{\norm{Y_j}_F^2}\,\norm{P_{L^\perp}x_i}^2,
 \qquad
 \ndist(X_j,L)^2=\frac1p\sum_{i\in I_j}\norm{P_{L^\perp}x_i}^2 ,
\]
with $x_i=a_i/\norm{a_i}$. Both are means of the squared distances of the unit vectors $x_i$ from $L$, weighted by the energies $\norm{a_i}^2$ for the raw group and equally for the normalized one, and both vanish exactly when $W_j\subseteq L$. They coincide when the $a_i$ have equal norms, as for two views ($p=1$) and for the orthonormal rows of four views. For three views the norms $\norm x\,\norm{([x']_\times)_{k,:}}\,\norm{([x'']_\times)_{l,:}}$ of the nine trifocal rows differ from row to row, the normalized rows are in general not a tight frame, and the distance of the normalized group depends on the nine rows and not only on $W_j$.

\textbf{What the implementation computes.} Our code does not form the normalized vectors. The update \eqref{eq:common-update} does not need them, since $\wT{i}(\Sigma)\,x_ix_i^\top=a_ia_i^\top/(a_i^\top\Sigma^{-1}a_i)$ whatever the length of $a_i$, and the distance is computed from the raw group, as $\ndist(Y_j,\widehat L)$. For two and four views this is \Cref{alg:residual} for the normalized vectors. For three views it is \Cref{alg:residual} for the raw trilinearities: the correspondences are ranked by the distance \eqref{eq:tight-frame-score}, which depends only on $W_j$, and not by the equally weighted mean over the nine normalized rows. All three-view results are for this ranking. With it, the invariance of \Cref{prop:scale-invariance} holds for a common scaling of the nine vectors of a correspondence, in particular for the scale of its homogeneous image points, but not for the scaling of a single vector.

In three views, the nine trilinear equations of a correspondence are built from isotropically normalized pixel coordinates of each view (centroid at the origin, mean distance $\sqrt2$; the tensor is estimated in these coordinates and transformed back). For $x'_3=1$, the third row of $[x']_\times$ is $(-x'_2,x'_1,0)$, and its norm is the distance of $x'$ from the origin, that is, from the centroid of the image points of its view. The three trilinearities that use this row vanish when $x'$ lies at the origin, and likewise for $x''$. A vanishing row contributes nothing to the raw distance or to the update, whose regularized term $a_ia_i^\top/(a_i^\top(\Sigma+10^{-10}I_D)^{-1}a_i+10^{-10})$ is then zero, so no row is divided by its norm. Close to the origin these rows are short, and their directions are sensitive to noise in the point; they carry little weight in the raw distance, but in the update, which does not depend on the length of a row unless its squared norm is of the order of $10^{-10}$, they count like any other row. The rows of the two- and four-view constructions never vanish. With normalized vectors, TTE is invariant to the scale of each equation (\Cref{prop:scale-invariance}); its deterministic analysis (\Cref{sec:deterministic}) applies to normalized and raw vectors alike, since \Cref{def:groups} allows vectors of any nonzero length.

We keep the nine trilinearities because they are the standard
construction \citep{Hartley_Zisserman_2004} and the one used by the trifocal code that our three-view baselines share, so that all methods see the same equations; by \eqref{eq:tight-frame-score} the ranking does not depend on this choice, which enters only through the TME weights.

\section{Deterministic recovery theory for TTE}
\label{sec:proof-deterministic}
Throughout, $\lampar=\lampar(\Sigma)$ and $\lamperp=\lamperp(\Sigma)$ are the quantities defined in \eqref{eq:snr}, so that $\SNR(\Sigma)=\lampar/\lamperp$.
\subsection{Proof of   \Cref{thm:residual-det}}\label{sec:proof_41}
The proof of \Cref{thm:residual-det} has three steps. Lemma~\ref{lem:schubasic} relates the scatter-matrix SNR to subspace accuracy and bounds the Tyler weights. Lemma~\ref{lem:residual-ranking} uses this accuracy to control the correspondence-selection errors, and Lemma~\ref{lem:common-contraction} shows that any selection satisfying these error bounds increases the SNR by a fixed factor. \Cref{thm:residual-det} then follows by induction.
\subsubsection{Schur complement, Tyler weights, and the angle bound}
\begin{lemma}[Basic Schur and weight estimates]
\label{lem:schubasic}
Let $\Sigma\succ0$ and recall that $ \wT{i}(\Sigma)=(x_i^\top\Sigma^{-1}x_i)^{-1}$. Then
\begin{align}
 \wT{i}(\Sigma)&\ge\frac{\lampar}{\norm{x_i}^2},&&i\in\Iin,\label{eq:inlieweight-bound}\\
 \wT{i}(\Sigma)&\le\frac{\lamperp}{\norm{\ULp^\top x_i}^2},&&\ULp^\top x_i\ne0.
 \label{eq:outlieweight-bound}
\end{align}
If $V\in\R^{D\times(D-d)}$ consists of orthonormal eigenvectors of the $D-d$ smallest eigenvalues of $\Sigma$ and $\widehat L$ is spanned by the remaining $d$ eigenvectors, then
\begin{equation}
 \norm{V^\top\UL}^2=\sin^2\angle(\widehat L,L_*)\le\min\{1,1/\SNR(\Sigma)\}.
 \label{eq:schuangle-lemma}
\end{equation}
In particular, $\SNR(\Sigma)>1$ implies $\lambda_d(\Sigma)>\lambda_{d+1}(\Sigma)$, i.e., $\Sigma$ has a strict eigengap between its $d$-th and $d+1$-th eigenvalues.
\end{lemma}
\begin{proof}
The quantities $\lampar$, $\lamperp$ and the angle bound \Cref{eq:schuangle-lemma} are from \citet[Section 3]{lerman2026ste}; we restate them for grouped data and include short proofs for completeness.

In the coordinates $L_*\oplus L_*^\perp$ write
\[
 \Sigma=\begin{pmatrix}A&B\\B^\top&C\end{pmatrix},\qquad \Sc=A-BC^{-1}B^\top, 
\]
so that $\lamperp=\norm C$ and $\lampar=\lambda_{\min}(\Sc)$.

For $x=(a,b)$ in the coordinates $L_*\oplus L_*^\perp$, block inversion gives
\begin{equation*}
 x^\top\Sigma^{-1}x=b^\top C^{-1}b+(a-BC^{-1}b)^\top\Sc^{-1}(a-BC^{-1}b).
\end{equation*}
For an inlier, $b=0$ and the right-hand side is at most {$\norm x^2/\lampar$}, proving \eqref{eq:inlieweight-bound}. For a vector with $b\ne0$ it is at least $\norm b^2/\norm C$. This proves \eqref{eq:outlieweight-bound}. The Schur factorization
\begin{equation*}
 \Sigma-\diag(\Sc,0)=\begin{pmatrix}BC^{-1}\\I_{D-d}\end{pmatrix}C\begin{pmatrix}C^{-1}B^\top&I_{D-d}\end{pmatrix}\succeq0
\end{equation*}
and the Courant--Fischer theorem give $\lambda_d(\Sigma)\ge\lampar$; the same theorem applied to the subspace $L_*^\perp$ gives $\lambda_{d+1}(\Sigma)\le\lamperp$. For the eigenvectors $V$ of the $D-d$ smallest eigenvalues,
\[
 \lampar\norm{V^\top\UL}^2\le\norm{V^\top\Sigma V}=\lambda_{d+1}(\Sigma)\le\lamperp.
\]
The equality in \eqref{eq:schuangle-lemma} is the standard identity between principal angles and projector differences for subspaces of equal dimension, since $\operatorname{span}(V)=\widehat L^\perp$. The strict eigengap follows from $\SNR(\Sigma)>1$, since this is equivalent to
$\lampar>\lamperp$.
\end{proof}

\subsubsection{\texorpdfstring{Ranking by {distance}}{Ranking by distance}}

\begin{lemma}[\texorpdfstring{{Ranking by distance}}{Ranking by distance}]
\label{lem:residual-ranking}
Let $0<\theta_0<\pi/4$ and
$\SNR(\Sigma)\ge1/\sin^2\theta_0$, and let $V$ and $\widehat L$
be as in \Cref{lem:schubasic}.
Every outlier correspondence satisfying
\[
\ndist(X_j,L_*)>\sin(2\theta_0)
\]
is strictly farther from $\widehat L$ than every inlier correspondence.
Let $\Chat$ denote any set of $m$ correspondences with the smallest
distances from $\widehat L$, as in the selection step of
\Cref{alg:residual}. If at most $t$ outlier correspondences satisfy
$\ndist(X_j,L_*)\le\sin(2\theta_0)$, then
\begin{equation*}
 |\Chat\cap\Cout|\le\nFP(t),\qquad
 |\Cin\setminus\Chat|\le\nFN(t),
\end{equation*}
with $\nFP,\nFN$ from
\eqref{eq:group-out-in-count}--\eqref{eq:group-in-out-count}.
\end{lemma}
\begin{proof}

The proof combines the SNR-angle bound \Cref{eq:schuangle-lemma} which follows \citet{lerman2026ste}, with a principal-angle argument showing that ranking by normalized distance separates inliers from non-ambiguous outliers. For $p=1$ the ranking coincides with that of SFMS \citep{lerman2018fms}; the extension to groups, and the resulting bounds $n_{\text{FP}}$ and $n_{\text{FN}}$, are specific to our setting.

Let $\theta_1$ be the largest principal angle between $\widehat L$ and $L_*$, so
$\sin\theta_1=\norm{V^\top\UL}$. By \Cref{lem:schubasic},
$\sin^2\theta_1\le1/\SNR(\Sigma)\le\sin^2\theta_0$, hence
$\theta_1\le\theta_0<\pi/4$.

If $j\in\Cin$, then $X_j=\UL\UL^\top X_j$, and therefore
$\ndist(X_j,\widehat L)\le\norm{V^\top\UL}=\sin\theta_1$.
For $j\in\Cout$, define $\phi_j\in[0,\pi/2]$ by
$\sin\phi_j=\ndist(X_j,L_*)$. Then
$\norm{\ULp^\top X_j}_F=\norm{X_j}_F\sin\phi_j$ and
$\norm{\UL^\top X_j}_F=\norm{X_j}_F\cos\phi_j$.
Since the largest principal angle between $\widehat L^\perp$ and
$L_*^\perp$ is also $\theta_1$,
$\sigma_{\min}(V^\top\ULp)=\cos\theta_1$, and thus
\[
\ndist(X_j,\widehat L)
\ge
\cos\theta_1\sin\phi_j-\sin\theta_1\cos\phi_j
=
\sin(\phi_j-\theta_1).
\]
If $\ndist(X_j,L_*)>\sin(2\theta_0)$, then
$\phi_j>2\theta_0\ge2\theta_1$, so
\[
\ndist(X_j,\widehat L)
\ge\sin(\phi_j-\theta_1)
>\sin\theta_1
\ge\ndist(X_{j'},\widehat L),
\qquad j'\in\Cin.
\]
Hence every non-ambiguous outlier is ranked after every inlier.

If $\Chat$ omits an inlier, every selected outlier is ambiguous, so
$|\Chat\cap\Cout|\le t$; otherwise
$|\Chat\cap\Cout|=m-\Nin$. Together with
$|\Chat\cap\Cout|\le m$ and $|\Chat\cap\Cout|\le\Nout$, this gives
\[
|\Chat\cap\Cout|
\le
\min\{m,\Nout,\max\{m-\Nin,t\}\}
=
\nFP(t).
\]
Finally,
$|\Cin\setminus\Chat|
=\Nin-m+|\Chat\cap\Cout|
\le\nFN(t)$.
\end{proof}

\subsubsection{Contraction}
\label{sec:proofs-contraction}
\begin{lemma}[Contraction for any selection within the error bounds]
\label{lem:common-contraction}
Let $\Sigma\succ0$, let $0\le t\le\Nout$, and let $\Chat$ be any set
of $m$ correspondences satisfying
$|\Chat\cap\Cout|\le\nFP(t)$ and $
|\Cin\setminus\Chat|\le\nFN(t).
$ Recall $M_j$ from \eqref{eq:common-update} and define
\[
T=\sum_{j\in\Chat}M_j(\Sigma)
+\gamma\sum_{j\notin\Chat}M_j(\Sigma),
\qquad
\Sigma^+=\frac{T}{\tr T}.
\]
If the stability condition \eqref{eq:frame-condition} holds for this
$t$, then
\[
\SNR(\Sigma^+)\ge\frac{\SNR(\Sigma)}{q(t)},
\]
where $q(t)<1$ is given by \eqref{eq:common-q}.
\end{lemma}
\begin{proof}
Under the standing assumption $0<\gamma<1$, all coefficients in $T$ are positive. Since the vectors span $\R^D$, $T\succ0$, so $\Sigma^+$ is well defined.

By \eqref{eq:inlieweight-bound}, the inlier contribution to the $(L_*,L_*)$ block,
\[
T_{\rm in}
=
\UL^\top\left(
\sum_{j\in\Cin\cap\Chat}M_j(\Sigma)
+\gamma\sum_{j\in\Cin\setminus\Chat}M_j(\Sigma)
\right)\UL,
\]
satisfies
\[
T_{\rm in}\succeq
\lampar\left[
\sum_{i\in\Iin}
\frac{\UL^\top x_ix_i^\top\UL}{\norm{x_i}^2}
-(1-\gamma)
\sum_{j\in\Cin\setminus\Chat}\sum_{i\in I_j}
\frac{\UL^\top x_ix_i^\top\UL}{\norm{x_i}^2}
\right].
\]
All remaining terms of $T$ are positive semidefinite.

Write $T$ in the coordinates $L_*\oplus L_*^\perp$. Since $T\succ0$,
its Schur complement $\Sc(T)$ is well defined. For $u\in\R^d$,
the variational characterization of the Schur complement gives
$u^\top\Sc(T)u
=
\min_{v\in\R^{D-d}}
\begin{pmatrix}u\\v\end{pmatrix}^{\!\top}
T
\begin{pmatrix}u\\v\end{pmatrix}$. Combining this identity with the lower bound on $T_{\rm in}$ and $|\Cin\setminus\Chat|\le\nFN(t)$ gives
\[
\lambda_{\min}(\Sc(T))
\ge
\lampar\bigl[\Perm-(1-\gamma)\Ain(\nFN(t))\bigr].
\]

Similarly, \eqref{eq:outlieweight-bound} and
$|\Chat\cap\Cout|\le\nFP(t)$ give
\[
\norm{T_{L_*^\perp,L_*^\perp}}
\le
\lamperp\bigl[
\gamma\Align+(1-\gamma)\Aout(\nFP(t))
\bigr].
\]
Therefore,
\[
\SNR(T)
\ge
\frac{\Perm-(1-\gamma)\Ain(\nFN(t))}
     {\gamma\Align+(1-\gamma)\Aout(\nFP(t))}
\,\SNR(\Sigma)
=
\frac{\SNR(\Sigma)}{q(t)}.
\]
The stability condition \eqref{eq:frame-condition} ensures that the denominator in \eqref{eq:common-q} is positive and that $q(t)<1$. Since $\SNR$ is invariant under positive scaling,
\[
\SNR(\Sigma^+)
=
\SNR\!\left(\frac{T}{\tr T}\right)
=
\SNR(T).
\]
\end{proof}
\subsubsection{Completion of the proof}
\begin{proof}[Proof of \Cref{thm:residual-det}]
Suppose $\SNR(\Sigma_k)\ge1/\sin^2\theta_0$. By
\Cref{lem:residual-ranking}, the set selected at iteration $k$ satisfies
the error bounds of \Cref{lem:common-contraction}, and hence
\[
\SNR(\Sigma_{k+1})
\ge \frac{\SNR(\Sigma_k)}{q(t)}
\ge \frac{1}{\sin^2\theta_0},
\]
since $q(t)<1$. Starting from \eqref{eq:residual-init}, induction therefore
gives
\[
\SNR(\Sigma_k)\ge\frac{\SNR(\Sigma_0)}{q(t)^k}
\ge\frac{1}{q(t)^k\sin^2\theta_0},
\qquad k\ge0,
\]
and every iterate is positive definite.

Moreover, $\SNR(\Sigma_k)\ge1/\sin^2\theta_0>2$, so
\Cref{lem:schubasic} gives a strict eigengap at $d$ and hence a uniquely
determined top-$d$ eigenspace. Using \eqref{eq:angle-bound},
\[
\sin^2\angle(\widehat L_k,L_*)
\le\frac{1}{\SNR(\Sigma_k)}
\le q(t)^k\sin^2\theta_0,
\]
which proves the result.
\end{proof}

\subsection{Oracle factors and anisotropic-coordinate recovery}
\label{sec:oracle-coordinates}

The next two results clarify the contraction mechanism behind
\Cref{thm:residual-det}. First, among the admissible correspondence
factors $c_j\in[\gamma,1]$, we identify the weighting that gives the
largest guaranteed one-step SNR gain: full weight on inliers and the
minimum allowed weight $\gamma$ on outliers. This is the oracle
weighting that TTE attempts to approximate by residual ranking.
Second, we extend \Cref{thm:residual-det} to transformed data $Ax_i$
under any invertible change of coordinates that preserves $L_*$ and
$L_*^\perp$. This allows the contraction to be analyzed in coordinates
adapted to anisotropic data, while the residual ranking remains in the
original coordinates.

\textbf{Oracle factors.}
The update \eqref{eq:common-update} is a special case of
\[
T(c)=\sum_{j=1}^N c_jM_j(\Sigma),
\qquad c_j\in[\gamma,1].
\]
For each inlier correspondence $j\in\Cin$ and outlier correspondence
$j\in\Cout$, respectively, define
\[
P_j:=
\sum_{i\in I_j}
\frac{\UL^\top x_ix_i^\top\UL}{\norm{x_i}^2},
\qquad
Q_j:=
\sum_{\substack{i\in I_j\\ \ULp^\top x_i\ne0}}
\frac{\ULp^\top x_ix_i^\top\ULp}
{\norm{\ULp^\top x_i}^2}.
\]
Then \eqref{eq:frame-eigenvalues} implies
\[
\Perm=\lambda_{\min}\Bigl(\sum_{j\in\Cin}P_j\Bigr),
\qquad
\Align=\norm{\sum_{j\in\Cout}Q_j}.
\]

\begin{proposition}[Oracle factors]
\label{prop:oracle}
Let $\Sigma\succ0$, $0<\gamma\le1$, and $c\in[\gamma,1]^N$.
Then
\begin{equation}
\begin{aligned}
 \SNR\bigl(T(c)\bigr)
 &\ge G(c)\,\SNR(\Sigma), \,\,\text{where}\,\,G(c)
 :=
 \frac{\lambda_{\min}\bigl(\sum_{j\in\Cin}c_jP_j\bigr)}
 {\bigl\lVert\sum_{j\in\Cout}c_jQ_j\bigr\rVert}.
\end{aligned}
\label{eq:oracle-gain}
\end{equation}
Moreover,
\[
G(c)\le\frac{\Perm}{\gamma\Align},
\]
with equality for the oracle factors
$c_j=1$ on $\Cin$ and $c_j=\gamma$ on $\Cout$.
For each $j\in\Cin$, $\SNR(T(c))$ is nondecreasing in $c_j$.
\end{proposition}

Thus the ideal weighting keeps the inliers at full weight and
down-weights every outlier by $\gamma$. TTE estimates this weighting
through residual ranking, while the selection errors are accounted for
by $q(t)$ in \eqref{eq:common-q}. Once every inlier ranks ahead of every
outlier, only the $\abs{m-\Nin}$ errors forced by an incorrect selected
count remain, so the contraction bound improves to $q(0)\le q(t)$.
When $m=\Nin$, TTE attains the oracle factors and
\[
q(0)=\frac{\gamma\Align}{\Perm},
\]
the reciprocal of the optimal guaranteed gain in
\Cref{prop:oracle}.

\textbf{Anisotropic coordinates.}
The ratio $\Perm/\Align$ depends on the coordinates and can be small
when the inlier directions are poorly spread. The Tyler weights,
however, are invariant under an invertible linear change of coordinates.
We therefore analyze the contraction after a transformation that acts
separately on $L_*$ and $L_*^\perp$, while the residual ranking itself
remains in the original coordinates.

Let
\[
A=\UL A_\parallel\UL^\top+\ULp A_\perp\ULp^\top,
\]
where $A_\parallel\in\R^{d\times d}$ and
$A_\perp\in\R^{(D-d)\times(D-d)}$ are invertible. Let
$\Perm^A$, $\Align^A$, $\Ain^A$, $\Aout^A$, and $q^A(t)$ denote
the quantities \eqref{eq:frame-eigenvalues},
\eqref{eq:in-profile}, \eqref{eq:out-profile}, and
\eqref{eq:common-q} for the transformed vectors $Ax_i$, and set
\[
c_A=\frac{\sigma_{\min}(A_\perp)^2}{\norm{A_\parallel}^2}.
\]

\begin{theorem}[Recovery of TTE in other coordinates]
\label{thm:coordinates}
Assume the model of \Cref{sec:model}, and let
$m$, $\gamma$, $\Sigma_0$, $\theta_0$, and $t$ be as in
\Cref{thm:residual-det}, except that the first condition in
\eqref{eq:residual-init} is replaced by
\[
\SNR(A\Sigma_0A^\top)
\ge
\frac{1}{c_A\sin^2\theta_0}.
\]
If the stability condition \eqref{eq:frame-condition} holds for the
vectors $Ax_i$ and this $t$, then $q^A(t)<1$ and every run of
\Cref{alg:residual} satisfies, for all $k\ge0$,
\begin{equation}
\begin{gathered}
 \SNR(A\Sigma_kA^\top)
 \ge
 q^A(t)^{-k}\SNR(A\Sigma_0A^\top),\\
 \sin^2\angle(\widehat L_k,L_*)
 \le
 q^A(t)^k\sin^2\theta_0.
\end{gathered}
\label{eq:coordinates-bound}
\end{equation}
\end{theorem}

Taking $A=I_D$ recovers \Cref{thm:residual-det}. To make the inlier
directions and the perpendicular outlier directions isotropic, assume
that they admit positive-definite Tyler scatter matrices
$\Sigma_{\rm in}$ and $\Sigma_{\rm out}$. Write
$a_i=\UL^\top x_i$, $b_i=\ULp^\top x_i$,
$\mathcal I_\perp=\{i\in\Iout:b_i\ne0\}$, and
$n_\perp=|\mathcal I_\perp|$. The Tyler equations are
\begin{equation}
\begin{aligned}
 \Sigma_{\rm in}
 &=\frac{d}{p\Nin}\sum_{i\in\Iin}
   \frac{a_i a_i^\top}{a_i^\top\Sigma_{\rm in}^{-1}a_i},\\
 \Sigma_{\rm out}
 &=\frac{D-d}{n_\perp}\sum_{i\in\mathcal I_\perp}
   \frac{b_i b_i^\top}{b_i^\top\Sigma_{\rm out}^{-1}b_i}.
\end{aligned}
\label{eq:tyler-equations}
\end{equation}
Normalize both scatters to largest eigenvalue one and take
$A_\parallel=\Sigma_{\rm in}^{-1/2}$ and
$A_\perp=\Sigma_{\rm out}^{-1/2}$. Multiplying the two equations
by the corresponding inverse square roots shows that the transformed
directional sums are $(p\Nin/d)I_d$ and
$(n_\perp/(D-d))I_{D-d}$. Thus
$\Perm^A=p\Nin/d$ and $\Align^A=n_\perp/(D-d)$, so
$\Perm^A/\Align^A\ge\dS$ because $n_\perp\le p\Nout$.
Equality holds when every outlier vector lies outside $L_*$.
When $m=\Nin$ and there are no ambiguous outliers, this gives
$q^A(0)=\gamma\Align^A/\Perm^A\le\gamma/\dS$, and the
stability condition holds whenever $\gamma<\dS$.

More generally, since
$\Ain^A(s),\Aout^A(s)\le ps$, the transformed stability condition is
implied by
\begin{equation}
 |m-\Nin|+2t
 <
 \frac{\Nin}{d}\,
 \frac{1-\gamma/\dS}{1-\gamma}.
 \label{eq:count-condition}
\end{equation}
Thus the transformed condition can be expressed using only the
inlier/outlier counts and dimensions. In the same coordinates,
\Cref{prop:oracle} gives an oracle SNR gain of at least $\dS/\gamma$.

For $0<\gamma<1$, the coordinate comparison
\eqref{eq:coordinates-transfer} below shows that the initialization
condition is implied by
$\SNR(\Sigma_0)\ge\kappa_{\rm in}\kappa_{\rm out}/\sin^2\theta_0$,
where $\kappa_{\rm in}$ and $\kappa_{\rm out}$ are the condition
numbers of $\Sigma_{\rm in}$ and $\Sigma_{\rm out}$;
$\kappa_{\rm out}=1$ for a hyperplane. The coordinate change is used
only in the analysis.
For $\gamma=1$, all factors agree and the update is TME. Under the
same positive-definite Tyler-scatter assumptions, the coordinate-change
argument and \Cref{prop:oracle} with all $c_j=1$ give an SNR gain of
at least $\dS$ in the transformed coordinates. Thus $\dS>1$
guarantees recovery from every positive-definite initialization,
with contraction factor at most $1/\dS$.

This distinction can be substantial for anisotropic data. In a simulation,
$\kappa_{\rm in}\approx270$ and
$\gamma\Align/\Perm=11.9$ in the original coordinates, so
\Cref{thm:residual-det} gives no contraction there, whereas the
$A$-transformed coordinate bound is $\gamma/\dS=0.30$.

\subsubsection{Proofs of \Cref{prop:oracle} and \Cref{thm:coordinates}}
\begin{proof}[Proof of \Cref{prop:oracle}]
The argument of \Cref{lem:common-contraction} applies with the
selection-dependent factors $\{1,\gamma\}$ replaced by arbitrary
$c_j\in[\gamma,1]$. Indeed, since $c_j\ge\gamma>0$ for every $j$ and
the vectors span $\R^D$, the weighted scatter $T(c)$ is positive
definite, so its Schur complement and $\SNR(T(c))$ are well defined.

By \eqref{eq:inlieweight-bound}, the inlier contribution to the \((L_*,L_*)\) block satisfies
\(T_{\rm in}\succeq \lampar\sum_{j\in\Cin}c_jP_j\).
For any \(u\in\R^d\), the variational characterization of the Schur complement gives
\[
u^\top\Sc(T(c))u
=\min_{v\in\R^{D-d}}
\binom{u}{v}^{\!\top}T(c)\binom{u}{v}
\ge
\lampar\,u^\top\Bigl(\sum_{j\in\Cin}c_jP_j\Bigr)u,
\]
because all remaining terms of \(T(c)\) are positive semidefinite and \(T_{\rm in}\) is supported on \(L_*\). Hence
\[
\lambda_{\min}(\Sc(T(c)))
\ge
\lampar\,\lambda_{\min}\Bigl(\sum_{j\in\Cin}c_jP_j\Bigr).
\]
By \eqref{eq:outlieweight-bound},
\(T(c)_{L_*^\perp,L_*^\perp}\preceq
\lamperp\sum_{j\in\Cout}c_jQ_j\).
Dividing the two bounds yields
\[
\kappa_1(T(c))
\ge
\frac{\lambda_{\min}(\sum_{j\in\Cin}c_jP_j)}
{\|\sum_{j\in\Cout}c_jQ_j\|}
\,\kappa_1(\Sigma)
=
G(c)\kappa_1(\Sigma),
\]
which proves \eqref{eq:oracle-gain}.

Since \(P_j,Q_j\succeq0\), \(c_j\le1\) on \(\Cin\) gives
\(\lambda_{\min}(\sum_{j\in\Cin}c_jP_j)\le\Perm\), while
\(c_j\ge\gamma\) on \(\Cout\) gives
\(\|\sum_{j\in\Cout}c_jQ_j\|\ge\gamma\Align\).
Therefore \(G(c)\le\Perm/(\gamma\Align)\), with equality for the oracle factors \(c_j=1\) on \(\Cin\) and \(c_j=\gamma\) on \(\Cout\).

Finally, if \(j\in\Cin\), then \(\operatorname{range}M_j(\Sigma)\subseteq L_*\). Increasing \(c_j\) therefore adds a positive semidefinite term only to the \((L_*,L_*)\) block, so
\(\Sc(T(c))\) is nondecreasing in the positive semidefinite order while \(T(c)_{L_*^\perp,L_*^\perp}\) is unchanged. Hence \(\kappa_1(T(c))\) is nondecreasing in each inlier factor \(c_j\).
\end{proof}

\begin{proof}[Proof of \Cref{thm:coordinates}]
The idea of the proof is to separate the two roles of the iterate. TTE performs its
residual ranking in the original coordinates, where the usual ranking
lemma applies, but we measure contraction after the block-preserving
change of coordinates $A$. A simple comparison between the two SNRs
then transfers a sufficiently large transformed SNR back to the
original coordinates and closes the induction.

Let $\widetilde x_i=Ax_i$ and
$\widetilde\Sigma_k=A\Sigma_kA^\top$. Since $A$ preserves
$L_*$ and $L_*^\perp$, the transformed data have the same inlier and
outlier correspondences and the same spanning properties. For any fixed
selected set, Tyler weights are invariant because
$\widetilde x_i^\top\widetilde\Sigma_k^{-1}\widetilde x_i
=x_i^\top\Sigma_k^{-1}x_i$. Hence the transformed update is
$AT_kA^\top$ up to normalization, and
\Cref{lem:common-contraction} gives
\begin{equation}
 \kappa_1(\widetilde\Sigma_{k+1})
 \ge
 \frac{\kappa_1(\widetilde\Sigma_k)}{q^A(t)}
 \label{eq:transformed-contraction}
\end{equation}
whenever the selected set satisfies its error bounds.

It remains to verify those bounds for the set selected in the original
coordinates. Since
$\Sc(A\Sigma A^\top)=A_\parallel\Sc(\Sigma)A_\parallel^\top$,
comparison of the numerator and denominator in the SNR gives
\begin{equation}
\begin{aligned}
 \SNR(\Sigma)
 &\ge \frac{\sigma_{\min}(A_\perp)^2}{\norm{A_\parallel}^2}
       \SNR(A\Sigma A^\top)
 =c_A\SNR(A\Sigma A^\top),\\
 \SNR(A\Sigma A^\top)
 &\ge \frac{\sigma_{\min}(A_\parallel)^2}{\norm{A_\perp}^2}
       \SNR(\Sigma).
\end{aligned}
\label{eq:coordinates-transfer}
\end{equation}
Thus $\SNR(\widetilde\Sigma_k)\ge1/(c_A\sin^2\theta_0)$ implies
$\SNR(\Sigma_k)\ge1/\sin^2\theta_0$, so
\Cref{lem:residual-ranking}, applied in the original coordinates,
gives the required selection-error bounds.

The initialization assumption starts this induction, and
\eqref{eq:transformed-contraction}, together with $q^A(t)<1$, preserves
it. Iteration gives the SNR bound in \eqref{eq:coordinates-bound};
the angle bound follows from \eqref{eq:angle-bound} and the first
inequality in \eqref{eq:coordinates-transfer}.
\end{proof}

\subsection{Finite-time separation, angle rate, and TME endpoints}
\label{sec:rates-endpoints}
This section shows that inliers and outliers become fully separated by
the residual ranking after finitely many iterations, improving the
contraction factor from $q(t)$ to $q(0)$. We then obtain a geometric
bound with factor $q(0)$ for the angle itself on a fixed data set.
Finally, we discuss the TME endpoints and a stronger stability
condition that guarantees recovery from every positive-definite
initialization.

\textbf{Finite-time separation and the angle rate.}
Let $\ndist_{\min}=\min_{j\in\Cout}\ndist(X_j,L_*)>0$ and
$\sin(2\theta_{\min})=\ndist_{\min}$, with
$0<\theta_{\min}\le\pi/4$. By \Cref{lem:residual-ranking}, every
inlier ranks ahead of every outlier once
$\SNR(\Sigma_k)>1/\sin^2\theta_{\min}$.
Under \Cref{thm:residual-det},
$\SNR(\Sigma_k)\ge q(t)^{-k}/\sin^2\theta_0$, so separation occurs
by iteration
\[
 K_{\rm sep}=
 \max\left\{0,\,
 \left\lfloor
 \frac{\log(\sin^2\theta_0/\sin^2\theta_{\min})}
      {\log(1/q(t))}
 \right\rfloor+1\right\}.
\]
This bound includes the case where the initialization already satisfies
the strict threshold. Thereafter the selection-error bounds hold with
$t=0$, and the SNR contraction improves from $q(t)$ to $q(0)$.

The general angle bound \eqref{eq:angle-bound} gives only
\[
\sin\angle(\widehat L_k,L_*)
\le
\SNR(\Sigma_k)^{-1/2},
\]
and therefore yields the square root of the SNR contraction rate. On a fixed data set, the structure of the update gives a sharper relation between the angle and the SNR. Define
\begin{equation}
 C_X=(D-d)\max_{\substack{i\in\Iout\\\ULp^\top x_i\ne0}}
 \frac{\norm{\UL^\top x_i}}{\norm{\ULp^\top x_i}}<\infty.
 \label{eq:cross-constant}
\end{equation}
For \(k\ge1\), only vectors with a nonzero \(L_*^\perp\) component contribute to the off-diagonal block \((\Sigma_k)_{L_*,L_*^\perp}\). Each such rank-one term contributes to this block at most the ratio in \eqref{eq:cross-constant} times its contribution to the trace of the \((L_*^\perp,L_*^\perp)\) block. Since
\(\tr(C)\le(D-d)\norm C\) for \(C\succeq0\) of size \(D-d\),
\[
 \norm{(\Sigma_k)_{L_*,L_*^\perp}}
 \le
 C_X\norm{(\Sigma_k)_{L_*^\perp,L_*^\perp}}.
\]

Write the top $d$ orthonormal eigenvectors of $\Sigma_k$ as
$(U_k^\top,W_k^\top)^\top$ in the coordinates
$L_*\oplus L_*^\perp$, with eigenvalues $\Lambda_k$, and write
$\Sigma_k=\begin{pmatrix}A_k&B_k\\B_k^\top&C_k\end{pmatrix}$.
The lower block of the eigenvalue equation gives
$W_k\Lambda_k-C_kW_k=B_k^\top U_k$. Since $\norm{U_k}\le1$,
\[
 \lambda_{\min}(\Lambda_k)\norm{W_k}
 \le\norm{W_k\Lambda_k}
 \le\norm{C_k}\norm{W_k}+\norm{B_k}.
\]
By \Cref{lem:schubasic},
$\lambda_{\min}(\Lambda_k)\ge\lampar(\Sigma_k)$ and
$\norm{C_k}=\lamperp(\Sigma_k)$. If $\SNR(\Sigma_k)>1$, the
preceding block bound therefore yields
\begin{equation}
 \sin\angle(\widehat L_k,L_*)
 =
 \norm{W_k}
 \le
 \frac{C_X}{\SNR(\Sigma_k)-1}.
 \label{eq:lineaprojectobound}
\end{equation}
Thus, after separation,
$\sin\angle(\widehat L_k,L_*)=O(q(0)^k)$ on a fixed data set.
The constant depends on the data, so this bound is not uniform over
samples. When $m=\Nin$, the selected set is $\Cin$ and
$q(0)=\gamma\Align/\Perm$, the reciprocal of the oracle gain in
\Cref{prop:oracle}. Under the positive-definite Tyler-scatter
assumptions of \Cref{cor:asymptotic-rate}, \Cref{sec:asymptotic-rate}
gives the asymptotic angle-rate bound $\gamma/\dS$.

\textbf{TME endpoints.}
If $\gamma=1$, $m=0$, or $m=N$, all groups receive the same factor, so
the normalized TTE update reduces to TME. In this case the ranking plays
no role, and the Schur estimates give
\begin{equation}
 \SNR(\Sigma_{k+1})
 \ge
 \frac{\Perm}{\Align}\,\SNR(\Sigma_k).
 \label{eq:TME-contraction}
\end{equation}
Hence $\Perm>\Align$ guarantees recovery from every positive-definite
initialization.

For isotropic data, $\Perm=p\Nin/d$ and
$\Align=p\Nout/(D-d)$, with the second identity requiring every
outlier vector to lie outside $L_*$. Thus $\Perm>\Align$ becomes
$\dS>1$, in agreement with \citet{zhang2016}. Under the
positive-definite Tyler-scatter assumptions of
\Cref{sec:oracle-coordinates}, the coordinate-change argument and the
Schur estimates give the same sufficient condition for anisotropic
data, without an initialization requirement.

The boundary case requires more care. When $\Perm=\Align$,
\eqref{eq:TME-contraction} only shows that the SNR is nondecreasing and
does not imply recovery. For example, in $\R^2$ with inliers
$\pm e_1$ and outliers $\pm e_2$, one has $\Perm=\Align=2$, while TME
initialized at $\diag(1/3,2/3)$ remains fixed and returns the wrong
line.

For ungrouped data ($p=1$), the sharper result
\citep[Theorem~4]{lerman2026sharp} covers the boundary regime. If
$\dS\ge1$ and
\begin{equation}
 \frac{\#\{i:x_i\in L\}}{\dim L}
 <
 \frac{\Nin}{d}
 \qquad
 \text{for every }L\ne L_*,\quad 1\le\dim L<D,
 \label{eq:TME-stability}
\end{equation}
then trace-normalized TME converges from every positive-definite
initialization to a rank-$d$ matrix whose range is $L_*$. This result
also applies to TTE at the endpoints above when $p=1$, including
$\dS=1$. It relies on the stronger stability condition
\eqref{eq:TME-stability} and does not follow from
\eqref{eq:TME-contraction}. Under the haystack model, the data are
almost surely in relative general position, and
\citet[Proposition~1]{lerman2026sharp} yields
\eqref{eq:TME-stability} for all sufficiently large samples with
$\dS\ge1$.

\textbf{Recovery from arbitrary initialization.}
The initialization condition can be removed if the stability condition is
strong enough to tolerate any selection. Indeed, taking $t=\Nout$
treats every outlier correspondence as ambiguous. Then
$\nFP(\Nout)=\min\{m,\Nout\}$, and the bounds
\eqref{eq:group-out-in-count}--\eqref{eq:group-in-out-count} hold for
every set of $m$ selected correspondences. Hence, if
\eqref{eq:frame-condition} holds with $t=\Nout$,
\Cref{lem:common-contraction} gives contraction from every
$\Sigma_0\succ0$.

A simpler sufficient condition for \eqref{eq:frame-condition} follows
from $\Ain(s),\Aout(s)\le ps$. Since
\[
\nFN(t)+\nFP(t)\le |m-\Nin|+2t,
\]
we have $
\Ain(\nFN(t))+\Aout(\nFP(t))
\le p\bigl(|m-\Nin|+2t\bigr)$ and it is enough that
\[
p\bigl(|m-\Nin|+2t\bigr)
<
\frac{\Perm-\gamma\Align}{1-\gamma}.
\]

\subsection{The asymptotic rate of TTE on fixed data}
\label{sec:asymptotic-rate}

The general angle bound in \Cref{thm:coordinates} controls
$\sin^2\angle(\widehat L_k,L_*)$ with a geometric factor $q$, giving
only the factor $\sqrt q$ for the angle. For $m=\Nin$, we combine
the fixed-data estimate \eqref{eq:lineaprojectobound} with Tyler
coordinates to obtain an asymptotic angle-rate bound $\gamma/\dS$.
This result is deterministic and allows grouped data.

Assume that the positive-definite Tyler scatters
$\Sigma_{\rm in}$ and $\Sigma_{\rm out}$ in
\eqref{eq:tyler-equations} exist, normalize both to largest eigenvalue
one, and set
\[
A=
\UL\Sigma_{\rm in}^{-1/2}\UL^\top
+
\ULp\Sigma_{\rm out}^{-1/2}\ULp^\top,
\qquad
\widetilde\SNR(\Sigma)=\SNR(A\Sigma A^\top).
\]

\begin{corollary}[Asymptotic rate of TTE]
\label{cor:asymptotic-rate}
Let $m=\Nin$ and $0<\gamma<\min\{1,\dS\}$, where
\[
\dS=\frac{\Nin/d}{\Nout/(D-d)},
\]
and let $\theta_{\min}$ be as in \Cref{sec:rates-endpoints}. If, for
some $k_0$,
\begin{equation}
 \widetilde\SNR(\Sigma_{k_0})
 >
 \frac{1}
 {\lambda_{\min}(\Sigma_{\rm in})\,\sin^2\theta_{\min}},
 \label{eq:asymptotic-rate-condition}
\end{equation}
then for all $k\ge k_0$ the selected set is $\Cin$ and
\[
\widetilde\SNR(\Sigma_{k+1})
\ge
\frac{\dS}{\gamma}\,
\widetilde\SNR(\Sigma_k).
\]
Moreover,
\begin{equation}
 \limsup_{k\to\infty}
 \bigl(\sin\angle(\widehat L_k,L_*)\bigr)^{1/k}
 \le
 \frac{\gamma}{\dS}.
 \label{eq:asymptotic-rate}
\end{equation}
Under the assumptions of \Cref{thm:residual-det},
\eqref{eq:asymptotic-rate-condition} holds for all sufficiently large
$k_0$.
\end{corollary}

\begin{proof}
For the Tyler change of coordinates, $c_A=\lambda_{\min}(\Sigma_{\rm in})$
and $\Perm^A/\Align^A\ge\dS$. By
\eqref{eq:asymptotic-rate-condition}, choose
$0<\theta_0<\theta_{\min}$ with
$\widetilde\SNR(\Sigma_{k_0})\ge1/(c_A\sin^2\theta_0)$.
Every outlier has
$\ndist(X_j,L_*)\ge\sin(2\theta_{\min})>\sin(2\theta_0)$,
so the ambiguity condition holds with $t=0$.
Since $m=\Nin$, the error bounds are
$\nFP(0)=\nFN(0)=0$, and the transformed stability condition holds
because $\gamma<\dS\le\Perm^A/\Align^A$.
Thus $q^A(0)=\gamma\Align^A/\Perm^A\le\gamma/\dS$.
Applying \Cref{thm:coordinates} and its estimate
\eqref{eq:transformed-contraction} from iteration $k_0$ shows that
$\Chatk=\Cin$ and
$\widetilde\SNR(\Sigma_{k+1})\ge(\dS/\gamma)\widetilde\SNR(\Sigma_k)$
for all $k\ge k_0$. By \eqref{eq:coordinates-transfer},
\[
 \SNR(\Sigma_k)
 \ge c_A\widetilde\SNR(\Sigma_k)
 \ge c_A(\dS/\gamma)^{k-k_0}\widetilde\SNR(\Sigma_{k_0}),
\]
and \eqref{eq:lineaprojectobound} gives \eqref{eq:asymptotic-rate}.
Finally, under \Cref{thm:residual-det}, $\SNR(\Sigma_k)\to\infty$.
The second inequality in \eqref{eq:coordinates-transfer} gives
$\widetilde\SNR(\Sigma_k)\ge\SNR(\Sigma_k)/\kappa_{\rm out}\to\infty$,
so \eqref{eq:asymptotic-rate-condition} eventually holds.
\end{proof}

The bound $q(0)=\gamma\Align/\Perm$ from
\Cref{sec:deterministic} is expressed in the original coordinates.
If every outlier vector lies outside $L_*$,
\eqref{eq:frame-vs-dssnr} gives $q(0)\ge\gamma/\dS$, so the
Tyler-coordinate bound is no larger. For general grouped data,
\Cref{cor:asymptotic-rate} still gives the upper bound
$\gamma/\dS$, but this comparison with $q(0)$ need not hold.
The asymptotic upper bound agrees with that of STE
\citep[Corollary~3.3]{lerman2026ste}. The distinction can be substantial
for anisotropic data: in simulations with noiseless inliers whose
covariance has condition number $200$, the ratio of successive angles
approached $\gamma/\dS$ even though $\gamma\Align/\Perm>1$ in the
original coordinates.

\section{Probabilistic recovery theory for TTE}
\label{sec:population-proofs}

This section derives probabilistic recovery guarantees from the
deterministic theory. \Cref{sec:limits} identifies the population quantities
that control contraction and the admissible initialization angle,
and \Cref{sec:C2} uses them to prove \Cref{thm:residual-prob}.
\Cref{sec:C3} extends the analysis to anisotropic Gaussian data and
dependence among vectors within a correspondence.
\Cref{sec:C4} establishes guarantees for initialization from a preliminary
subspace, the default scatter matrix, and spherical PCA.
\Cref{sec:C5} gives an explicit success-probability bound for finite
samples. \Cref{sec:C6} develops consequences for the selected fraction,
initialization angle, problem dimensions, and the number of iterations
needed to separate inliers from outliers.

\subsection{Worst-case bounds and the limiting contraction factor}
\label{sec:limits}
This subsection converts the deterministic quantities of
\Cref{thm:residual-det} into population quantities under the Gaussian
model. We first identify the limiting worst-case bounds and the
mismatch-distance distribution, then combine them into the limiting
contraction factor $Q$ and the admissible initialization angle
$\theta^\star$. We finally prove the uniform convergence needed to pass
from these population quantities back to finite samples.

\textbf{Worst-case directional contributions.}
To turn the deterministic contraction factor \eqref{eq:common-q} into
a population condition, we first identify the large-sample limits of
the worst-case directional contributions $\Ain$ and $\Aout$. These parameters measure how
strongly the most aligned subset of correspondences can concentrate
along a single direction.

For $a\ge2$, the squared projection of a uniformly distributed
direction in $\R^a$ onto a fixed unit vector has distribution
$\operatorname{Beta}(1/2,(a-1)/2)$. Accordingly, let
$Y_{a,1},\dots,Y_{a,p}$ be independent
$\operatorname{Beta}(1/2,(a-1)/2)$ variables and define
\[
Z_{a,p}=\frac1p\sum_{\ell=1}^pY_{a,\ell}.
\]
The population worst-case directional contribution for a fraction $\beta$ of the
correspondences is
\begin{equation}
 \Omega_{a,p}(\beta)
 =
 a\min_{u\in[0,1]}
 \bigl\{\beta u+\E(Z_{a,p}-u)_+\bigr\},
 \qquad
 \Omega_{1,p}(\beta)=\beta.
 \label{eq:group-pop-profile}
\end{equation}
Thus $\Omega_{a,p}(\beta)$ measures the normalized contribution of the
most aligned fraction $\beta$ of the correspondence groups.

The function $\Omega_{a,p}$ is continuous and strictly increasing on
$[0,1]$, with $\Omega_{a,p}(0)=0$, $\Omega_{a,p}(1)=1$, and
\begin{equation}
 \beta
 \le
 \Omega_{a,p}(\beta)
 \le
 \min\{a\beta,1\}.
 \label{eq:profile-bounds}
\end{equation}
The lower bound corresponds to the average contribution of a randomly
chosen fraction $\beta$; the larger value of $\Omega_{a,p}(\beta)$
accounts for choosing the most aligned correspondences.

\Cref{lem:uniform-profile} shows that the normalized finite-sample
quantities converge uniformly to these population functions:
\[
 \frac{\Ain(s)}{p\Nin/d}
 \longrightarrow
 \Omega_{d,p}\!\left(\frac{s}{\Nin}\right),
 \qquad
 \frac{\Aout(s)}{p\Nout/(D-d)}
 \longrightarrow
 \Omega_{D-d,p}\!\left(\frac{s}{\Nout}\right),
\]
uniformly in $s$. These limits will be used below to obtain the
population contraction factor $Q$ from the finite-sample factor $q$.

For $p=1$, write $\omega_a=\Omega_{a,1}$. For $a\ge2$ and
$0<\beta<1$, it has the representation
\begin{equation}
 \omega_a(\beta)
 =
 \beta+2z_{a,\beta}\,T'_{a-1}(z_{a,\beta}),
 \qquad
 z_{a,\beta}=T_{a-1}^{-1}(1-\beta/2),
 \label{eq:student-profile}
\end{equation}
where $T_{a-1}$ and $T'_{a-1}$ are the distribution function and density
of Student's $t$ distribution with $a-1$ degrees of freedom; the endpoint
values follow by continuity. For a hyperplane, $D-d=1$, so the outlier
bound is $\Omega_{1,p}(\beta)=\beta$.

\textbf{Distances of mismatches.}
We next quantify the ambiguous outliers in the second condition of
\eqref{eq:residual-init}. For Gaussian outliers,
$\ndist(X_j,L_*)^2$ is the mean of $p$ independent
$\operatorname{Beta}((D-d)/2,d/2)$ variables, as shown below. Let $F_p$ denote its
distribution function, which is continuous and strictly increasing on $[0,1]$. Then
$F_p\bigl(\sin^2(2\theta_0)\bigr)
$ is the probability that an outlier correspondence satisfies
$\ndist(X_j,L_*)\le\sin(2\theta_0)$, and hence is the limiting fraction
of ambiguous outliers appearing in \eqref{eq:residual-init}.

\textbf{Population contraction and the allowed  initialization angle.}
We now combine the population worst-case bounds with the distribution
of mismatch distances. Let $\famb\in[0,1]$ denote the limiting fraction
of outlier correspondences that are ambiguous. Dividing the
finite-sample selection-error bounds
\eqref{eq:group-out-in-count}--\eqref{eq:group-in-out-count} by $N$
gives the limiting bounds on the false-positive and false-negative
fractions
\begin{align}
 \fFP(\famb)
 &=
 \min\bigl\{\fsel,\,1-\fin,\,
 \max\{\fsel-\fin,(1-\fin)\famb\}\bigr\},
 \label{eq:pop-out-in}\\
 \fFN(\famb)
 &=
 \fin-\fsel+\fFP(\famb).
 \label{eq:pop-in-out}
\end{align}

Using the limits of $\Ain$ and $\Aout$ above, the finite-sample
contraction factor $q(t)$ in \eqref{eq:common-q} converges to
\begin{equation}
 Q(\famb)
 =
 \frac{
 \gamma+(1-\gamma)\,
 \Omega_{D-d,p}\bigl(\fFP(\famb)/(1-\fin)\bigr)}
 {\dS\bigl[
 1-(1-\gamma)\,
 \Omega_{d,p}\bigl(\fFN(\famb)/\fin\bigr)
 \bigr]}.
 \label{eq:pop-Q}
\end{equation}
Thus $Q(\famb)<1$ is the population analogue of the deterministic
contraction condition. The function $Q$ is continuous and
nondecreasing in $\famb$, with denominator at least $\dS\gamma$.
Define
\[
 \famb^\star
 =
 \sup\bigl(
 \{\famb\in[0,1]:Q(\famb)<1\}\cup\{0\}
 \bigr),
\]
the upper threshold for the fraction of ambiguous outliers permitted by
the population contraction condition.

It remains to convert this fraction into an initialization angle.
By the preceding paragraph,
$F_p\bigl(\sin^2(2\theta_0)\bigr)$ 
is the limiting fraction of outliers that are ambiguous at angle
$\theta_0$. The corresponding initialization-angle threshold is 
$\theta^\star\in[0,\pi/4]$ of \Cref{sec:probabilistic}, defined by
\begin{equation}
 \sin^2(2\theta^\star)
 =
 F_p^{-1}(\famb^\star).
 \label{eq:theta-star}
\end{equation} The guarantee applies to every $0<\theta_0<\theta^\star$. 
In particular, $\theta^\star>0$ if and only if $Q(0)<1$.

\textbf{Population worst-case bounds and their finite-sample limit.}
We now justify the population worst-case bounds introduced above and
show that they are the large-sample limits of the finite-sample
quantities $\Ain$ and $\Aout$.

For $a\ge2$, writing $u=g/\norm g$ with $g$ standard Gaussian
expresses $(v^\top u)^2$ as a ratio of independent chi-square variables
and proves the beta law stated above.
The same argument applied to the components of a Gaussian outlier in
$L_*^\perp$ and $L_*$ shows that $\ndist(X_j,L_*)^2$ is the mean of
$p$ independent $\operatorname{Beta}((D-d)/2,d/2)$ variables, as used
in the definition of $F_p$ above.

We next give a direct interpretation of $\Omega_{a,p}$. For $a\ge2$,
let $\zeta_{a,p}(\beta)$ be the $(1-\beta)$-quantile of $Z_{a,p}$.
Since $Z_{a,p}$ has a continuous distribution on $[0,1]$, the
minimization in \eqref{eq:group-pop-profile} gives
\begin{equation}
 \Omega_{a,p}(\beta)
 =
 a\,\E\!\left[
 Z_{a,p}\ind\{Z_{a,p}\ge\zeta_{a,p}(\beta)\}
 \right].
 \label{eq:profile-tail}
\end{equation}
Thus $\Omega_{a,p}(\beta)$ is the normalized contribution of the
upper $\beta$ fraction of the most aligned correspondence groups.
Together with $\E Z_{a,p}=1/a$, this representation proves the
endpoint values, continuity, strict monotonicity, and
\eqref{eq:profile-bounds}; the lower bound follows because the upper-tail
mean is at least the overall mean.
For $a=1$, every directional contribution is the same, so
$\Omega_{1,p}(\beta)=\beta$. Moreover, Jensen's inequality applied to
$(z-u)_+$ gives
\[
 \Omega_{a,p}(\beta)\le\Omega_{a,1}(\beta).
\]
This comparison alone does not order the admissible angles
$\theta^\star$ for different $p$, because the mismatch-distance
distribution $F_p$ also depends on $p$.

For $p=1$ and $a\ge2$, let
$Y_a\sim\operatorname{Beta}(1/2,(a-1)/2)$ and let $\zeta_a$ be its
$(1-\beta)$-quantile. Then
\begin{equation}
 \omega_a(\beta)
 =
 a\,\E\!\left[
 Y_a\ind\{Y_a\ge\zeta_a\}
 \right].
 \label{eq:beta-profile}
\end{equation}
Evaluating this upper-tail integral gives
\begin{equation}
 \omega_a(\beta)
 =
 \beta+
 \frac{2\sqrt{\zeta_a}(1-\zeta_a)^{(a-1)/2}}
 {\operatorname B(1/2,(a-1)/2)},
 \label{eq:beta-profile-integration}
\end{equation}
which is equivalent to the Student-$t$ representation
\eqref{eq:student-profile}. In particular,
\begin{equation}
 \omega_2(\beta)
 =
 \beta+\frac{\sin(\pi\beta)}{\pi},
 \qquad
 \omega_3(\beta)
 =
 1-(1-\beta)^3.
 \label{eq:profiles-small-dim}
\end{equation}

The following lemma provides the key link to the deterministic theory:
the finite-sample worst-case bounds converge uniformly to
$\Omega_{a,p}$.

\begin{lemma}[Uniform convergence of the worst-case bounds]
\label{lem:uniform-profile}
Let $u_{j,\ell}$, $j\in\{1,\dots,N\}$,
$\ell\in\{1,\dots,p\}$, be independent uniformly distributed vectors
on $\Sph^{a-1}$, with $a$ and $p$ fixed, and define
\[
 K_N(s)
 =
 \max_{\substack{S\subseteq\{1,\dots,N\}\\|S|\le s}}
 \Bigl\lVert
 \sum_{j\in S}\sum_{\ell=1}^p
 u_{j,\ell}u_{j,\ell}^\top
 \Bigr\rVert.
\]
Then, almost surely,
\[
 \max_{0\le s\le N}
 \left|
 \frac{K_N(s)}{pN/a}
 -
 \Omega_{a,p}(s/N)
 \right|
 \longrightarrow0.
\]
\end{lemma}

\begin{proof}[Proof of \Cref{lem:uniform-profile}]
Let $H_j=p^{-1}\sum_{\ell=1}^pu_{j,\ell}u_{j,\ell}^\top$. For a fixed unit vector $v$, the sum of the $s$ largest values of $v^\top H_jv$, divided by $N$, equals
\begin{equation*}
 \min_{b\in[0,1]}\Bigl\{\frac sNb+\frac1N\sum_{j=1}^N(v^\top H_jv-b)_+\Bigr\}.
\end{equation*}
The summands are bounded by one and uniformly Lipschitz in $(v,b)$ on the compact set $\Sph^{a-1}\times[0,1]$. Apply the strong law of large numbers on a finite net at each resolution and intersect the countably many events of probability one; Lipschitz continuity extends the convergence to all $(v,b)$ with an error that does not depend on $s/N$. Taking the maximum over $v$ and the minimum over $b$ keeps the error uniform. By rotational invariance, $v^\top H_jv$ has the law of $Z_{a,p}$, so the limit of the maximum is $\Omega_{a,p}(s/N)/a$; multiplying by $a$ proves the claim. For $a=1$ every $H_j=1$ and the identity is exact.
\end{proof}

\subsection{Proof of \texorpdfstring{\Cref{thm:residual-prob}}{Theorem 4.2}}\label{sec:C2}
The proof separates the general population condition $Q(0)<1$ from
the explicit sufficient condition for underselection. We first bound
the inlier contribution that remains after retaining an $\alpha$
fraction of the inliers, then state the Gaussian guarantee used below.

\begin{lemma}[Retained inlier contribution under underselection]
\label{lem:underselection}
For all integers $a\ge1$ and $p\ge1$ and all $0<\alpha\le1$,
\[
 1-\Omega_{a,p}(1-\alpha)
 \ge
 \frac{\pi\alpha^3}{6}.
\]
\end{lemma}
\begin{proof}
By Jensen's inequality,
$\Omega_{a,p}\le\Omega_{a,1}=\omega_a$ (\Cref{sec:limits}), so it suffices to consider
$p=1$. For $a=1$,
$1-\omega_1(1-\alpha)=\alpha\ge\pi\alpha^3/6$. For $a=2$,
\eqref{eq:profiles-small-dim} gives
$1-\omega_2(1-\alpha)=\alpha-\sin(\pi\alpha)/\pi
\ge\pi\alpha^3/6$, using
$x-\sin x\ge x^3/6-x^5/120\ge x^3/(6\pi)$ for $0\le x\le\pi$.

Now let $a\ge3$, let
$Y_a\sim\operatorname{Beta}(1/2,(a-1)/2)$, and let $\zeta$ be its
$\alpha$-quantile. By \eqref{eq:profile-tail},
\[
1-\omega_a(1-\alpha)
=a\,\E[Y_a\ind\{Y_a<\zeta\}]
=a\int_0^s t^2f(t)\,dt,
\quad
s=\sqrt\zeta,
\]
where
$f(t)=c_a(1-t^2)^{(a-3)/2}\le c_a$ and
$c_a=2\Gamma(a/2)/(\sqrt\pi\,\Gamma((a-1)/2))$.
Since $\int_0^s f=\alpha$, $s_0:=\alpha/c_a\le s$, and
\[
\int_0^s t^2f(t)\,dt
\ge
\int_0^{s_0}t^2f(t)\,dt
+s_0^2\int_{s_0}^sf(t)\,dt
\ge
c_a\int_0^{s_0}t^2\,dt
=\frac{\alpha^3}{3c_a^2}.
\]
Finally, log-convexity of $\Gamma$ gives
$c_a^2\le2(a-1)/\pi$, and hence
\[
1-\omega_a(1-\alpha)
\ge\frac{a\alpha^3}{3c_a^2}
\ge\frac{\pi a}{6(a-1)}\alpha^3
\ge\frac{\pi\alpha^3}{6}.
\]
\end{proof}
\begingroup
\renewcommand{\thetheorem}{\thesection.2a}
\renewcommand{\theHtheorem}{\thesection.2a}
\begin{proposition}[Gaussian recovery under the population condition]
\label{prop:gaussian-general}
Assume the Gaussian model of \Cref{sec:probabilistic} and
\eqref{eq:proportional}, with $0<\gamma<1$ and $Q(0)<1$.
Let $\theta^\star$ be defined by \eqref{eq:theta-star}.
For every $0<\theta_0<\theta^\star$, there is $0<\bar q<1$ such
that, with probability tending to one as $N\to\infty$, every
$\Sigma_0\succ0$ with $\SNR(\Sigma_0)\ge1/\sin^2\theta_0$ and
every run of \Cref{alg:residual} satisfy, for all $k\ge0$,
\[
 \SNR(\Sigma_k)\ge\bar q^{-k}\SNR(\Sigma_0),\qquad
 \sin^2\angle(\widehat L_k,L_*)\le\bar q^k\sin^2\theta_0.
\]
\end{proposition}
\endgroup
\addtocounter{theorem}{-1}
\begin{proof}
By \eqref{eq:theta-star}, $Q(0)<1$ implies $\theta^\star>0$.
Fix $0<\theta_0<\theta^\star$. Since
$F_p(\sin^2(2\theta_0))<\famb^\star$, choose
$\famb<\famb^\star$ such that
\begin{equation}
 F_p\bigl(\sin^2(2\theta_0)\bigr)<\famb,
 \qquad
 Q(\famb)<1.
 \label{eq:group-slack-choice}
\end{equation}
Let $t_N=\lfloor\famb\Nout\rfloor$. Then
$\nFP(t_N)/N\to\fFP(\famb)$ and
$\nFN(t_N)/N\to\fFN(\famb)$. By the law of large numbers and
\eqref{eq:group-slack-choice}, with probability tending to one, at
most $t_N$ outlier correspondences satisfy
$\ndist(X_j,L_*)\le\sin(2\theta_0)$.

Moreover,
\[
 \frac{\Perm}{p\Nin/d}\to1,
 \qquad
 \frac{\Align}{p\Nout/(D-d)}\to1,
\]
in probability, and \Cref{lem:uniform-profile} gives
\[
 \frac{\Ain(\nFN(t_N))}{p\Nin/d}
 \to
 \Omega_{d,p}\bigl(\fFN(\famb)/\fin\bigr),
 \qquad
 \frac{\Aout(\nFP(t_N))}{p\Nout/(D-d)}
 \to
 \Omega_{D-d,p}\bigl(\fFP(\famb)/(1-\fin)\bigr).
\]
Therefore $q(t_N)\to Q(\famb)<1$ in probability, and its denominator
is positive with probability tending to one.

Choose $Q(\famb)<\bar q<1$, and let $A_N$ be the event that the vectors
span as assumed, at most $t_N$ outliers are ambiguous, and
$q(t_N)\le\bar q$ with positive denominator. Then
$\Prob(A_N)\to1$. On $A_N$, \Cref{thm:residual-det} applies
simultaneously to every $\Sigma_0\succ0$ satisfying
$\SNR(\Sigma_0)\ge1/\sin^2\theta_0$, and yields
\[
 \SNR(\Sigma_k)
 \ge
 \bar q^{-k}\SNR(\Sigma_0),
 \qquad k\ge0.
\]
The angle estimate follows from \eqref{eq:angle-bound} and the
initialization condition. Since $\Prob(A_N)\to1$, the claim follows.
\end{proof}

\begin{proof}[Proof of \Cref{thm:residual-prob}]
Since $\fsel=\alpha\fin\le\fin$,
\eqref{eq:pop-out-in}--\eqref{eq:pop-in-out} give $\fFP(0)=0$ and
$\fFN(0)=(1-\alpha)\fin$. Thus \eqref{eq:pop-Q} and
\Cref{lem:underselection} give
\[
 Q(0)=\frac{\gamma}
 {\dS[1-(1-\gamma)\Omega_{d,p}(1-\alpha)]}
 \le\frac{\gamma}{\dS[\gamma+(1-\gamma)\pi\alpha^3/6]}
 =\frac{\bar\gamma_\alpha}{\dS}<1.
\]
The result follows from \Cref{prop:gaussian-general}; if the angle in
\eqref{eq:theta-star} equals $\pi/4$, any smaller positive angle can
be used in the theorem's statement. For matched fractions,
$\alpha=1$ gives $Q(0)=\gamma/\dS$, so the same argument applies
under the sharper condition $\gamma<\dS$.
\end{proof}

\subsection{Extensions beyond the isotropic independent model}\label{sec:C3}
\subsubsection{Anisotropic Gaussian inliers and outliers}
\label{sec:generalized-haystack}

The preceding Gaussian analysis assumes isotropic inlier and outlier
distributions. We now show that the same contraction argument extends
to the generalized haystack model of \citet{maunu2019well} after a
change of coordinates that whitens the inlier directions in $L_*$ and
the perpendicular outlier directions in $L_*^\perp$.

Assume that the inlier vectors are independent draws from
$\mathcal N(0,\Sigma_{\rm in}^{\rm pop})$, where
$\Sigma_{\rm in}^{\rm pop}$ has rank $d$ and range $L_*$, and that the
outlier vectors are independent draws from
$\mathcal N(0,\Sigma_{\rm out}^{\rm pop})$ with
$\Sigma_{\rm out}^{\rm pop}\succ0$, with each vector normalized to unit
length. Let
\[
S_\parallel=\UL^\top\Sigma_{\rm in}^{\rm pop}\UL,
\qquad
S_\perp=\ULp^\top\Sigma_{\rm out}^{\rm pop}\ULp,
\]
and let $\kappa_\parallel$ and $\kappa_\perp$ denote their condition
numbers. For a hyperplane, $D-d=1$ and hence $\kappa_\perp=1$.

Define as in \Cref{sec:limits}
$\famb^\star
=
\sup\bigl(
\{\famb\in[0,1]:Q(\famb)<1\}\cup\{0\}
\bigr),
$ with $Q$ given by \eqref{eq:pop-Q}. Let $\widetilde F_p$ denote the distribution function of
$\ndist(X_j,L_*)^2$ for an outlier correspondence, namely the mean of
$p$ independent copies of
\[
\frac{\norm{\ULp^\top g}^2}{\norm g^2},
\qquad
g\sim\mathcal N(0,\Sigma_{\rm out}^{\rm pop}).
\]
Define $\tilde\theta^\star\in[0,\pi/4]$ by
\[
\sin^2(2\tilde\theta^\star)
=
\widetilde F_p^{-1}(\famb^\star).
\]

\begin{corollary}[Anisotropic Gaussian inliers and outliers]
\label{cor:generalized-haystack}
Assume the model above and \eqref{eq:proportional}, with
$0<\gamma<1$ and $\famb^\star>0$. For every
$0<\theta_0<\tilde\theta^\star$, there exists $\bar q<1$ such that,
with probability tending to one as $N\to\infty$, every
$\Sigma_0\succ0$ satisfying
\[
\SNR(\Sigma_0)
\ge
\frac{\kappa_\parallel\kappa_\perp}{\sin^2\theta_0}
\]
and every run of \Cref{alg:residual} satisfy
\[
\sin^2\angle(\widehat L_k,L_*)
\le
\bar q^k\sin^2\theta_0,
\qquad k\ge0.
\]
\end{corollary}
\begin{proof}
Apply \Cref{thm:coordinates} with
$A_\parallel=S_\parallel^{-1/2}$ and
$A_\perp=S_\perp^{-1/2}$. For an inlier vector $x=g/\norm g$,
$Ag\sim\mathcal N(0,P_{L_*})$, so the direction of $Ax$ is uniform on
the unit sphere of $L_*$. For an outlier vector,
$\ULp^\top Ag=S_\perp^{-1/2}\ULp^\top g\sim\mathcal N(0,I_{D-d})$, so
the direction of $\ULp^\top Ax$ is uniform on
$\Sph^{D-d-1}$. Hence
$\Perm^A,\Align^A,\Ain^A,\Aout^A$ have the same joint law as in the
isotropic model.

Since
$\widetilde F_p(\sin^2(2\theta_0))<\famb^\star$, choose
$\famb<\famb^\star$ with
$\widetilde F_p(\sin^2(2\theta_0))<\famb$ and $Q(\famb)<1$, and set
$t_N=\lfloor\famb\Nout\rfloor$. As in the proof of
\Cref{prop:gaussian-general}, for any
$\bar q\in(Q(\famb),1)$, with probability tending to one the stability
condition holds for $Ax_i$ and $q^A(t_N)\le\bar q$; moreover, by the
law of large numbers, at most $t_N$ outlier correspondences satisfy
$\ndist(X_j,L_*)\le\sin(2\theta_0)$.

Finally,
$c_A=\lambda_{\min}(S_\parallel)/\lambda_{\max}(S_\perp)$, while
\eqref{eq:coordinates-transfer} gives
$\SNR(A\Sigma_0A^\top)\ge
[\lambda_{\min}(S_\perp)/\lambda_{\max}(S_\parallel)]\SNR(\Sigma_0)$.
Thus
$\SNR(\Sigma_0)\ge
\kappa_\parallel\kappa_\perp/\sin^2\theta_0$
implies
$\SNR(A\Sigma_0A^\top)\ge1/(c_A\sin^2\theta_0)$.
Therefore \Cref{thm:coordinates} yields
$\sin^2\angle(\widehat L_k,L_*)\le
\bar q^k\sin^2\theta_0$ for all $k\ge0$.
\end{proof}

For $\Sigma_{\rm in}^{\rm pop}=P_{L_*}$ and
$\Sigma_{\rm out}^{\rm pop}=I_D$, the result reduces to the isotropic
Gaussian setting of \Cref{prop:gaussian-general}. More generally, the
tolerated fraction $\famb^\star$ of ambiguous mismatches, the allowed
range of selected fractions (\Cref{sec:count-specializations}), and
the guaranteed contraction factor after separation are unchanged from
the isotropic model. Anisotropy affects the admissible initialization angle through
the mismatch-distance distribution $\widetilde F_p$, and it strengthens
the required initialization SNR by the factor
$\kappa_\parallel\kappa_\perp$.

{\subsubsection{Dependent vectors within a correspondence}
\label{sec:dependent-vectors}

The Gaussian model above assumes independence of all $pN$ vectors,
whereas the $p$ coefficient vectors generated by a multi-view
correspondence are generally dependent. The concentration argument
extends under independence across correspondences, provided the
population quantities are computed from the joint distribution within
each group. We therefore allow arbitrary dependence among the $p$
vectors within each correspondence.

Assume that the correspondence groups are independent, with the
inlier groups identically distributed and the outlier groups
identically distributed, and that \eqref{eq:proportional} holds. For a
correspondence $j$, let $\bar P_j=P_j/p$ and $\bar Q_j=Q_j/p$, where
$P_j$ and $Q_j$ are from \Cref{sec:deterministic}, that is,
\[
 \bar P_j=\frac1p\sum_{i\in I_j}
 \frac{\UL^\top x_ix_i^\top\UL}{\norm{x_i}^2},
 \qquad
 \bar Q_j=\frac1p\sum_{\substack{i\in I_j\\\ULp^\top x_i\ne0}}
 \frac{\ULp^\top x_ix_i^\top\ULp}
 {\norm{\ULp^\top x_i}^2}.
\]
Both have norm at most one. Let
$\mu_{\rm in}=\lambda_{\min}(\E\bar P_j)>0$ for an inlier group and
$\mu_{\rm out}=\norm{\E\bar Q_j}$ for an outlier group, and assume
$\E\bar Q_j\succ0$. Define
\begin{equation}
 \Psi_{\rm in}(\beta)
 =
 \max_{\norm v=1}\min_{b\in[0,1]}
 \bigl\{\beta b+\E(v^\top\bar P_jv-b)_+\bigr\},
 \label{eq:general-group-bound}
\end{equation}
and define $\Psi_{\rm out}$ analogously using $\bar Q_j$. Let $F$ be
the distribution function of $\ndist(X_j,L_*)^2$ for an outlier
correspondence. With $\fFP,\fFN$ from
\eqref{eq:pop-out-in}--\eqref{eq:pop-in-out}, define
\[
 Q(\famb)
 =
 \frac{(1-\fin)\bigl[
 \gamma\mu_{\rm out}
 +(1-\gamma)\Psi_{\rm out}
   (\fFP(\famb)/(1-\fin))\bigr]}
 {\fin\bigl[
 \mu_{\rm in}
 -(1-\gamma)\Psi_{\rm in}
   (\fFN(\famb)/\fin)\bigr]}
\]
when the denominator is positive, and $Q(\famb)=\infty$ otherwise.
Finally, let
$\famb^\star=\sup(\{\famb\in[0,1]:Q(\famb)<1\}\cup\{0\})$ and
\[
 \theta^\star
 =
 \sup\bigl\{\theta\in(0,\pi/4):
 F(\sin^2(2\theta))<\famb^\star\bigr\},
\]
with $\theta^\star=0$ if this set is empty.

\begin{corollary}[Recovery with within-correspondence dependence]
\label{cor:dependent}
Under the assumptions above, suppose $0<\gamma<1$ and
$\theta^\star>0$. For every $0<\theta_0<\theta^\star$, there exists
$0<\bar q<1$ such that, with probability tending to one as $N\to\infty$,
every $\Sigma_0\succ0$ satisfying
$\SNR(\Sigma_0)\ge1/\sin^2\theta_0$ and every run of
\Cref{alg:residual} satisfy
\[
 \sin^2\angle(\widehat L_k,L_*)
 \le \bar q^k\sin^2\theta_0,
 \qquad k\ge0.
\]
\end{corollary}

\begin{proof}
By the law of large numbers,
$\Perm/(p\Nin)\to\mu_{\rm in}$ and
$\Align/(p\Nout)\to\mu_{\rm out}$ almost surely. The argument of
\Cref{lem:uniform-profile} applies to any independent, identically
distributed positive semidefinite matrices $H_j$ with $\norm{H_j}\le1$:
uniformly in $s$ and $\norm v=1$, the sum of the $s$ largest values of
$v^\top H_jv$, divided by the number of groups, converges almost surely
to
$\min_{b\in[0,1]}\{(s/N)b+\E(v^\top H_1v-b)_+\}$.
Consequently,
\[
 \frac{\Ain(s)}{p\Nin}
 \to\Psi_{\rm in}(s/\Nin),
 \qquad
 \frac{\Aout(s)}{p\Nout}
 \to\Psi_{\rm out}(s/\Nout)
\]
uniformly in $s$. In particular, $\Psi_{\rm in}$ and
$\Psi_{\rm out}$ are continuous and nondecreasing.

Fix $0<\theta_0<\theta^\star$. By the definition of
$\theta^\star$ and monotonicity of $F$,
$F(\sin^2(2\theta_0))<\famb^\star$, so choose
$\famb$ with
$F(\sin^2(2\theta_0))<\famb<\famb^\star$ and $Q(\famb)<1$, and let
$t_N=\lfloor\famb\Nout\rfloor$. Then the law of large numbers gives,
with probability tending to one, at most $t_N$ outlier
correspondences satisfying
$\ndist(X_j,L_*)\le\sin(2\theta_0)$. Moreover,
$\nFP(t_N)/N\to\fFP(\famb)$ and
$\nFN(t_N)/N\to\fFN(\famb)$, so the uniform limits above imply
$q(t_N)\to Q(\famb)<1$ in probability and its denominator is positive
with probability tending to one.

Choose $Q(\famb)<\bar q<1$. Since
$\E\bar P_j\succ0$ and $\E\bar Q_j\succ0$, the spanning assumptions
also hold with probability tending to one. Thus, on an event whose
probability tends to one, \Cref{thm:residual-det} applies
simultaneously to every admissible initialization and every run, and
gives
$\sin^2\angle(\widehat L_k,L_*)\le
\bar q^k\sin^2\theta_0$ for all $k\ge0$.
\end{proof}

For independent Gaussian vectors, $\mu_{\rm in}=1/d$, $\mu_{\rm out}=1/(D-d)$, $\Psi_{\rm in}=\Omega_{d,p}/d$, $\Psi_{\rm out}=\Omega_{D-d,p}/(D-d)$ and $F=F_p$, and the corollary reduces to \Cref{prop:gaussian-general}. For other group distributions these expectations may require numerical evaluation; since they involve only one correspondence, they can be estimated by simulation for a given distribution of scene points, cameras and mismatches. The corollary combines with \Cref{thm:coordinates} in the same way as \Cref{cor:generalized-haystack}.}

\subsection{Initialization}\label{sec:C4}
\subsubsection{Initialization from a preliminary subspace}
\begin{lemma}[Initialization from a preliminary subspace]
\label{lem:ridge}
For two $d$-dimensional subspaces $\widehat L,L_*$ with $e=\sin\angle(\widehat L,L_*)$ and any $\alpha>0$,
\begin{equation}
 \SNR(P_{\widehat L}+\alpha I_D)=\frac{\alpha(1+\alpha)}{(\alpha+e^2)^2}.
 \label{eq:ridge-identity}
\end{equation}
If $e\le\eta$ and $\alpha=\eta^2$, then
\begin{equation}
 \SNR(P_{\widehat L}+\eta^2I_D)\ge\frac{1+\eta^2}{4\eta^2},\qquad
 \frac{1+\eta^2}{4\eta^2}\ge\frac1{\sin^2\theta}\iff\eta\le\frac{\sin\theta}{\sqrt{4-\sin^2\theta}}
 \label{eq:ridge-conversion}
\end{equation}
for $0<\theta\le\pi/2$.
\end{lemma}
{The identity \eqref{eq:ridge-identity} is (8) of \citet{lerman2026ste}; we include its short proof for completeness.}
\begin{proof}
The $(L_*^\perp,L_*^\perp)$ block of $P_{\widehat L}+\alpha I_D$ has largest eigenvalue $\alpha+e^2$. Moreover $(P_{\widehat L}+\alpha I_D)^{-1}=\alpha^{-1}I_D-[\alpha(1+\alpha)]^{-1}P_{\widehat L}$, and the $(L_*,L_*)$ block of this inverse is the inverse of the Schur complement. The smallest eigenvalue of $(P_{\widehat L})_{L_*,L_*}$ is $1-e^2$, so the largest eigenvalue of the inverse Schur complement is $(\alpha+e^2)/[\alpha(1+\alpha)]$. Dividing the smallest eigenvalue of the Schur complement by the norm of the $(L_*^\perp,L_*^\perp)$ block proves \eqref{eq:ridge-identity}, and substituting $e\le\eta$ and $\alpha=\eta^2$ proves \eqref{eq:ridge-conversion}. Note that $\eta$ is an upper bound on the error $e$, not the error itself.
\end{proof}

{\begin{corollary}[Initialization from a preliminary subspace]
\label{cor:ridge-init}
Under the assumptions of \Cref{prop:gaussian-general}, let $\theta^\star$ be the angle \eqref{eq:theta-star} and let $\eta>0$ satisfy
\begin{equation}
 \frac{4\eta^2}{1+\eta^2}<\sin^2\theta^\star.
 \label{eq:residual-ridge-radius}
\end{equation}
Then, with probability tending to one as $N\to\infty$, the iterates of \Cref{alg:residual} satisfy $\angle(\widehat L_k,L_*)\to0$ from $\Sigma_0=P_{\widehat L}+\eta^2I_D$, for every $d$-dimensional subspace $\widehat L$ with $\sin\angle(\widehat L,L_*)\le\eta$, including subspaces computed from the data.
\end{corollary}
\begin{proof}
Let $\theta_0<\theta^\star$ be the angle with $\sin^2\theta_0=4\eta^2/(1+\eta^2)$. By \Cref{lem:ridge}, $\SNR(\Sigma_0)\ge(1+\eta^2)/(4\eta^2)=1/\sin^2\theta_0$, and \Cref{prop:gaussian-general} applies with this $\theta_0$.
\end{proof}
For a hyperplane, $\widehat L=\hat v^\perp$ for a preliminary tensor $\hat v$, for instance the output of RANSAC or of STE, and \Cref{cor:ridge-init} says how accurate $\hat v$ has to be for the guarantee to apply (also see the column ``prelim.'' of \Cref{tab:fmatrix}).}

{\subsubsection{Initializations covered by the guarantee}
\label{sec:covered-init}
\Cref{prop:gaussian-general} is local, and $I_D/D$, which has SNR one, does not satisfy its initialization condition. In the model of \Cref{sec:probabilistic}, two initializations that need no prior estimate are covered: the default of \Cref{alg:residual}, which is the scatter matrix of the vectors, and the matrix of \Cref{lem:ridge} at the subspace of spherical PCA, the principal subspace of the vectors.

\begin{corollary}[The default initialization]
\label{cor:default-init}
Assume Gaussian inliers and outliers and \eqref{eq:proportional} with
$\fsel=\fin$, and let $0<\gamma<\min\{1,\dS\}$. Let
$\Sigma_0=S_N/\tr(S_N)$, where $S_N=\sum_i x_ix_i^\top$.
For every $0<\theta_0<\theta^\star$, there exist an integer $K$
and $\bar q<1$ such that, with probability tending to one as
$N\to\infty$,
\[
 \sin^2\angle(\widehat L_k,L_*)
 \le
 \bar q^{\,k-K}\sin^2\theta_0,
 \qquad k\ge K.
\]
\end{corollary}
\begin{proof}
Here $\theta^\star>0$, because $\fsel=\fin$ gives $Q(0)=\gamma/\dS<1$.

\emph{The limit of large samples.} For $\rho\ge1$ let $\Sigma(\rho)=(\rho P_{L_*}+P_{L_*^\perp})/(\rho d+D-d)$, which has trace one and SNR $\rho$. For a unit vector $x$ with $s=\norm{\ULp^\top x}^2$, its TME weight is $w=\rho/[(\rho d+D-d)((1-s)+s\rho)]$. Let $M(\rho)$ be $\fin$ times the expectation of $wxx^\top$ for a vector of an inlier correspondence plus $\gamma(1-\fin)$ times that for a vector of an outlier correspondence. A vector of an inlier correspondence has $s=0$ and is uniformly distributed on the unit sphere of $L_*$, so its expectation of $xx^\top$ is $P_{L_*}/d$. For a vector of an outlier correspondence, given $s$ the directions of $\UL^\top x$ and $\ULp^\top x$ are independent and uniformly distributed, so $\E[wxx^\top]=\E[w(1-s)]P_{L_*}/d+\E[ws]P_{L_*^\perp}/(D-d)$. Hence $M(\rho)$ is a positive multiple of $\Sigma(\Phi(\rho))$ with
\begin{equation*}
 \Phi(\rho)=\frac{D-d}{d}\cdot\frac{\fin\rho+\gamma(1-\fin)\,\E\bigl[\rho(1-s)/((1-s)+s\rho)\bigr]}{\gamma(1-\fin)\,\E\bigl[\rho s/((1-s)+s\rho)\bigr]}\ \ge\ \frac{\dS}{\gamma}\,\rho,
\end{equation*}
where $s\sim\operatorname{Beta}((D-d)/2,d/2)$; the inequality holds because $\rho s/((1-s)+s\rho)\le1$ and the second term of the numerator is nonnegative. Let $\rho_0=1+\fin D/((1-\fin)d)$ and $\rho_{k+1}=\Phi(\rho_k)$, so that $\rho_k\ge(\dS/\gamma)^k\rho_0\to\infty$ and $\rho_k>1$.

\emph{The iterates follow this limit.} We show by induction that $\Sigma_k\to\Sigma(\rho_k)$ in probability for every fixed $k$. For $k=0$, $S_N/(pN)\to(\fin/d)P_{L_*}+((1-\fin)/D)I_D$ almost surely, which is a positive multiple of $\Sigma(\rho_0)$. Suppose $\Sigma_k\to\Sigma(\rho_k)$. Since $\rho_k>1$, the top $d$ eigenvectors of $\Sigma(\rho_k)$ span $L_*$ and are separated from the others by a gap, so $\theta_1=\angle(\widehat L_k,L_*)\to0$ in probability. By the proof of \Cref{lem:residual-ranking}, when $\theta_1<\pi/4$ every inlier correspondence has $\ndist(X_j,\widehat L_k)\le\sin\theta_1$ and every outlier correspondence with $\ndist(X_j,L_*)>\sin(2\theta_1)$ is farther from $\widehat L_k$ than all inlier correspondences. Hence, by \eqref{eq:group-out-in-count}--\eqref{eq:group-in-out-count}, the selected set differs from $\Cin$ in at most $|m-\Nin|+2t$ correspondences, where $t$ is the number of outlier correspondences with $\ndist(X_j,L_*)\le\sin(2\theta_1)$. Since $F_p$ is continuous with $F_p(0)=0$ and $\theta_1\to0$, $t/N\to0$ in probability, and $(m-\Nin)/N\to0$ by assumption. The weights are at most one, because $x_i^\top\Sigma_k^{-1}x_i\ge1/\lambda_1(\Sigma_k)\ge1$ for a unit vector and a matrix of trace one. Therefore $T_k$ differs in norm by $o_P(N)$ from the matrix $T_k^{\rm o}$ in which inlier correspondences have factor one and outlier correspondences have factor $\gamma$. The weight $(x^\top\Sigma^{-1}x)^{-1}$ is Lipschitz in $\Sigma$ near $\Sigma(\rho_k)$, uniformly in the unit vector $x$, so $T_k^{\rm o}/(pN)$ differs by $o_P(1)$ from the same matrix with the weights of $\Sigma(\rho_k)$, which converges to $M(\rho_k)$ by the law of large numbers. Hence $\Sigma_{k+1}=T_k/\tr(T_k)\to M(\rho_k)/\tr M(\rho_k)=\Sigma(\rho_{k+1})$ in probability.

\emph{Conclusion.} Fix $K$ with $\rho_K>1/\sin^2\theta_0$. The SNR is continuous at the positive definite matrix $\Sigma(\rho_K)$, so $\SNR(\Sigma_K)\ge1/\sin^2\theta_0$ with probability tending to one, and \Cref{prop:gaussian-general}, applied to the run that starts at $\Sigma_K$, gives the claim.
\end{proof}

In the large-sample limit, the SNR follows the population recursion
$\rho_{k+1}\ge(\dS/\gamma)\rho_k$ from the first iteration, as for the
oracle factors of \Cref{prop:oracle}. Thus the default initialization
need not start with a large SNR: it suffices that its subspace gives an
asymptotically correct ranking, after which the iterations amplify the
SNR until the local recovery guarantee applies. In a simulation with
$4\cdot10^5$ correspondences, the SNRs of the first three iterates
agreed with $\rho_1,\rho_2,\rho_3$ to within four percent.

A second data-driven initialization is obtained from spherical PCA.
Since its principal subspace consistently estimates $L_*$ in the isotropic
Gaussian model, the ridge construction of \Cref{lem:ridge} eventually
satisfies the local initialization condition.

\begin{corollary}[Initialization at spherical PCA]
\label{cor:covered-init}
Assume Gaussian inliers and outliers and \eqref{eq:proportional},
with $0<\gamma<1$ and $\theta^\star>0$. Let $\widehat L_N$ be
spanned by the top $d$ eigenvectors of $\sum_i x_ix_i^\top$ and set
$\eta_N=N^{-1/4}$. For every fixed
$0<\theta_0<\theta^\star$, there exists $\bar q<1$ such that, with
probability tending to one as $N\to\infty$, \Cref{alg:residual}
initialized with
$\Sigma_0=P_{\widehat L_N}+\eta_N^2I_D$ satisfies
\[
 \sin^2\angle(\widehat L_k,L_*)
 \le
 \bar q^k\sin^2\theta_0,
 \qquad k\ge0.
\]
\end{corollary}
\begin{proof}
The vectors have unit length and are independent, so $S_N=(pN)^{-1}\sum_ix_ix_i^\top$ is an average of independent matrices of Frobenius norm one, and $\E\norm{S_N-\E S_N}_F^2\le1/(pN)$. Its mean is $\E S_N=(\Nin/N)P_{L_*}/d+(\Nout/N)I_D/D$, whose top $d$ eigenvectors span $L_*$ with eigengap $\Nin/(Nd)\to\fin/d>0$. By Chebyshev's inequality and the Davis--Kahan theorem \citep{davis1970rotation}, $\sin\angle(\widehat L_N,L_*)=O_P(N^{-1/2})$, so $\sin\angle(\widehat L_N,L_*)\le\eta_N$ with probability tending to one. On this event \Cref{lem:ridge} gives $\SNR(\Sigma_0)\ge(1+\eta_N^2)/(4\eta_N^2)$, which is at least $1/\sin^2\theta_0$ for all large $N$. \Cref{prop:gaussian-general} covers every such $\Sigma_0$, including those computed from the data, and gives $\SNR(\Sigma_k)\ge\bar q^{-k}/\sin^2\theta_0$; the claim follows from \eqref{eq:angle-bound}.
\end{proof}
Both corollaries use the isotropy of the outliers, which makes the principal subspace of the vectors consistent; for anisotropic outliers they do not apply. In simulations of the model of \Cref{tab:fmatrix} with \(N=1000\), \(f_{\rm sel}=f_{\rm in}\), and \(\gamma=0.05\), both the default-scatter and spherical-PCA initializations converged in all trials for \(f_{\rm in}\in\{0.4,0.5,0.6,0.7,0.8\}\). By contrast, at \(f_{\rm in}=0.4\), initialization at \(I_D/D\), with an independent uniformly random initial normal used for the first ranking, failed in approximately \(25\%\) of the trials.}

\subsection{Finite-sample recovery guarantee}\label{sec:C5}

The preceding results are asymptotic in $N$. We next give a
finite-sample version with an explicit success probability. It combines
concentration bounds for $\Perm$ and $\Align$ with a concentration bound
for the number of ambiguous outlier correspondences, and then applies
\Cref{thm:residual-det}.

\begin{corollary}[Recovery with an explicit probability]
\label{cor:finite-residual}
Fix $0\le m\le N$ and $0<\gamma<1$. Under the independent isotropic Gaussian model of \Cref{sec:probabilistic}, suppose $p\Nin\ge d$ and $p\Nout\ge D-d$. Fix $0<\theta_0<\pi/4$, $0<\varepsilon<1$ and $u>0$, let
\begin{equation*}
 f_{\theta_0}=F_p\bigl(\sin^2(2\theta_0)\bigr),\quad t=\min\{\Nout,\lceil\Nout(f_{\theta_0}+u)\rceil\},
\end{equation*}
and let $\nFP,\nFN$ be the bounds \eqref{eq:group-out-in-count}--\eqref{eq:group-in-out-count} for this $t$. If
\begin{equation}
 (1-\varepsilon)\frac{\Nin}d>\gamma(1+\varepsilon)\frac{\Nout}{D-d}+(1-\gamma)(\nFN+\nFP),
 \label{eq:finite-frame-condition}
\end{equation}
then with probability at least
\begin{equation}
 1-d\,e^{-\varepsilon^2p\Nin/(2d)}-(D-d)\,e^{-\varepsilon^2p\Nout/(3(D-d))}-e^{-2\Nout u^2}
 \label{eq:finite-success-prob}
\end{equation}
every $\Sigma_0\succ0$ with $\SNR(\Sigma_0)\ge1/\sin^2\theta_0$ makes \Cref{alg:residual} converge to $L_*$.
\end{corollary}
\begin{proof}
The rank-one matrices $\UL^\top x_ix_i^\top\UL$ of the inliers and $\ULp^\top x_ix_i^\top\ULp/\norm{\ULp^\top x_i}^2$ of the outliers have norm one and expectations $I_d/d$ and $I_{D-d}/(D-d)$. The matrix Chernoff bounds of \citet[Corollary 5.2]{tropp2012} give $\Perm\ge(1-\varepsilon)p\Nin/d$ and $\Align\le(1+\varepsilon)p\Nout/(D-d)$ outside events of probability at most the first two exponential terms of \eqref{eq:finite-success-prob}; the simplified exponents use $(1-\varepsilon)\log(1-\varepsilon)+\varepsilon\ge\varepsilon^2/2$ and $(1+\varepsilon)\log(1+\varepsilon)-\varepsilon\ge\varepsilon^2/3$. The indicators of $\ndist(X_j,L_*)\le\sin(2\theta_0)$ are independent Bernoulli variables with mean $f_{\theta_0}$, so by Hoeffding's inequality their sum is at most $t$ outside an event of probability $e^{-2\Nout u^2}$ (if $t=\Nout$ this is automatic). The bounds $\Ain(\nFN)\le p\nFN$ and $\Aout(\nFP)\le p\nFP$ together with \eqref{eq:finite-frame-condition} imply \eqref{eq:frame-condition}; the spanning assumptions hold almost surely; and a union bound with \Cref{thm:residual-det} completes the proof. If $t=\Nout$, the conclusion holds for every $\Sigma_0\succ0$, as in \Cref{sec:deterministic}.
\end{proof}
\subsection{Consequences and parameter dependence}\label{sec:C6}

The population condition $Q(\famb)<1$ yields several more concrete
consequences. We first characterize the certified range of selected
fractions, allowing both underselection and overselection. We then
specialize to matched counts to obtain a simple admissible
initialization angle without solving the defining root equation. Next,
we examine how the population worst-case bound behaves for small error
fractions and in high dimension. Finally, we relate the closest outlier
to the number of iterations required for strict separation, obtaining
an $O(\log N)$ separation time under geometric SNR growth.

\subsubsection{The certified interval of selected fractions}
\label{sec:count-specializations}

The selected fraction need not match the true inlier fraction:
both underselection and overselection are allowed within a nontrivial
interval around $\fin$. If $0<\gamma<\dS<1$, then
$Q(0)<1$, equivalently $\theta^\star>0$, if and only if
$\fsel\in(f_-,f_+)$, where\begin{equation}
 \begin{aligned}
 f_-&=\fin\Bigl[1-\Omega_{d,p}^{-1}\Bigl(\frac{\dS-\gamma}{\dS(1-\gamma)}\Bigr)\Bigr],\\
 f_+&=\fin+(1-\fin)\,\Omega_{D-d,p}^{-1}\Bigl(\frac{\dS-\gamma}{1-\gamma}\Bigr),
 \end{aligned}
 \label{eq:pi-interval}
\end{equation}
and for such $\fsel$ the fraction $\famb^\star$ is the unique root of
\begin{equation}
 \Omega_{D-d,p}(\famb)+\dS\,\Omega_{d,p}\Bigl(\frac{\fin-\fsel+(1-\fin)\famb}{\fin}\Bigr)=\frac{\dS-\gamma}{1-\gamma},
 \label{eq:root-equation}
\end{equation}
taken in the interval $\bigl(\max\{0,(\fsel-\fin)/(1-\fin)\},\min\{1,\fsel/(1-\fin)\}\bigr)$.
\begin{proof}
If $\fsel\le\fin$, then $\fFP(0)=0$ and $\fFN(0)=\fin-\fsel$, so
\begin{equation*}
 Q(0)<1\iff\Omega_{d,p}(1-\fsel/\fin)<\frac{\dS-\gamma}{\dS(1-\gamma)},
\end{equation*}
which by the strict monotonicity of $\Omega_{d,p}$ is the same as $\fsel>f_-$. If $\fsel\ge\fin$, then $\fFP(0)=\fsel-\fin$ and $\fFN(0)=0$, and the condition becomes
\begin{equation*}
 \Omega_{D-d,p}\Bigl(\frac{\fsel-\fin}{1-\fin}\Bigr)<\frac{\dS-\gamma}{1-\gamma},
\end{equation*}
which is $\fsel<f_+$. The arguments of the inverse bounds lie strictly between zero and one, so $0<f_-<\fin<f_+<1$.

For $\fsel\in(f_-,f_+)$ let $v_-=\max\{0,(\fsel-\fin)/(1-\fin)\}$ and $v_+=\min\{1,\fsel/(1-\fin)\}$. On $(v_-,v_+)$ the caps in \eqref{eq:pop-out-in} are inactive and $\fFP(\famb)=(1-\fin)\famb$, so $Q(\famb)=1$ is the same as \eqref{eq:root-equation}, whose left-hand side is strictly increasing. At $v_-$ the factor equals $Q(0)<1$. At $v_+$ either every outlier may be selected ($\fFP=1-\fin$) or every inlier may be unselected ($\fFN=\fin$), and in both cases $Q(v_+)\ge1/\dS>1$. By continuity there is a unique root in $(v_-,v_+)$, and monotonicity on $[0,1]$ identifies it with $\famb^\star$.
\end{proof}
The endpoints $f_\pm$ are where this sufficient condition stops applying, not thresholds at which the algorithm is known to fail.

\subsubsection{Matched counts and an angle without root finding}
\label{sec:matched}
Let $p=1$, $\fsel=\fin$ and $0<\gamma<\dS<1$. Since $(1-\fin)/\fin=(D-d)/(\dS d)$, \eqref{eq:root-equation} becomes
\begin{equation*}
 \omega_{D-d}(\famb)+\dS\,\omega_d\Bigl(\frac{(D-d)\famb}{\dS d}\Bigr)=\frac{\dS-\gamma}{1-\gamma},
\end{equation*}
with its unique root in $(0,\min\{1,\dS d/(D-d)\})$. Let $\famb^0=(\dS-\gamma)/(2(D-d)(1-\gamma))$. This value lies in that interval, and \eqref{eq:profile-bounds} gives
\begin{equation*}
 \omega_{D-d}(\famb^0)+\dS\,\omega_d\Bigl(\frac{(D-d)\famb^0}{\dS d}\Bigr)\le2(D-d)\famb^0=\frac{\dS-\gamma}{1-\gamma},
\end{equation*}
so $\famb^0\le\famb^\star$, and the angle $\theta_{\rm simple}$ defined by $\sin^2(2\theta_{\rm simple})=F_1^{-1}(\famb^0)$ satisfies $\theta_{\rm simple}\le\theta^\star$ by \eqref{eq:theta-star}. Thus every $0<\theta_0<\theta_{\rm simple}$ is certified by \Cref{prop:gaussian-general}, without solving a root equation.

A selected fraction that converges to $\fin$ only means $(m_N-\Nin)/N\to0$; on every finite sample the count may still be off. Once the ranking is strict, the selected set equals $\Cin$ if and only if $m_N=\Nin$. For either choice, the guaranteed contraction factor after separation, denoted by $q_N(0)$ for a sample of size $N$, tends to $\gamma/\dS$, because the remaining error fractions vanish and the functions $\Omega$ are continuous at zero.

\textbf{The case $\dS=1/2$.}
With $\dS=1/2$ and $\fsel=\fin=d/(2D-d)$, for $0<\gamma<1/2$ the root $\famb^{\rm half}(\gamma)=\famb^\star$ solves
\begin{equation}
 2\,\omega_{D-d}(\famb^{\rm half})+\omega_d\Bigl(\frac{2(D-d)\famb^{\rm half}}d\Bigr)=\frac{1-2\gamma}{1-\gamma},
 \label{eq:half-root}
\end{equation}
with $0<\famb^{\rm half}<\min\{1,d/(2(D-d))\}$, and $\sin^2(2\theta^\star)=F_1^{-1}(\famb^{\rm half})$. The right-hand side of \eqref{eq:half-root} decreases strictly in $\gamma$, so the root and $\theta^\star$ decrease as well. For $\gamma\ge1/2$, $Q(0)=2\gamma\ge1$ and the theorem gives no positive angle; this says nothing about whether the iteration fails.
\subsubsection{Two limits of the worst-case bound}
For fixed $a\ge2$, the upper-tail representation \eqref{eq:beta-profile} gives $\omega_a(\beta)/(a\beta)=\E[Y_a\mid Y_a\ge\zeta_a(\beta)]\to1$ as $\beta\downarrow0$, and for $a=1$ the identity $\omega_1(\beta)=\beta$ is exact. Thus
\begin{equation}
 \omega_a(\beta)\sim a\beta\qquad(\beta\downarrow0,\ a\text{ fixed}).
 \label{eq:fixed-dim-tail}
\end{equation}
For fixed $0<\beta<1$, on the other hand, the Student quantile and density in \eqref{eq:student-profile} converge to their normal limits, so
\begin{equation}
 \lim_{a\to\infty}\omega_a(\beta)=\omega_\infty(\beta):=\beta+2z_\beta\phi(z_\beta),
 \label{eq:normal-profile-limit}
\end{equation}
with $z_\beta=\Phi^{-1}(1-\beta/2)$ and $\Phi,\phi$ the standard normal distribution function and density. The Mills ratio gives $\omega_\infty(\beta)\sim2\beta\log(1/\beta)$ as $\beta\downarrow0$. The approximation \eqref{eq:fixed-dim-tail} holds for fixed $a$ and is not uniform as $a\to\infty$; taking the dimension limit first gives the small-$\beta$ behavior $2\beta\log(1/\beta)$ instead.

\subsubsection{Sample size and the time to strict separation}
\label{sec:separation-time}

Consider the ungrouped Gaussian model ($p=1$), and let
$\ndist_{\min}$ be the smallest distance of an outlier from $L_*$, as
in \Cref{sec:rates-endpoints}. Since the squared distance has
distribution function $F_1$, its lower tail satisfies
\begin{equation}
 F_1(r)\sim C_{D,d}\,r^{(D-d)/2},
 \qquad
 C_{D,d}
 =
 \Bigl[
 \tfrac{D-d}{2}
 \operatorname B\!\left(\tfrac{D-d}{2},\tfrac d2\right)
 \Bigr]^{-1}.
 \label{eq:beta-lowetail}
\end{equation}
Independence then gives
$\Prob\{\Nout^{2/(D-d)}\ndist_{\min}^2>s\}
\to\exp(-C_{D,d}s^{(D-d)/2})$ for every $s>0$.
Thus fixed quantiles of $\ndist_{\min}^2$ are of order
$\Nout^{-2/(D-d)}$. In particular, for a hyperplane
($D-d=1$), the closest mismatch typically has squared distance of order
$\Nout^{-2}$ from $L_*$. Moreover, for every $\xi>0$, a union bound
gives
$\Prob\{\ndist_{\min}^2\le
\Nout^{-(2/(D-d)+\xi)}\}
=O(\Nout^{-\xi(D-d)/2})$.

Suppose now that there are events $E_{\Nout}$ with
$\Prob(E_{\Nout})\to1$ such that, on $E_{\Nout}$,
$1/\SNR(\Sigma_k)\le\bar R\bar q^k$ for fixed
$0<\bar q<1$ and $0<\bar R<\infty$. TTE achieves strict inlier--outlier
separation once
$1/\SNR(\Sigma_k)<\sin^2\theta_{\min}$, where
$\sin^2\theta_{\min}
=(1-\sqrt{1-\ndist_{\min}^2})/2
\ge\ndist_{\min}^2/4$.
Hence, outside an event of probability
$O(\Nout^{-\xi(D-d)/2})$, it is enough that
$\bar R\bar q^k<\frac14\Nout^{-(2/(D-d)+\xi)}$, which holds after
$O(\log\Nout)$ iterations. The resulting failure probability is at most
\[
 \Prob(E_{\Nout}^c)
 +
 O\!\left(\Nout^{-\xi(D-d)/2}\right).
\]
Thus the closest mismatch approaches $L_*$ polynomially with sample
size, whereas geometric SNR growth reaches strict separation in only
logarithmically many iterations. Since the events $E_{\Nout}$ come
from a recovery guarantee with a fixed margin, this argument does not
by itself give an explicit sample size for the asymptotic
high-probability results.

\section{The weight-ranked variant \texorpdfstring{\TTEw}{TTE-w}}
\label{sec:weight-variant}
\subsection{Definition}
\TTEw{} (\Cref{alg:weight}) ranks individual vectors by their TME weights instead of ranking correspondences by their distances: it selects the $m$ vectors with the largest $\wT{i}(\Sigma_k)$ and otherwise uses the update \eqref{eq:common-update}. It needs neither the dimension $d$ nor the grouping. We analyze it in the \emph{ungrouped case}, in which every vector is its own correspondence ($p=1$): there are $N$ unit vectors, $\Nin$ inliers in $L_*$ and $\Nout$ outliers, every one of which lies off $L_*$, and $\ndist(x_i,L_*)=\norm{\ULp^\top x_i}$. Unlike TTE, \TTEw{} needs unit vectors, because the TME weights it ranks by change when a vector is rescaled. The bounds $\Ain,\Aout$, the counts $\nFP,\nFN$ and the rate $q(t)$ of \Cref{sec:deterministic} are taken with $p=1$ (so $\Ain(s),\Aout(s)\le s$), and $\Perm,\Align$ are as in \eqref{eq:frame-eigenvalues}. When TTE itself is run with groups of size one, the two methods differ only in their ranking.

\begin{algorithm}[ht]
\caption{\TTEw{}: trimmed Tyler iteration ranked by TME weights (no $d$, no groups, different weights than TTE)}
\label{alg:weight}
\begin{algorithmic}[1]
\REQUIRE Unit vectors $\{x_i\}_{i=1}^N\subset\R^D$, down-weighting factor $0<\gamma<1$, estimated number of inliers $0\le m\le N$, maximum number of iterations $K\ge1$, initialization $\Sigma_0\succ0$.
\FOR{$k=0,\dots,K-1$}
 \STATE $\wT{i}\gets(x_i^\top\Sigma_k^{-1}x_i)^{-1}$ for all $1\le i\le N$.
 \STATE $\Chat\gets$ the $m$ vectors with the largest $\wT{i}$.
 \STATE $T\gets\sum_{i\in\Chat}\wT{i}x_ix_i^\top+\gamma\sum_{i\notin\Chat}\wT{i}x_ix_i^\top$;\quad $\Sigma_{k+1}\gets T/\tr(T)$.
\ENDFOR
\RETURN $\Sigma_K$ (and its eigendecomposition if requested).
\end{algorithmic}
\end{algorithm}

\textbf{In what sense is \TTEw{} dimension-free?}
Every iterate of \TTEw{} is computed without $d$ or $\Nin$. The guarantees below concern the span of its top $d$ eigenvectors, with the true $d$ used only in the analysis; extracting that subspace from the output, or building a starting matrix from a preliminary subspace, does require $d$. We make no claim about estimating $d$ from the spectrum of the output, and the pilot rule of \Cref{sec:pi-selection} is not dimension-free either, since it computes distances.

\textbf{Connection to outlier screening with Tyler weights.}
Goes, Lerman and Nadler~\citeyearpar[Sec.~7.3 and Appendix~A.5]{goes2020robust}
use regularized Tyler weights to identify outliers among
unit-normalized observations. They estimate the center and spread
of the inlier weights, remove observations whose weights fall
outside a two-sided interval, and recompute the estimator on the
retained data. Figure~4 of that paper illustrates this screening
procedure.

TTE-w also uses Tyler weights to guide selection, but incorporates
the selection into every scatter update: the $m$ largest weights
receive factor $1$, and the remaining weights receive factor
$\gamma>0$, with the selection recomputed at the next iteration.
The choice of the largest weights is supported by our subspace
model: the ranking lemma below shows that every outlier satisfying
$\ndist(x_i,L_*)^2>\SNR(\Sigma)^{-1}$ has smaller weight than
every inlier. In the elliptical contamination model
of~\citet{goes2020robust}, outlier weights can also be larger,
which motivates their two-sided screening. The results below
establish recovery guarantees for the iterative ranking and
reweighting of TTE-w.

\subsection{Recovery on fixed data}
\begin{lemma}[Ranking by weights]
\label{lem:weight-ranking}
In the ungrouped case let $\SNR(\Sigma)\ge1/\sin^2\theta_0$ for some $\theta_0\in(0,\pi/2]$. Every inlier has $\wT{i}\ge\lampar$. Every outlier at an angle larger than $\theta_0$ from $L_*$, i.e., with $\norm{\ULp^\top x_i}^2>\sin^2\theta_0$, has $\wT{i}<\lampar$ and therefore ranks below every inlier. If at most $t$ outliers are within angle $\theta_0$ of $L_*$, every set $\Chat$ of $m$ vectors with the largest weights satisfies
\begin{equation*}
 |\Chat\cap\Iout|\le\nFP(t),\qquad|\Iin\setminus\Chat|\le\nFN(t).
\end{equation*}
\end{lemma}
\begin{proof}
The first claim is \eqref{eq:inlieweight-bound}. For an outlier with $\norm{\ULp^\top x_i}^2>\sin^2\theta_0\ge\lamperp/\lampar$, \eqref{eq:outlieweight-bound} gives $\wT{i}\le\lamperp/\norm{\ULp^\top x_i}^2<\lampar$. The counting argument of \Cref{lem:residual-ranking}, with vectors in place of correspondences, gives the bounds for every tie-breaking rule.
\end{proof}

\begin{theorem}[Recovery of \TTEw{} on fixed data]
\label{thm:weight-det}
Consider the ungrouped case. Choose $0\le m\le N$, $0<\gamma<1$ and $\Sigma_0\succ0$, and suppose there are an angle $0<\theta_0\le\pi/2$ and an integer $0\le t\le\Nout$ such that
\begin{equation*}
 \SNR(\Sigma_0)\ge\frac1{\sin^2\theta_0},\qquad\#\{i\in\Iout:\norm{\ULp^\top x_i}^2\le\sin^2\theta_0\}\le t.
\end{equation*}
If the stability condition \eqref{eq:frame-condition} holds for this $t$ with $p=1$, every run of \Cref{alg:weight} satisfies $\SNR(\Sigma_{k+1})\ge\SNR(\Sigma_k)/q(t)$, hence $\SNR(\Sigma_k)\ge q(t)^{-k}\SNR(\Sigma_0)\to\infty$, and \eqref{eq:angle-bound} holds. Neither the iteration nor its count $m$ involves $d$ or $\Nin$.
\end{theorem}
\begin{proof}
If $\SNR(\Sigma_k)\ge1/\sin^2\theta_0$, \Cref{lem:weight-ranking} gives the error bounds for the set selected at iteration $k$, and \Cref{lem:common-contraction} with groups of size one gives $\SNR(\Sigma_{k+1})\ge\SNR(\Sigma_k)/q(t)$ with $q(t)<1$. Induction keeps the iterates in the region $\SNR\ge1/\sin^2\theta_0$, all iterates are positive definite, and \Cref{lem:schubasic} proves \eqref{eq:angle-bound}; the top $d$ eigenvectors are uniquely determined once $q(t)^{-k}\SNR(\Sigma_0)>1$.
\end{proof}
The two variants use different thresholds for ambiguous outliers: for the same initialization angle $\theta_0$, an outlier is ambiguous for \TTEw{} when it is within $\theta_0$ of $L_*$ and for TTE when it is within $2\theta_0$. This is why the angle guaranteed below for \TTEw{} is twice that of TTE. After separation, \TTEw{} has the rate $q(0)$ with $p=1$, and the rate \eqref{eq:lineaprojectobound} for the angle applies without change.

\subsection{Recovery for Gaussian inliers and outliers}
\begin{theorem}[Recovery of \TTEw{} for Gaussian inliers and outliers]
\label{thm:weight-prob}
Assume Gaussian inliers and outliers in the ungrouped case ($p=1$) and \eqref{eq:proportional}, with $0<\gamma<1$ and $\theta^\star>0$ for the angle \eqref{eq:theta-star} with $p=1$, and fix $0<\theta_0<2\theta^\star$. There is $\bar q<1$ such that, with probability tending to one, every $\Sigma_0\succ0$ with $\SNR(\Sigma_0)\ge1/\sin^2\theta_0$ and every run of \Cref{alg:weight} satisfy $\SNR(\Sigma_k)\ge\bar q^{-k}/\sin^2\theta_0$ for all $k$. If $d$ is available for the initialization, $\Sigma_0=P_{\widehat L}+\eta^2I_D$ with $\sin\angle(\widehat L,L_*)\le\eta$ has the same guarantee whenever
\begin{equation}
 \frac{4\eta^2}{1+\eta^2}<\sin^2(2\theta^\star).
 \label{eq:weight-ridge-radius}
\end{equation}
\end{theorem}
\begin{proof}
By the strong law of large numbers and \Cref{lem:uniform-profile}, the statistics $\Perm,\Align$, the bounds $\Ain,\Aout$ and the empirical distribution of $\ndist(x_i,L_*)=\norm{\ULp^\top x_i}$ converge almost surely to their limits. For any fixed tolerance, the event $A_N$ on which the corresponding finite-sample approximations hold therefore has $\Prob(A_N)\to1$, and $A_N$ depends only on the data. Fix $\theta_0<2\theta^\star$. By \eqref{eq:theta-star}, $\sin^2\theta_0<F_1^{-1}(\famb^\star)$, so we can choose $\famb$ with
\begin{equation*}
 F_1(\sin^2\theta_0)<\famb<\famb^\star,\qquad Q(\famb)<1.
\end{equation*}
Let $t_N=\lfloor\famb\Nout\rfloor$ and take the $p=1$ bounds $\nFP(t_N),\nFN(t_N)$. On $A_N$, for all large $N$, at most $t_N$ outliers have $\norm{\ULp^\top x_i}^2\le\sin^2\theta_0$, the bounds divided by $N$ converge to $\fFP(\famb),\fFN(\famb)$, and
\begin{equation*}
 \begin{aligned}
 \frac{\Ain(\nFN(t_N))}{\Nin/d}&\to\omega_d\bigl(\fFN(\famb)/\fin\bigr),\\
 \frac{\Aout(\nFP(t_N))}{\Nout/(D-d)}&\to\omega_{D-d}\bigl(\fFP(\famb)/(1-\fin)\bigr),
 \end{aligned}
\end{equation*}
so the rate $q(t_N)$ converges to $Q(\famb)<1$. Choose $\bar q$ strictly between this limit and one, and add the event that the data span as assumed to $A_N$. On $A_N$, \Cref{thm:weight-det} applies to every $\Sigma_0$ with $\SNR(\Sigma_0)\ge1/\sin^2\theta_0$ and gives $\SNR(\Sigma_k)\ge\bar q^{-k}/\sin^2\theta_0$; since $\Prob(A_N)\to1$, this proves the first statement. For the initialization from a preliminary subspace, \Cref{lem:ridge} gives $1/\SNR(\Sigma_0)\le4\eta^2/(1+\eta^2)<\sin^2(2\theta^\star)$ under \eqref{eq:weight-ridge-radius}, and the angle $\theta_0$ with $\sin^2\theta_0=4\eta^2/(1+\eta^2)$ completes the argument.
\end{proof}
With $p=1$, the interval \eqref{eq:pi-interval} and the root \eqref{eq:root-equation} apply to both TTE and \TTEw, and the guaranteed initialization angles are $\theta^\star$ for TTE and $2\theta^\star$ for \TTEw. \Cref{cor:finite-residual} carries over to \TTEw{} with $p=1$, $f_{\theta_0}=F_1(\sin^2\theta_0)$, and the bounds $\Ain(\nFN)\le\nFN$, $\Aout(\nFP)\le\nFP$.

\subsection{\texorpdfstring{\TTEw}{TTE-w} for anisotropic data}
\label{sec:balanced}
This subsection drops the isotropy of the haystack model and considers \TTEw{} on fixed data whose inlier directions and perpendicular outlier directions are anisotropic. In the ungrouped case, assume in addition that the inlier directions and the perpendicular outlier directions admit positive-definite Tyler scatter matrices $\Sigma_{\rm in}$ and $\Sigma_{\rm out}$, normalized to largest eigenvalue one. These matrices and the change of coordinates below are tools of the analysis, not inputs of the algorithm, and \Cref{thm:weight-det} does not need them. In coordinates adapted to $L_*\oplus L_*^\perp$ let
\begin{equation*}
 \begin{gathered}
 A=\diag(\Sigma_{\rm in}^{-1/2},\Sigma_{\rm out}^{-1/2}),\qquad
 \widetilde x_i=Ax_i,\\
 \widetilde\Sigma=A\Sigma A^\top,\qquad
 \widetilde\SNR(\Sigma)=\SNR(\widetilde\Sigma).
 \end{gathered}
\end{equation*}
The transformed vectors are not renormalized. For corresponding states,
\begin{equation*}
 \widetilde x_i^\top\widetilde\Sigma^{-1}\widetilde x_i=x_i^\top\Sigma^{-1}x_i,
\end{equation*}
so the weights, their ranking and the selected sets agree, and the unnormalized updates satisfy $\widetilde T=ATA^\top$. Runs that are trace-normalized separately differ only by a common positive scalar, which affects neither rankings nor $\SNR$. (Renormalizing each $\widetilde x_i$ would multiply its weight by $\norm{\widetilde x_i}^2$ and could change the selection; the transformation is a change of coordinates for the iteration with fixed vectors, and we claim no invariance for the normalization step or for the distances of TTE.) Writing $\widetilde x_{i\parallel}=\UL^\top\widetilde x_i$ and $\widetilde x_{i\perp}=\ULp^\top\widetilde x_i$, the Tyler equations of the two scatter matrices read
\begin{equation}
 \sum_{i\in\Iin}\frac{\widetilde x_{i\parallel}\widetilde x_{i\parallel}^\top}{\norm{\widetilde x_{i\parallel}}^2}=\frac{\Nin}dI_d,\quad
 \sum_{i\in\Iout}\frac{\widetilde x_{i\perp}\widetilde x_{i\perp}^\top}{\norm{\widetilde x_{i\perp}}^2}=\frac{\Nout}{D-d}I_{D-d},
 \label{eq:balanced-frames}
\end{equation}
which is the content of the assumption; no isotropy of the original coordinates is required. Define
\begin{equation*}
 \begin{aligned}
 \widetilde{\mathcal A}_{\rm in}(s)&=\max_{\substack{S\subseteq\Iin\\|S|\le s}}\Bigl\lVert\sum_{i\in S}\frac{\widetilde x_{i\parallel}\widetilde x_{i\parallel}^\top}{\norm{\widetilde x_{i\parallel}}^2}\Bigr\rVert,\\
 \widetilde{\mathcal A}_{\rm out}(s)&=\max_{\substack{S\subseteq\Iout\\|S|\le s}}\Bigl\lVert\sum_{i\in S}\frac{\widetilde x_{i\perp}\widetilde x_{i\perp}^\top}{\norm{\widetilde x_{i\perp}}^2}\Bigr\rVert.
 \end{aligned}
\end{equation*}
Order the outliers by increasing $\norm{\widetilde x_{i\perp}}^2$, write $[t+1]$ for the $(t+1)$st index in this order, and let
\begin{equation*}
 \tau_t=\frac{\norm{\widetilde x_{[t+1]\perp}}^2}{\max_{i\in\Iin}\norm{\widetilde x_{i\parallel}}^2}\ \ (0\le t<\Nout),\quad\tau_{\Nout}=+\infty.
\end{equation*}

\begin{proposition}[Recovery of \TTEw{} on anisotropic data]
\label{prop:balanced-recovery}
Under the assumptions above, choose $0\le m\le N$, $0<\gamma\le1$ and $\Sigma_0\succ0$, and suppose an integer $0\le t\le\Nout$ satisfies $1/\widetilde\SNR(\Sigma_0)<\tau_t$. With the $p=1$ bounds $\nFP(t),\nFN(t)$, if
\begin{equation*}
 \frac{\Nin}d>\gamma\frac{\Nout}{D-d}+(1-\gamma)\bigl[\widetilde{\mathcal A}_{\rm in}(\nFN)+\widetilde{\mathcal A}_{\rm out}(\nFP)\bigr],
\end{equation*}
then every run of \TTEw{} satisfies
\begin{equation}
 \begin{gathered}
 \widetilde\SNR(\Sigma_{k+1})\ge\widetilde\SNR(\Sigma_k)/\widetilde q,\\
 \widetilde q=\frac{\gamma\Nout/(D-d)+(1-\gamma)\widetilde{\mathcal A}_{\rm out}(\nFP)}{\Nin/d-(1-\gamma)\widetilde{\mathcal A}_{\rm in}(\nFN)}<1,
 \end{gathered}
 \label{eq:balanced-contraction}
\end{equation}
and the span of its top $d$ eigenvectors, in the original coordinates, converges to $L_*$. The case $\gamma=1$ is TME.
\end{proposition}
\begin{proof}
For a transformed state let $\lampar=\lambda_{\min}(\Sc(\widetilde\Sigma))$ and $\lamperp=\norm{\widetilde\Sigma_{L_*^\perp,L_*^\perp}}$. Block inversion, without normalizing $\widetilde x_i$, gives
\begin{equation}
 \wT{i}\ge\frac{\lampar}{\norm{\widetilde x_{i\parallel}}^2}\ \ (i\in\Iin),\quad
 \wT{i}\le\frac{\lamperp}{\norm{\widetilde x_{i\perp}}^2}\ \ (i\in\Iout).
 \label{eq:balanced-weight-bounds}
\end{equation}
If $\lamperp/\lampar<\tau_t$, all but at most $t$ outliers have weights strictly below every inlier weight, and the counting argument of \Cref{lem:residual-ranking} gives at most $\nFP(t)$ selected outliers and at most $\nFN(t)$ unselected inliers, for every tie-breaking rule. For the unnormalized transformed update, the inlier bound in \eqref{eq:balanced-weight-bounds}, the variational characterization of the Schur complement and \eqref{eq:balanced-frames} give
\begin{align*}
 \lambda_{\min}(\Sc(\widetilde T))&\ge\lampar\bigl[\Nin/d-(1-\gamma)\widetilde{\mathcal A}_{\rm in}(\nFN)\bigr],\\
 \norm{\widetilde T_{L_*^\perp,L_*^\perp}}&\le\lamperp\bigl[\gamma\Nout/(D-d)+(1-\gamma)\widetilde{\mathcal A}_{\rm out}(\nFP)\bigr],
\end{align*}
where the second line uses the outlier bound in \eqref{eq:balanced-weight-bounds}. The data span $\R^D$ and all coefficients are positive, so every update is positive definite. Dividing proves \eqref{eq:balanced-contraction}, and induction keeps the iterates in the region where the ranking is strict and gives $\widetilde\SNR(\Sigma_k)\to\infty$. Finally, the Schur complement transforms by congruence, $\Sc(\Sigma)=\Sigma_{\rm in}^{1/2}\Sc(\widetilde\Sigma)\Sigma_{\rm in}^{1/2}$, and the $(L_*^\perp,L_*^\perp)$ block transforms through $\Sigma_{\rm out}^{1/2}$, so the normalizations of the two scatter matrices give
\begin{equation*}
 \SNR(\Sigma_k)\ge\lambda_{\min}(\Sigma_{\rm in})\,\widetilde\SNR(\Sigma_k)\longrightarrow\infty.
\end{equation*}
The bound \eqref{eq:angle-bound} in the original coordinates proves convergence of the subspace; the argument does not assume that the change of coordinates preserves top eigenvectors.
\end{proof}

\textbf{Convergence from every initialization.}
Without any condition on the ranking, every inlier term enters with a factor of at least $\gamma$ and every outlier term with a factor of at most one, so \eqref{eq:balanced-frames} gives $\widetilde\SNR(\Sigma_{k+1})\ge\gamma\dS\,\widetilde\SNR(\Sigma_k)$ with $\dS=(\Nin/d)/(\Nout/(D-d))$. Hence $\gamma\dS>1$ guarantees recovery from every positive-definite initialization, for every $m$. If $\gamma=1$, $m=0$ or $m=N$, the common factor cancels, the SNR grows at least by the factor $\dS$ per iteration, and $\dS>1$ suffices. These arguments say nothing about the case $\dS=1$.

\subsection{A trimmed Tyler energy for \texorpdfstring{\TTEw}{TTE-w}}
\label{sec:weight-energy}
\TTEw{} is a descent method for an energy, the Tyler analogue of the trimmed sum of squares of least trimmed squares \citep{rousseeuw1984lms}. For $\Sigma\succ0$ let $\ell_i(\Sigma)=\log(x_i^\top\Sigma^{-1}x_i)=-\log\wT{i}(\Sigma)$ and
\[
 E(\Sigma)=\min_{\substack{C\subseteq\{1,\dots,N\}\\|C|=m}}\Bigl[\sum_{i\in C}\ell_i(\Sigma)+\gamma\sum_{i\notin C}\ell_i(\Sigma)\Bigr]+\frac{m+\gamma(N-m)}{D}\log\det\Sigma,
\]
which does not change when $\Sigma$ is multiplied by a positive constant.
\begin{proposition}[\TTEw{} decreases a trimmed Tyler energy]
\label{prop:weight-energy}
If the vectors span $\R^D$, the iterates of \Cref{alg:weight} satisfy $E(\Sigma_{k+1})\le E(\Sigma_k)$ for all $k\ge0$.
\end{proposition}
\begin{proof}
The bracket equals $\gamma\sum_i\ell_i+(1-\gamma)\sum_{i\in C}\ell_i$, so it is smallest for the $m$ vectors with the smallest $\ell_i$, that is, with the largest TME weights: the set $\Chat$ that \TTEw{} selects at iteration $k$ attains the minimum in $E(\Sigma_k)$. Let $c_i=1$ for $i\in\Chat$ and $c_i=\gamma$ otherwise, $s=\sum_ic_i=m+\gamma(N-m)$ and $E_c(\Sigma)=\sum_ic_i\ell_i(\Sigma)+(s/D)\log\det\Sigma$, so that $E\le E_c$, with equality at $\Sigma_k$, and $E_c$ is invariant to the scale of $\Sigma$ as well. The tangent-line bound $\log u\le\log u_0+u/u_0-1$ gives $\ell_i(\Sigma)\le\ell_i(\Sigma_k)+\wT{i}(\Sigma_k)\,x_i^\top\Sigma^{-1}x_i-1$, hence
\[
 E_c(\Sigma)\le g(\Sigma):=\tr(\Sigma^{-1}T)+\frac sD\log\det\Sigma+\sum_ic_i\bigl(\ell_i(\Sigma_k)-1\bigr),\qquad T=\sum_ic_i\wT{i}(\Sigma_k)x_ix_i^\top,
\]
with equality at $\Sigma_k$. All $c_i$ are positive and the vectors span $\R^D$, so $T\succ0$, and $g$, which is convex in $\Sigma^{-1}$, is minimized at $(D/s)T$, a positive multiple of $\Sigma_{k+1}=T/\tr(T)$. Therefore
\[
 E(\Sigma_{k+1})\le E_c(\Sigma_{k+1})=E_c\bigl((D/s)T\bigr)\le g\bigl((D/s)T\bigr)\le g(\Sigma_k)=E_c(\Sigma_k)=E(\Sigma_k).\qedhere
\]
\end{proof}
The same argument applies to grouped data when the $m$ correspondences with the smallest $\sum_{i\in I_j}\ell_i(\Sigma_k)$ are selected. The ranking of TTE, by distance from $\widehat L_k$, is not of this form, which is why we claim no energy for TTE.
\section{The guarantee of STE and a comparison of initialization conditions}
\label{sec:STE-details}
\subsection{The STE update and its initialization condition}
At each iteration, STE \citep{yu2024ste,lerman2026ste} forms the Tyler scatter matrix $Z_k=\sum_iw_i(\Sigma_k)x_ix_i^\top$, computes its eigenpairs $(\lambda_i,u_i)$ in decreasing order and the mean $\bar\lambda_{\rm tail}=(D-d)^{-1}\sum_{i>d}\lambda_i$ of the $D-d$ smallest eigenvalues, and sets, up to trace normalization,
\begin{equation*}
 \Sigma_{k+1}^{\rm STE}=\sum_{i\le d}\lambda_iu_iu_i^\top+\gamma\bar\lambda_{\rm tail}\Bigl(I_D-\sum_{i\le d}u_iu_i^\top\Bigr).
\end{equation*}
STE therefore needs $d$, has no count $m$, and replaces the $D-d$ smallest eigenvalues by a single shrunken value, whereas TTE and \TTEw{} change the weights of the vectors and keep the spectrum of the resulting scatter matrix (\Cref{tab:alg-comparison-supp}). The hypotheses of the two kinds of theorem also differ. Ours use the permeance $\Perm$, the alignment $\Align$ and the worst-case bounds, and require no Tyler scatter matrix of the inliers. The STE theorem uses a Tyler scatter matrix of the inliers, its condition number, and two statistics that measure how the outliers align with $L_*$ and with the data. We do not claim that either set of hypotheses implies the other.

\begin{table}[ht]
\centering\small
\caption{Algorithmic differences between the three Tyler-type estimators.}
\label{tab:alg-comparison-supp}
\setlength{\tabcolsep}{3pt}
\begin{tabular}{@{}>{\raggedright\arraybackslash}p{.14\textwidth}>{\raggedright\arraybackslash}p{.11\textwidth}>{\raggedright\arraybackslash}p{.14\textwidth}>{\raggedright\arraybackslash}p{.11\textwidth}@{}}
\toprule
 & \TTEw & \TTE & STE\\
\midrule
Needs $d$ in updates & No & Yes & Yes\\
Needs a count $m$ & Yes & Yes & No\\
Selection unit & Vector & Correspondence & None\\
Ranking score & TME weight & Normalized distance \eqref{eq:residual-score} & None\\
Modification w.r.t. TME & Down-weighting of vectors & Down-weighting of correspondences & Down-weighting of small eigenvalues\\
\bottomrule
\end{tabular}
\end{table}

The STE theorem \citep[Theorem 3.1]{lerman2026ste} is stated for points ($p=1$). It bounds the SNR $\SNR(\Sigma_0)$ of the initialization, written $\kappa_1$ below, from below in terms of the dimension-scaled SNR $\dS=(\Nin/d)/(\Nout/(D-d))$ of the given sample and of
\begin{equation*}
 \begin{gathered}
 \kappa_{\rm in,*}=\frac{\lambda_{\max}(\Sigma_{\rm in,*})}{\lambda_{\min}(\Sigma_{\rm in,*})},\qquad
 \kappa_2=\frac{\norm{(\Sigma_0)_{L_*^\perp,L_*^\perp}}}{\lambda_{\min}(\Sigma_0)},\\
 A_N^{\rm raw}=\sum_{i\in\Iout}\frac{x_ix_i^\top}{\norm{\ULp^\top x_i}^2},\qquad
 \mathcal A^{\rm STE}_N=\frac{D-d}{\Nout}\norm{A_N^{\rm raw}},\\
 \mathcal R^{\rm STE}_N=\frac{\norm{A_N^{\rm raw}}}{(D-d)^{-1}\sum_{i>d}\lambda_i\bigl(\sum_{i'=1}^Nx_{i'}x_{i'}^\top/\norm{x_{i'}}^2}\bigr),
 \end{gathered}
\end{equation*}
where $\Sigma_{\rm in,*}$ is a positive-definite Tyler scatter matrix of the {coordinates in $L_*$ of the} inliers and $\mathcal A^{\rm STE}_N$, $\mathcal R^{\rm STE}_N$ are the alignment statistics of \citet{lerman2026ste}, which differ from our $\Align$ in that they keep the full outer products $x_ix_i^\top$. The sufficient condition is
\begin{equation}
 \begin{gathered}
 \kappa_1\ge C_b(\dS,\gamma)\frac{\kappa_{\rm in,*}\mathcal A^{\rm STE}_N}{\dS}\Bigl[\frac{\mathcal A^{\rm STE}_N}{\dS-\gamma}+\frac{\kappa_2\mathcal R^{\rm STE}_N}{\gamma}(1+\kappa_{\rm in,*})\Bigr],\\
 C_b(\dS,\gamma)=\frac{30\dS-2\gamma}{\dS-\gamma}.
 \end{gathered}
 \label{eq:STE-source-condition}
\end{equation}
The theorem requires $\dS>\gamma$, a positive-definite inlier scatter matrix, and finite values of $\mathcal A^{\rm STE}_N$ and $\mathcal R^{\rm STE}_N$.

\subsection{Initialization-angle comparison with STE}

For a quantitative comparison with STE, we use the Gaussian model of
\Cref{sec:probabilistic} with $p=1$. Fix $d$ and $D$ with
$D-d>2$, $0<\gamma<\dS<1$, and a selected fraction for which
$\theta^\star>0$. We compare the angular parts of the sufficient
initialization conditions for TTE and STE. By
\Cref{prop:gaussian-general}, TTE recovers with probability tending to one
from every initialization satisfying
$\SNR(\Sigma_0)\ge1/\sin^2\theta_0$ for any
$0<\theta_0<\theta^\star$. For STE, the corresponding guarantee also
requires
\begin{equation}
 \kappa_2\le2.
 \label{eq:STE-kappa2}
\end{equation}

For the almost-sure statement below, the sample consists of the first
$\Nin$ inliers and $\Nout$ outliers from fixed independent i.i.d. sequences
with the distributions specified above.

\begin{proposition}[Initialization angle of STE]
\label{prop:three-radii}
In this model, let
\[
 C_b=\frac{30\dS-2\gamma}{\dS-\gamma}
\]
and define $\theta^\star_{\rm STE}\in(0,\pi/2)$ by
\begin{equation}
 \sin^2\theta^\star_{\rm STE}
 =
 \frac{\dS(D-d-2)^2}
 {C_b(D-d)\bigl[(D-d)/(\dS-\gamma)+4D/\gamma\bigr]}.
 \label{eq:STE-radius}
\end{equation}
Almost surely, every sequence of initializations
$\Sigma_0=\Sigma_{0,N}\succ0$ satisfying
\[
 \limsup_{N\to\infty}\frac1{\SNR(\Sigma_{0,N})}
 <\sin^2\theta^\star_{\rm STE},
\]
and \eqref{eq:STE-kappa2} for all sufficiently large $N$ yields recovery
of $L_*$ by STE for all sufficiently large $N$.

Moreover, if
$\Sigma_0=P_{\widehat L}+\eta^2I_D$ with
$\sin\angle(\widehat L,L_*)\le\eta$, then
\eqref{eq:STE-kappa2} holds, and by
\eqref{eq:ridge-conversion} such an initialization is admissible for a
method with initialization angle $\theta$ whenever
\[
 \eta<\frac{\sin\theta}{\sqrt{4-\sin^2\theta}}.
\]
\end{proposition}

\begin{proof}
By consistency of the Tyler scatter matrix of the inliers,
$\kappa_{\rm in,*}\to1$ almost surely, as in
\citet[Sec.~3.5.1]{lerman2026ste}. For an outlier, normalization cancels
in $xx^\top/\norm{\ULp^\top x}^2$. Write its Gaussian vector as
$(a,b)$ with independent $a\in\R^d$ and $b\in\R^{D-d}$. Since
$\E\norm b^{-2}=1/(D-d-2)$ and
$\E[bb^\top/\norm b^2]=I_{D-d}/(D-d)$,
\[
 \E\frac{xx^\top}{\norm{\ULp^\top x}^2}
 =
 \diag\left(
 \frac1{D-d-2}I_d,\,
 \frac1{D-d}I_{D-d}
 \right).
\]
The off-diagonal block has mean zero and finite absolute moments when
$D-d>2$. Hence, by the strong law and continuity of the spectral norm,
$\norm{A_N^{\rm raw}}/\Nout\to1/(D-d-2)$.

Also,
\[
 \frac1N\sum_i\frac{x_ix_i^\top}{\norm{x_i}^2}
 \longrightarrow
 \frac{\fin}{d}P_{L_*}+\frac{1-\fin}{D}I_D,
\]
whose $D-d$ smallest eigenvalues all equal $(1-\fin)/D$. Therefore
\[
 \mathcal A^{\rm STE}_N\to\frac{D-d}{D-d-2},
 \qquad
 \mathcal R^{\rm STE}_N\to\frac D{D-d-2}.
\]
These are the population bounds in
\citet[(21)]{lerman2026ste} for isotropic outliers, where they are
attained.

The remaining spanning and positive-definiteness assumptions hold
almost surely for all sufficiently large samples. Replacing $\kappa_2$
by $2$ on the right-hand side of \eqref{eq:STE-source-condition} gives
an upper bound converging to $1/\sin^2\theta^\star_{\rm STE}$; here the
sample dimension-scaled ratio converges to $\dS>\gamma$.
The strict initialization condition therefore implies
\eqref{eq:STE-source-condition} for all sufficiently large samples.

Finally, for
$\Sigma_0=P_{\widehat L}+\eta^2I_D$, writing
$e=\sin\angle(\widehat L,L_*)\le\eta$, the smallest eigenvalue is
$\eta^2$ and the norm of its $(L_*^\perp,L_*^\perp)$ block is
$\eta^2+e^2$. Thus
$\kappa_2=1+e^2/\eta^2\le2$, while the stated bound on $\eta$ follows
from \eqref{eq:ridge-conversion}.
\end{proof}

\textbf{Reading the angles.}
The comparison concerns sufficient recovery conditions, not the actual
basins of attraction. There is no uniform ordering between TTE and STE
over all certified selected fractions: $\theta^\star$ for TTE tends to
zero as $\fsel$ approaches either endpoint of
\eqref{eq:pi-interval}, whereas $\theta^\star_{\rm STE}$ does not
depend on $\fsel$. For any fixed parameters in their respective
guaranteed regimes, both angles are positive constants independent of
the sample size. The restriction $D-d>2$ comes from the inverse moment
used above; the probabilistic STE theorem
\citep[Theorem~3.7]{lerman2026ste} imposes the corresponding condition
$d\le(1-\lambda)D-2$. In particular, this comparison does not cover the
hyperplane case of \Cref{tab:fmatrix}.

\subsection{Numerical values}
\label{sec:comparisons}

\Cref{tab:gamma} compares the angular parameters
$\theta^\star$ for TTE and $\theta^\star_{\rm STE}$ for STE in their
sufficient SNR conditions at $d=5$, $D=20$, and $p=1$, over several
choices of $\gamma$, $\dS$, and $\fsel$. These parameters must be
converted through \eqref{eq:ridge-conversion} to obtain an error bound
for a preliminary subspace. For example, at $\dS=1/2$, $\fsel=\fin$,
and $\gamma=0.4$, they are $19.4^\circ$ for TTE and $0.61^\circ$ for
STE; the corresponding preliminary-subspace thresholds for the ridge
initialization are approximately $9.68^\circ$ and $0.305^\circ$.
In the examples with $\gamma=0.4$, mild overselection slightly enlarges
$\theta^\star$, but this behavior is not universal: both the admissible
interval \eqref{eq:pi-interval} and the root of
\eqref{eq:root-equation} depend on the full set of parameters. The values in
\Cref{tab:fmatrix,tab:gamma} are computed directly from the formulas.

\begin{table}[ht]
\centering\small
\caption{Angular parameters, in degrees, in the sufficient SNR
conditions for TTE ($\theta^\star$) and STE
($\theta^\star_{\rm STE}$) at $d=5$, $D=20$, and $p=1$.
These values are computed from the recovery guarantees and are not
measured basins of attraction or empirical success rates.}
\label{tab:gamma}
\begin{tabular}{rrrrr}
\toprule
$\dS$ & $\fsel/\fin$ & $\gamma$
& $\theta^\star$ & $\theta^\star_{\rm STE}$\\
\midrule
0.5 & 1.00 & 0.10 & 21.71 & 0.77\\
0.5 & 1.00 & 0.20 & 21.23 & 0.92\\
0.5 & 1.00 & 0.40 & 19.36 & 0.61\\
0.5 & 1.00 & 0.49 & 15.89 & 0.089\\
\midrule
0.5 & 0.95 & 0.40 & 18.08 & 0.61\\
0.5 & 1.05 & 0.40 & 20.18 & 0.61\\
0.8 & 0.95 & 0.40 & 22.27 & 1.47\\
0.8 & 1.00 & 0.40 & 22.67 & 1.47\\
0.8 & 1.05 & 0.40 & 23.04 & 1.47\\
\bottomrule
\end{tabular}
\end{table}

\textbf{Rates.}
When $m=\Nin$, strict separation gives the guaranteed TTE contraction
factor $q(0)=\gamma\Align/\Perm$, which converges to $\gamma/\dS$
as $N\to\infty$ in the isotropic Gaussian model.
The angle bound \eqref{eq:lineaprojectobound} yields a geometric
error bound with factor $q(0)$ on fixed data. Under the
assumptions of \Cref{cor:asymptotic-rate}, including the existence of
positive-definite Tyler scatters for the inlier and perpendicular
outlier directions, the asymptotic angle-rate bound is $\gamma/\dS$.
These scatter assumptions hold almost surely for all sufficiently
large Gaussian samples. STE has the same asymptotic upper bound
\citep[Corollary~3.3]{lerman2026ste}; these bounds alone do not compare
the observed convergence speeds. The shared notation $\gamma$ is
conventional: in TTE it down-weights vectors belonging to unselected
correspondences, whereas in STE it shrinks the small eigenvalues of
the scatter matrix.

\textbf{The guarantee for the fundamental matrix in numbers.}
\Cref{tab:fmatrix} evaluates $\theta^\star$ and the preliminary-subspace
condition \eqref{eq:residual-ridge-radius} for the fundamental matrix
($D=9$, $d=8$, $p=1$, $\fsel=\fin$). Although the asymptotic rate bound
$\gamma/\dS$ is favorable, the certified initialization basin is small:
across the table, $\theta^\star$ ranges from $0.7^\circ$ to
$4.4^\circ$, and the admissible angle for a preliminary tensor is
roughly half as large.

The main reason is the geometry of a hyperplane. In $\R^9$, the squared
distance of a random mismatch from the true hyperplane follows
$\operatorname{Beta}(1/2,4)$, so about $3.8\%$ of mismatches lie within
$1^\circ$ of the hyperplane and about $19\%$ within $5^\circ$. By
contrast, for a $5$-dimensional subspace in $\R^{20}$ these fractions
are negligible. Such near-hyperplane mismatches are the ambiguous
correspondences in \Cref{thm:residual-det}, and $\theta^\star$ must be
small enough that only a limited fraction of them can interfere with
the ranking.

These are sufficient rather than necessary conditions.
In simulations of this model with N = 1000, TTE converged from every preliminary tensor tested, including angles up to
$75^\circ$, for all inlier fractions in the table. This gap is
consistent with the conservatism of the theory, which requires a
guaranteed one-step SNR gain for the least favorable scatter matrix at
a given SNR and charges every ambiguous mismatch as a selection error.

\begin{table}[t]
\centering\small
\caption{The guarantee of \Cref{thm:residual-prob} for the fundamental
matrix dimensions ($D=9$, $d=8$, $p=1$) with $\fsel=\fin$.
Here $\theta^\star$ is the certified initialization-angle threshold,
``prelim.'' is the corresponding threshold for a preliminary tensor
from \eqref{eq:residual-ridge-radius}, and ``ambig.'' is the fraction
of mismatches within $2\theta^\star$ of the true hyperplane that the
guarantee tolerates.}
\label{tab:fmatrix}
\setlength{\tabcolsep}{4pt}
\begin{tabular}{rrrrrrr}
\toprule
$\fin$ & $\dS$ & $\gamma$ & $\theta^\star$
& prelim. & $\gamma/\dS$ & ambig.\\
\midrule
0.5 & 0.125 & 0.05 & $0.66^\circ$ & $0.33^\circ$ & 0.40 & 0.051\\
0.6 & 0.188 & 0.05 & $1.24^\circ$ & $0.62^\circ$ & 0.27 & 0.094\\
0.7 & 0.292 & 0.05 & $2.21^\circ$ & $1.11^\circ$ & 0.17 & 0.168\\
0.8 & 0.500 & 0.05 & $4.23^\circ$ & $2.11^\circ$ & 0.10 & 0.315\\
0.8 & 0.500 & 0.02 & $4.39^\circ$ & $2.20^\circ$ & 0.04 & 0.327\\
0.8 & 0.500 & 0.10 & $3.93^\circ$ & $1.97^\circ$ & 0.20 & 0.294\\
\bottomrule
\end{tabular}
\end{table}

\subsection{Small \texorpdfstring{$\dS$}{delta}}

We next compare how the certified initialization basins deteriorate in
the low-signal regime $\dS\downarrow0$. Since both guarantees require
$\gamma<\dS$, we scale the down-weighting parameter proportionally as
$\gamma=g\dS$ with fixed $0<g<1$. We also allow a small relative error
in the selected fraction. The resulting asymptotics show a qualitative
difference: the TTE initialization angle shrinks as $\dS^{1/(D-d)}$, slower than the STE angle, which shrinks linearly.

\begin{corollary}[Low-signal initialization angles]
\label{cor:low-signal}
Consider TTE with $p=1$ and STE. Fix $d$ and $D$ with $D-d>2$, and
fix $0<g<1$. For each $0<\dS<1$, let
\[
 \gamma=g\dS,
 \qquad
 \fin=\frac{\dS d}{D-d+\dS d},
\]
and suppose that the selected fraction satisfies
$|\fsel/\fin-1|\le(1-g)/(8d)$. Then, after taking the limit
$N\to\infty$, as $\dS\downarrow0$,
\[
 \theta^\star
 =\Theta\!\left(\dS^{1/(D-d)}\right),
 \qquad
 \theta^\star_{\rm STE}
 =\Theta(\dS),
\]
where the implied constants depend only on $d$, $D$, and $g$.
\end{corollary}

Since $D-d>2$, one has
$\dS^{1/(D-d)}\gg\dS$ as $\dS\downarrow0$. Thus, although both
certified initialization angles vanish in the low-signal regime, the
TTE guarantee permits a substantially larger initialization error than
the STE guarantee.
\begin{proof}
Let $v=(1-g)\dS/(8(D-d))$. The condition on $\fsel$ gives $|\fsel-\fin|/(1-\fin)\le v$, hence $\fFP(v)/(1-\fin)\le v$ and $\fFN(v)/\fin\le(1-g)/(4d)$. Using $\omega_a(\beta)\le a\beta$,
\[
 Q(v)\le\frac{g+(1-g)/8}{1-(1-g)/4}=\frac{1+7g}{2(3+g)}<1,
\]
so $\famb^\star$ is at least a positive constant times $\dS$, while the upper endpoint of the root interval in \eqref{eq:root-equation} gives $\famb^\star<\fsel/(1-\fin)=O(\dS)$. By \eqref{eq:theta-star} and the lower tail \eqref{eq:beta-lowetail} of the beta law, $\sin^2(2\theta^\star)=F_1^{-1}(\famb^\star)=\Theta(\dS^{2/(D-d)})$, hence $\theta^\star=\Theta(\dS^{1/(D-d)})$. In \eqref{eq:STE-radius}, $C_b=(30-2g)/(1-g)$ is constant while the bracket is of order $\dS^{-1}$, so $\sin^2\theta^\star_{\rm STE}=\Theta(\dS^2)$.
\end{proof}
For $D-d>2$, the ratio $\theta^\star/\theta^\star_{\rm STE}$ therefore grows without bound as $\dS\downarrow0$. For TTE with $p>1$ the lower tail of $F_p$ has a different exponent, so the exponent above is specific to $p=1$.

\subsection{Dependence on \texorpdfstring{$\gamma$}{gamma} and the dimensions at
\texorpdfstring{$\dS=1/2$}{delta = 1/2}}

We further examine how the certified initialization angles vary with
the down-weighting factor and the problem dimensions. Fix
$\dS=1/2$, $\fsel=\fin$, and $0<\gamma<1/2$, so that
$\theta^\star$ is determined by \eqref{eq:half-root}.

\textbf{Dependence on $\gamma$.}
The TTE angle $\theta^\star$ decreases strictly with $\gamma$. As
$\gamma\uparrow1/2$, writing $\epsilon=1/2-\gamma$, the tail
asymptotic \eqref{eq:fixed-dim-tail} gives
\[
 \sin^2(2\theta^\star)
 \sim
 \left[
 \operatorname B\!\left(\frac{D-d}{2},\frac d2\right)
 \frac{\epsilon}{4(1-\gamma)}
 \right]^{2/(D-d)},
 \qquad
 \sin^2\theta^\star_{\rm STE}
 \sim
 \frac{(D-d-2)^2}{28(D-d)^2}\,\epsilon^2 .
\]
Thus both certified angles vanish as $\gamma$ approaches the boundary
$\dS$, but TTE does so more slowly. At the opposite extreme,
$\gamma\downarrow0$, $\theta^\star$ converges to a positive constant,
whereas
$\sin^2\theta^\star_{\rm STE}
\sim\gamma(D-d-2)^2/[240(D-d)D]$.
The endpoint $\gamma=0$ itself is excluded from the algorithms and
theorems.

\textbf{Dependence on the dimensions.}
Here the sample-size limit is taken first for each fixed $d$ and $D$,
and only then are the dimensions allowed to vary, with $\gamma$ fixed.
If $d/D\to\alpha\in(0,1)$, the normal limit
\eqref{eq:normal-profile-limit} together with concentration of the beta
law yields
\[
 \sin^2(2\theta^\star)
 =\frac{D-d}{D}+O(D^{-1/2}),
 \qquad
 \sin^2\theta^\star_{\rm STE}
 \to
 \frac{1}{2C_b}
 \left[
 \frac1{1/2-\gamma}
 +\frac4{\gamma(1-\alpha)}
 \right]^{-1}.
\]
Hence both angles remain of constant order when the subspace and its
orthogonal complement grow proportionally.

Two asymmetric regimes behave differently. If $d$ is fixed and
$D-d\to\infty$, then
$\sin^2(2\theta^\star)
=1-\Theta(\log(D-d)/(D-d))$, so
$\theta^\star\to\pi/4$, while
$\sin^2\theta^\star_{\rm STE}=\Theta(1)$.
If instead $D-d>2$ is fixed and $d\to\infty$, then both
$\sin^2\theta^\star$ and
$\sin^2\theta^\star_{\rm STE}$ are $\Theta(d^{-1})$.

To justify the dimension limits, put $h=D-d$,
$c_\gamma=(1-2\gamma)/(1-\gamma)$ and $\beta=\famb^\star$.
The upper-tail representation \eqref{eq:profile-tail} and
Cauchy--Schwarz give
$\omega_a(\beta)\le\sqrt{\E[(aY_a)^2]\beta}\le\sqrt{3\beta}$
for $a\ge2$; the same bound holds for $a=1$ since $\omega_1(\beta)=\beta$.
Together with $\omega_a(\beta)\ge\beta$, this bounds the root of
\eqref{eq:half-root} away from zero and one when $h/d$ stays bounded
above and below, so concentration of the beta law gives the
proportional-dimension estimate above.
For fixed $d$ and $h\to\infty$, the root satisfies
$\beta<d/(2h)$, so $\omega_h(\beta)\to0$ and
$\beta\sim[d/(2h)]\omega_d^{-1}(c_\gamma)$.
Write the beta variable as $V_h/(V_h+U_d)$, where
$V_h\sim\chi_h^2$ and $U_d\sim\chi_d^2$ are independent.
The event $V_h\in[h/2,2h]$ has probability $1-O(e^{-ch})$ for some
$c>0$, while the upper-tail quantiles of $U_d$ at probabilities
of order $1/h$ are of order $\log h$. Hence the beta quantile
satisfies $1-F_1^{-1}(\beta)=\Theta(\log h/h)$.
For fixed $h$ and $d\to\infty$, the uniform bound instead gives
$\omega_d(2h\beta/d)\to0$, hence
$\beta\to\omega_h^{-1}(c_\gamma/2)\in(0,1)$.
Since $dV_h/(V_h+U_d)$ converges in distribution to $\chi_h^2$,
$F_1^{-1}(\beta)=\Theta(d^{-1})$.
The corresponding STE estimates follow directly from
\eqref{eq:STE-radius}. All these statements take $N\to\infty$
first for fixed dimensions; they do not assert a joint limit of
$N$, $d$, and $D$.

\section{Experimental Details}
\label{sec:detail-experiments}

\subsection{Data}
\label{sec:eth3dslamdetails}
\textbf{Two views.} We use the image pairs formed by consecutive frames of ETH3D SLAM. We exclude five of its 58
scenes, in which too many pairs have fewer than $8$ correspondences (\Cref{tab:excluded-scenes}). This leaves
$49{,}102$ image pairs.

\textbf{Three and four views.} From the 12 scenes of ETH3D Stereo we form all image triplets whose three image pairs
are edges of the view graph and have at least $20$ matches, $9{,}906$ in total (for Facade a random sample of $500$
triplets, to keep the total running time reasonable),
and we sample at most $500$ image quadruples per scene uniformly at random among those whose six pairs satisfy the same
condition, $5{,}228$ in total (Meadow and Pipes have fewer: $86$ and $142$). The correspondences are loop-consistent
chains of pairwise SIFT matches (\Cref{sec:experiments}); $20.9\%$ of the triplets and $35.5\%$ of the quadruples have
fewer than $8$ of them and count as failures for all methods.

\begin{table}[h]
\centering\small
\caption{The five scenes of ETH3D SLAM that are excluded: number of image pairs and share of pairs with fewer than $8$
correspondences.}
\label{tab:excluded-scenes}
\begin{tabular}{@{}lrr@{}}
\toprule
Scene & Pairs & $<8$ corr.\ (\%)\\
\midrule
plant dark & 99 & 83.8\\
sofa 2 & 662 & 46.3\\
sofa 3 & 531 & 45.9\\
sofa 4 & 760 & 55.6\\
sofa shake & 461 & 92.4\\
\midrule
All five & 2{,}513 & 59.0\\
\bottomrule
\end{tabular}
\end{table}

\subsection{How do we get and then refine valid cameras from the estimated tensors?}
\label{valid_cameras}

We describe steps 2 and 3 in Section~\ref{sec:pipeline} in more detail; note that they are different for the cases of 2, 3 or 4 views.

\textbf{Fundamental matrices} The normal direction of $\Sigma_{\gamma}$, reshaped and projected to rank two, gives $F_{\gamma}$. Refinement minimizes the Sampson errors by Levenberg–Marquardt in the minimal parametrization $F = U \diag(1, s, 0)V^{T}$ (rotation updates of $U$ and $V$, and $\log s$).

\textbf{Trifocal tensors} For each $\Sigma_{\gamma}$, Ressl’s method \citep{Ressl2003,julia2018ressl} (Gauss–Helmert estimation in a minimal parametrization) computes calibrated cameras from the best-ranked correspondences, and bundle adjustment refines them. Since the cameras of a trifocal estimate are only determined up to a mirror reflection of the translations, a candidate that fails the cheirality condition in step 4 of Section ~\ref{sec:pipeline} is replaced by its reflection if the reflection passes it.

\textbf{Quadrifocal tensors} Hartley’s algorithm \citep{hartley1998quadrifocal} minimizes the algebraic error $\norm{A\mathbf{t}}^2$, where $A$ is the matrix with rows $a_i^\top$, $i=1,\dots,pN$ (\Cref{sec:multi-view-constraints}), of all correspondences subject to $\mathbf{t}$ arising from four camera matrices, which enforces the internal constraints but weighs all correspondences alike. We use $\Sigma_\gamma$ as its robust weighting: with $\hat{A}_{\gamma}$ the Cholesky factor of $\Sigma_\gamma$ ($\hat{A}_{\gamma}^\top \hat{A}_\gamma = \Sigma_\gamma$), the algebraic error $\norm{\hat{A}_{\gamma}\mathbf{t}}^2 = \mathbf{t}^T\Sigma_{\gamma}\mathbf{t}$ replaces $\norm{A\mathbf{t}}^2$, so that the constrained fit follows the robust scatter rather than all equations alike. Hartley’s reduced-tensor construction needs a basis triple of correspondences; we take two triples from the 40 best-ranked correspondences, maximizing the smallest normalized triangle area across the four images. With the known intrinsics, the absolute dual quadric is estimated linearly from $P_v Q_{\infty}^{*} P_v^{T} \varpropto K_v K_v^{T}$, and both solutions related by a point reflection are kept. Each of these candidates (values of $\gamma$ × basis triples × reflections) is refined by four-view bundle adjustment.

\subsection{Baselines and implementation}
\label{sec:baseline-details}
\textbf{Sampling-based methods.} RANSAC, LO-RANSAC, GC-RANSAC and MAGSAC++ use the OpenCV (USAC) implementations, with the 7-point solver, a
threshold of $1$\,px, confidence $0.999$ and at most $1000$ iterations; LMedS uses
MATLAB's \texttt{estimateFundamentalMatrix} with $2000$ trials. RANSAC for three views draws $7$ triplets, solves the
linear equations of \Cref{sec:multi-view-constraints} and scores a hypothesis by the MSAC transfer error with a threshold of $3$\,px, confidence $0.99$ and at most $10^4$ iterations. RANSAC for four views is the six-point method of \citet{schaffalitzky2000six}: it draws $6$ matches, solves the resulting minimal problem, scores a hypothesis by the MSAC
RMS reprojection error with a threshold of $2$\,px, and runs $100$ to $1000$ iterations at confidence $0.99$. We use the six-point method because RANSAC with the linear estimator of the quadrifocal tensor is ill-conditioned: the tensor
has $81$ entries but only $29$ degrees of freedom, so the linear equations of a small sample are nearly dependent (for exact
data, five matches give rank $70$ of the $80$ needed, and with six the smallest relevant singular value is about $10^{-4}$ of
the largest), a stable estimate needs many more matches, and an outlier-free sample of that size is much less likely, whereas
the six-point method solves the minimal problem over the cameras. SD-RANSAC follows \citet{ding2020homography} in using the subspace distance as the residual: it draws $7$ triplets (three views) or $6$ matches (four views), solves the linear equations by SVD, scores a hypothesis by the $30\%$ quantile of the
residuals (no pixel threshold), takes as inliers the correspondences below $2.5$ robust standard deviations of that quantile, and runs at least $500$ and at most $10^4$ (three views) or $3000$ (four views) iterations at confidence $0.99$.

\textbf{Group DPCP.} We use our own implementation. Its objective, unlike the distance \eqref{eq:residual-score}, depends on the choice and scaling of the vectors within a group, so it receives the same groups as TTE: \citet{ding2020homography} uses four trifocal embeddings per correspondence, and we use the nine trilinearities for three views and the $16$ orthonormal vectors for four views, each group scaled to unit Frobenius norm, so that the residual of a group is its distance \eqref{eq:residual-score}. We solve it by IRLS from the spectral initialization, with the smoothing constant $10^{-10}$, for at most $300$ iterations or until the objective changes by less than $10^{-9}$ in relative terms. We extend it to the quadrifocal tensor, which \citet{ding2020homography} does not treat.

\textbf{Global estimators.} STE runs on the same vectors as TTE, started from $I_D/D$, with $\gamma \in \{\frac{1}{2}, \frac{1}{4}, \frac{1}{6}, \frac{1}{8},\frac{1}{10}\}$ chosen as in \cite{yu2024ste}; its TME weights do not depend on the scaling of the vectors. Group SFMS is the spherical FMS iteration with $p=1$ \citep{lerman2018fms} with one weight per correspondence: each group is scaled to unit Frobenius norm, the iteration starts from PCA, uses the weights $1/\max\{\ndist(Y_j,\widehat L),10^{-20}\}$ and stops after $100$ iterations or when the sine of the angle between successive hyperplanes is at most $10^{-10}$. Hartley's iterative algorithm \citep{hartley1998quadrifocal} uses all correspondences with equal weights, one basis triple chosen among $40$ random correspondences by the criterion of \Cref{valid_cameras}, at most $50$ Levenberg--Marquardt iterations and the linear metric upgrade with the known intrinsics, without refinement. 

\textbf{Why Group DPCP and Group SFMS coincide.} With these choices both methods minimize $\sum_j\ndist(Y_j,u^\perp)$ over unit vectors $u$ by the same reweighting: given $u$, a correspondence receives the weight $1/\max\{\ndist(Y_j,u^\perp),\delta\}$, and the next $u$ is the bottom eigenvector of the weighted scatter matrix of the groups, starting from the bottom eigenvector of the unweighted one. They differ only in $\delta$, which is $10^{-10}$ for Group DPCP and $10^{-20}$ for Group SFMS, and in the stopping rule, the change of the objective for Group DPCP and the angle between successive iterates for Group SFMS. The Group SFMS we use has the $\delta$ and the stopping rule of Group DPCP and makes the estimators identical.

\textbf{LOTTERY.} TTE and the pipeline are implemented in MATLAB, with \texttt{eig} and \texttt{svd} for the eigenvectors and the orthonormal bases, and every instance runs on one thread. The implementation follows \Cref{alg:residual,alg:pi-selection} with the following details. The quadratic forms use $(\Sigma_k+10^{-10}I_D)^{-1}$, and $10^{-10}$ is added to each of them before it is inverted. The vectors are not normalized explicitly (\Cref{sec:tight-frame-details}), and $\Sigma_0$ is the scatter matrix $\sum_ia_ia_i^\top$ of the raw vectors, which are formed in isotropically normalized image coordinates; for four views this is the default of \Cref{alg:residual}, while for two and three views it weights each vector by its squared norm. The final run of TTE starts from the scatter matrix returned by the pilot run. Equal distances are ranked in the order of the correspondences. A triplet uses at most $600$ and a quadruple at most $300$ correspondences, a random subset if there are more. Step 3 of \Cref{sec:pipeline} uses the best-ranked $40\%$, but at least $8$ and at most $250$ (three views) or $2000$ (two views) correspondences, and the refits use at most as many inliers. For three views the cheirality condition is tested on the correspondences with error below $2$\,px, and if no candidate passes it, the candidate with the smallest score is returned. For three views, the iteration stops re-ranking as soon as a selected set recurs, usually the set of the previous iteration; it then keeps this set and iterates \eqref{eq:common-update} until the stopping rule is met.  This gives a well-defined estimate even when the selection would otherwise cycle. For the unregularized update \Cref{eq:common-update}, freezing the selection preserves
the bound with factor $q(t)$ in \Cref{thm:residual-det}. Indeed, under its
hypotheses, \Cref{lem:residual-ranking} gives the selection-error bounds at the
freezing step. The fixed set continues to satisfy these bounds,
so \Cref{lem:common-contraction} applies at each subsequent step. We use at most $K=1000$ iterations for two and three views and $K=300$ for four views.

\subsection{Metrics and detailed numerical results}
\label{sec:all_results}
\Cref{tab:detailed} gives all metrics, pooled over all camera pairs. \Cref{tab:detailed-scenes} gives all metrics pooled
over camera pairs per scene, and then averaged (arithmetic mean) over scenes. The rotation error of a camera pair is the
angle of the relative rotation between the estimated and the ground-truth pose, and the translation error is the angle
between the estimated and the ground-truth translation directions (the translation is only defined up to scale); we report the median and the mean of each. The mAA@$T^\circ$ is the percentage of camera pairs whose error is at most $\tau^\circ$,
averaged over the integer thresholds $\tau=1,\dots,T$, for $T\in\{5,10,20\}$. For three and four views, the error of a
camera pair in the mAA is its pose error, the maximum of its rotation and translation errors; for two views it is the
rotation error alone. A camera pair counts as a failure if the method returns no result or the instance has fewer than $8$
correspondences. Its errors are set to $180^\circ$, so it is never accurate, and the last column gives the percentage of
failures. Translation errors are not meaningful for ETH3D SLAM: its image pairs are consecutive frames with a very small
baseline relative to the scene depth, so the parallax is small and the translation direction is poorly determined. We therefore base the two-view comparison on the rotation error. The views of ETH3D Stereo, in contrast, are far apart, so the pose error is informative there. Per-scene results with median rotation error (and translation error for three and four views) and mAA@10 are presented in \Cref{tab:per-scene-two}, \Cref{tab:per-scene-three}, and \Cref{tab:per-scene-four}.

\begin{table}[h]
\centering\small
\caption{Detailed results, pooled over all camera pairs: median and mean rotation and translation errors in degrees (\textbf{failures count as $180^\circ$}), mAA in percent (for two views, we report rotation mAA), and the share of failures.}

\label{tab:detailed}
\begin{tabular}{@{}lcccccccc@{}}
\toprule
 & \multicolumn{2}{c}{Rotation ($\downarrow$)} & \multicolumn{2}{c}{Translation ($\downarrow$)} & \multicolumn{3}{c}{mAA ($\uparrow$)} & Failures ($\downarrow$)\\
\cmidrule(lr){2-3}\cmidrule(lr){4-5}\cmidrule(lr){6-8}
Method & median  & mean  & median & mean & $5^\circ$ & $10^\circ$ & $20^\circ$ & (\%)\\
\midrule
\multicolumn{9}{@{}l}{\emph{Two views (ETH3D SLAM, fundamental matrix)}}\\
RANSAC & 0.663 & 11.9 & N/A & N/A & 84.3 & 88.0 & 90.4 & 5.6\\
LO-RANSAC & 0.554 & 12.8 & N/A & N/A & 86.1 & 89.1 & 90.9 & 6.5\\
GC-RANSAC & 0.551 & 12.8 & N/A & N/A & 86.1 & 89.1 & 90.9 & 6.5\\
MAGSAC++ & 0.558 & 12.8 & N/A & N/A & 86.2 & 89.1 & 90.9 & 6.5\\
LMedS & 0.546 & 20.9 & N/A & N/A & 82.7 & 85.2 & 86.8 & 11.0\\
STE & 0.534 & 11.0 & N/A & N/A & 87.5 & 90.2 & 91.9 & \textbf{5.3}\\
LOTTERY & \textbf{0.516} & \textbf{10.9} & N/A & N/A & \textbf{88.0} & \textbf{90.5} & \textbf{92.1} & \textbf{5.3}\\
\midrule
\multicolumn{9}{@{}l}{\emph{Three views (ETH3D Stereo, trifocal tensor)}}\\
RANSAC & 0.929 & 46.8 & 2.09 & 57.8 & 49.6 & 52.4 & 54.7 & \textbf{20.9}\\
SD-RANSAC & 6.05 & 51.5 & 28.9 & 67.3 & 38.9 & 41.3 & 43.6 & \textbf{20.9}\\
Group DPCP & 0.932 & 47.9 & 2.13 & 58.9 & 49.5 & 51.8 & 53.9 & \textbf{20.9}\\
Group SFMS & 0.932 & 47.9 & 2.13 & 58.9 & 49.5 & 51.8 & 53.9 & \textbf{20.9}\\
STE & 1.66 & 48.2 & 3.65 & 59.7 & 46.3 & 49.2 & 51.8 & \textbf{20.9}\\
LOTTERY & \textbf{0.384} & \textbf{43.5} & \textbf{0.757} & \textbf{47.5} & \textbf{60.0} & \textbf{62.5} & \textbf{64.6} & \textbf{20.9}\\
\midrule
\multicolumn{9}{@{}l}{\emph{Four views (ETH3D Stereo, quadrifocal tensor)}}\\
Hartley iter. & 26.0 & 83.0 & 72.7 & 88.1 & 16.4 & 22.0 & 27.8 & \textbf{35.5}\\
RANSAC (6-pt.) & 31.9 & 87.0 & 84.5 & 92.0 & 13.4 & 19.2 & 25.1 & 37.3\\
SD-RANSAC & 176 & 102 & 148 & 110 & 10.1 & 13.8 & 17.7 & 46.2\\
Group DPCP & 25.3 & 82.2 & 74.1 & 88.0 & 21.0 & 26.0 & 30.8 & \textbf{35.5}\\
Group SFMS & 25.3 & 82.2 & 74.1 & 88.0 & 21.0 & 26.0 & 30.8 & \textbf{35.5}\\
STE & 62.6 & 90.8 & 96.8 & 92.4 & 34.6 & 36.0 & 37.4 & 41.2\\
LOTTERY & \textbf{13.0} & \textbf{77.8} & \textbf{43.0} & \textbf{83.3} & \textbf{41.6} & \textbf{43.2} & \textbf{44.7} & 40.9\\
\bottomrule
\end{tabular}
\end{table}

\begin{table}[h]
\centering\small
\caption{Detailed results, averaged over scenes (each statistic is computed per scene and averaged over the 53 scenes of ETH3D SLAM and the 12 scenes of ETH3D Stereo): median and mean rotation and translation errors in degrees (\textbf{failures count as $180^\circ$}), pose mAA in percent (except for two views, where we report rotation mAA), and the share of failures.}

\label{tab:detailed-scenes}
\begin{tabular}{@{}lcccccccc@{}}
\toprule
 & \multicolumn{2}{c}{Rotation ($\downarrow$)} & \multicolumn{2}{c}{Translation ($\downarrow$)} & \multicolumn{3}{c}{mAA ($\uparrow$)} & Failures ($\downarrow$)\\
\cmidrule(lr){2-3}\cmidrule(lr){4-5}\cmidrule(lr){6-8}
Method & median & mean & median & mean & $5^\circ$ & $10^\circ$ & $20^\circ$ & (\%)\\
\midrule
\multicolumn{9}{@{}l}{\emph{Two views (ETH3D SLAM, fundamental matrix)}}\\
RANSAC & 0.885 & 10.5 & N/A & N/A & 84.1 & 88.2 & 90.8 & 4.8\\
LO-RANSAC & 0.646 & 11.5 & N/A & N/A & 86.4 & 89.6 & 91.5 & 5.8\\
GC-RANSAC & 0.640 & 11.5 & N/A & N/A & 86.5 & 89.6 & 91.5 & 5.7\\
MAGSAC++ & 0.642 & 11.5 & N/A & N/A & 86.5 & 89.7 & 91.5 & 5.7\\
LMedS & 7.51 & 20.6 & N/A & N/A & 82.3 & 85.1 & 86.8 & 10.8\\
STE & 0.613 & 9.69 & N/A & N/A & 87.8 & 90.7 & 92.6 & \textbf{4.5}\\
LOTTERY & \textbf{0.593} & \textbf{9.60} & N/A & N/A & \textbf{88.2} & \textbf{91.0} & \textbf{92.7} & \textbf{4.5}\\
\midrule
\multicolumn{9}{@{}l}{\emph{Three views (ETH3D Stereo, trifocal tensor)}}\\
RANSAC & 19.3 & 40.4 & 33.4 & 53.0 & 53.2 & 56.0 & 58.1 & \textbf{17.8}\\
SD-RANSAC & 24.3 & 45.5 & 45.6 & 62.6 & 42.2 & 44.3 & 46.3 & \textbf{17.8}\\
Group DPCP & 21.2 & 41.6 & 32.4 & 52.9 & 53.3 & 55.7 & 57.7 & \textbf{17.8}\\
Group SFMS & 21.2 & 41.6 & 32.4 & 52.9 & 53.3 & 55.7 & 57.7 & \textbf{17.8}\\
STE & 20.9 & 41.9 & 36.2 & 55.1 & 50.0 & 52.7 & 55.0 & \textbf{17.8}\\
LOTTERY & \textbf{16.8} & \textbf{37.5} & \textbf{20.1} & \textbf{42.6} & \textbf{61.3} & \textbf{64.2} & \textbf{66.6} & \textbf{17.8}\\
\midrule
\multicolumn{9}{@{}l}{\emph{Four views (ETH3D Stereo, quadrifocal tensor)}}\\
Hartley iter. & 75.1 & 89.6 & 92.4 & 95.1 & 14.8 & 19.8 & 24.9 & \textbf{39.6}\\
RANSAC & 99.8 & 93.7 & 104 & 98.4 & 12.5 & 17.7 & 23.1 & 41.5\\
SD-RANSAC & 132 & 108 & 139 & 116 & 8.9 & 12.2 & 15.7 & 50.5\\
Group DPCP & 80.5 & 89.1 & 97.6 & 94.9 & 19.4 & 23.8 & 28.1 & \textbf{39.6}\\
Group SFMS & 80.5 & 89.1 & 97.6 & 94.9 & 19.4 & 23.8 & 28.1 & \textbf{39.6}\\
STE & 113 & 97.7 & 104 & 99.4 & 31.5 & 32.8 & 34.0 & 45.3\\
LOTTERY & \textbf{69.1} & \textbf{84.7} & \textbf{84.0} & \textbf{90.1} & \textbf{37.8} & \textbf{39.4} & \textbf{41.0} & 44.8\\
\bottomrule
\end{tabular}
\end{table}

\subsection{Ablations}
\label{sec:ablation-details}
Each variant in \Cref{tab:ablations} changes one part of LOTTERY and keeps the rest. \emph{STE + pipeline} runs the pipeline of \Cref{sec:pipeline} with STE in place of TTE, over $\gamma \in \{\frac{1}{2}, \frac{1}{4}, \frac{1}{6}, \frac{1}{8}, \frac{1}{10}\}$, as in \cite{yu2024ste}. \emph{RANSAC + refinement} refines the RANSAC estimate with step~3 of the pipeline. This is because RANSAC returns a single hypothesis, so there is nothing to select among and the only part of our pipeline that applies to it is the refinement step (step 3 in \Cref{sec:pipeline}). \emph{Select, then refine} chooses the candidate with the smallest score \eqref{eq:score} before refinement and refines only that one, as LO-RANSAC does; \emph{No refinement} returns that candidate unrefined. \emph{TME-weight ranking} ranks by TME weights, as \TTEw{} does. \emph{Fixed fraction} sets $\fsel$ to 0.5. The two initializations replace the default $\Sigma_0$ by $I_D/D$, with an arbitrary first selection, and by the scatter matrix of the inliers of RANSAC.

Fixing $\fsel=0.5$ performs almost as well as LOTTERY (for example, the median rotation error is $0.393^\circ$ against
$0.384^\circ$ for three views and $13.6^\circ$ against $13.0^\circ$ for four views), but we keep the pilot rule because it gives a rule for choosing the fraction of inliers from the data, whereas a fixed fraction has to be tuned and need not
transfer to datasets with a different fraction of inliers. The identity initialization is better than the scatter matrix of
all equations for four views (median rotation error $10.2^\circ$ against $13.0^\circ$), while the two are close for two and three views. A possible explanation is that, for $\Sigma_0=I_D/D$, all eigenvalues are equal, so the eigensolver returns an arbitrary
basis (typically the coordinate axes) and the first selection does not depend on the data, whereas the scatter matrix of
all equations is influenced by the outliers, which can bias the first selection when their fraction is large. We still
initialize with the scatter matrix, because its eigenvalues are generically distinct and the first selection is determined by the data. With the identity it is determined by how the eigensolver orders equal eigenvalues, which can differ between implementations and platforms and would make the results irreproducible.

\begin{table}[h]
\centering\small
\caption{Ablations, pooled over all camera pairs: median rotation error (rot.) and, for three and four views, median translation error (tr.) in degrees, with \textbf{failures counted as $180^\circ$}; mAA at $10^\circ$ (mAA) and share of failures (fail.) in percent.}
\label{tab:ablations}
\begin{tabular}{@{}lccccccccccc@{}}
\toprule
 & \multicolumn{3}{c}{Two views} & \multicolumn{4}{c}{Three views} & \multicolumn{4}{c}{Four views}\\
\cmidrule(lr){2-4}\cmidrule(lr){5-8}\cmidrule(l){9-12}
Variant & rot. & mAA & fail. & rot. & tr. & mAA & fail. & rot. & tr. & mAA & fail.\\
\midrule
LOTTERY & 0.516 & 90.5 & \textbf{5.3} & \textbf{0.384} & \textbf{0.757} & \textbf{62.5} & \textbf{20.9} & 13.0 & 43.0 & 43.2 & 40.9\\
\midrule
\multicolumn{12}{@{}l}{\emph{Estimator}}\\
STE + LO pipeline & 0.522 & 90.3 & \textbf{5.3}& 0.447 & 0.898 & 59.7 & \textbf{20.9} & 29.1 & 79.2 & 42.2 & 46.6\\
RANSAC + refinement only & 0.551 & 89.8 & 5.6 & 0.452 & 0.937 & 58.3 & \textbf{20.9} & 180 & 180 & 36.2 & 57.5\\
Group DPCP + refinement only & -- & -- & -- & 0.562 & 1.12 & 56.1 & \textbf{20.9} & 49.5 & 113 & 42.5 & 48.9\\
\multicolumn{12}{@{}l}{\emph{Pipeline}}\\
Select, then refine with LOTTERY  & 0.523 & 90.4 & \textbf{5.3} & 0.704 & 1.40 & 53.7 & \textbf{20.9} & 180 & 180 & 37.7 & 50.3\\
No refinement with LOTTERY & 0.541 & 90.2 & \textbf{5.3} & 11.2 & 33.8 & 30.1 & \textbf{20.9} & 57.5 & 129 & 22.2 & 48.1\\
\multicolumn{12}{@{}l}{\emph{Ranking}}\\
TME-weight ranking & 0.517 & 90.1 & \textbf{5.3} & 0.412 & 0.828 & 60.8 & \textbf{20.9} & 26.7 & 76.5 & 36.4 & 43.4\\
\multicolumn{12}{@{}l}{\emph{Selected fraction}}\\
Fixed fraction $\fsel=0.5$ & 0.515 & \textbf{90.6} & \textbf{5.3} & 0.393 & 0.777 & 62.1 & \textbf{20.9} & 13.6 & 44.7 & 42.9 & 40.9\\
\multicolumn{12}{@{}l}{\emph{Initialization}}\\
$I_D/D$ & 0.516 & \textbf{90.6} & \textbf{5.3} & 0.397 & 0.791 & 62.0 & \textbf{20.9} & \textbf{10.2} & \textbf{31.6} & \textbf{44.2} & \textbf{39.7}\\
RANSAC inliers & \textbf{0.512} & 89.8 & 5.6 & 0.401 & 0.792 & 61.6 & 22.6 & 162 & 171 & 38.3 & 49.9\\
\bottomrule
\end{tabular}
\end{table}

\subsection{Runtime}
\label{sec:runtime}
\Cref{tab:runtime} gives median runtimes on one thread of an x86-64 server CPU with 8\,GB of
memory, in MATLAB. All methods are implemented in MATLAB, except RANSAC, LO-RANSAC, GC-RANSAC and
MAGSAC++ for two views, which are compiled C++ called through MEX so that we can use the OpenCV (USAC) implementation, and LMedS, which is MATLAB's \texttt{estimateFundamentalMatrix}.

\begin{table}[h]
\centering\small
\caption{Median runtime in seconds per image pair, triplet and quadruple.}
\label{tab:runtime}
\begin{tabular}{@{}lccc@{}}
\toprule
Method & Two views & Three views & Four views\\
\midrule
RANSAC & \textbf{0.0008} & 0.282 & 0.326\\
LO-RANSAC & 0.0012 & -- & --\\
GC-RANSAC & 0.0019 & -- & --\\
MAGSAC++ & 0.0015 & -- & --\\
LMedS & 0.170 & -- & --\\
SD-RANSAC & -- & 0.264 & 0.611\\
Group DPCP & -- & \textbf{0.0683} & \textbf{0.0442}\\
Group SFMS & -- & \textbf{0.0683} & \textbf{0.0442}\\
Hartley iter. & -- & -- & 0.165\\
STE & 0.0283 & 0.399 & 2.01\\
\midrule
LOTTERY: runs of TTE and conversion to cameras & 0.114 & 0.572 & 3.87\\
LOTTERY: refinement and selection & 0.0647 & 2.87 & 1.78\\
LOTTERY: total (not parallelized) & 0.182 & 3.26 & 4.88\\
\bottomrule
\end{tabular}
\end{table}

\begin{table}[h]
\centering\small
\caption{Median and mean rotation (and translation) error (\textbf{failures count as $180^\circ$}), pooled over all camera pairs, for estimating quadrifocal tensors from trifocal tensors on ETH3D Stereo.}
\label{tab:quad-from-tri}
\begin{tabular}{@{}lcccccccc@{}}
\toprule
 & \multicolumn{2}{c}{Rotation $(\downarrow)$} & \multicolumn{2}{c}{Translation $(\downarrow)$} & \multicolumn{3}{c}{mAA $(\uparrow)$} & Failures $(\downarrow)$\\
\cmidrule(lr){2-3}\cmidrule(lr){4-5}\cmidrule(lr){6-8}
Method & median & mean & median & mean & $5^\circ$ & $10^\circ$ & $20^\circ$ & (\%)\\
\midrule
Triplets, original STE pipeline \citep{Miao_2026_CVPR} & 6.92 & 66.1 & 18.2 & 72.1 & 39.0 & 41.9 & 44.8 & 29.6\\
Triplets, LOTTERY & \textbf{0.918} & \textbf{60.2} & \textbf{2.18} & \textbf{63.7} & \textbf{49.4} & \textbf{52.0} & \textbf{54.5} & \textbf{29.6}\\
\midrule
Direct, LOTTERY & 13.0 & 77.8 & 43.0 & 83.3 & 41.6 & 43.2 & 44.7 & 40.9\\
\bottomrule
\end{tabular}
\end{table}

\subsection{Estimating quadrifocal tensors from trifocal tensors}
\Cref{tab:quad-from-tri} follows a different method of estimating quadrifocal tensors: it estimates the four trifocal
tensors of the four triplets of views,  each from its own three-view correspondences, and combines the resulting cameras into the four cameras of the quadrifocal tensor. Each triplet is solved as in the three-view experiments, either with the STE pipeline in \cite{Miao_2026_CVPR} or with LOTTERY, and yields three cameras in its own frame. Consecutive triplets share two views, so they are aligned in sequence by a homography estimated from the shared cameras. The aligned estimates of each camera, one from each of the three triplets that contain its view, are normalized to unit Frobenius norm and summed, and the poses are read from the summed cameras (scaled by the cube root of the determinant of their left $3\times 3$ block and projected onto
$\mathrm{SO}(3)$); the quadrifocal tensor follows from the four cameras. This construction, based on \citet{Miao_2026_CVPR}, does not use the four-view correspondences, so it also runs on quadruples with fewer than $8$ of them; a quadruple fails if one of its triplets has fewer than $8$ correspondences or fails.

In \Cref{tab:quad-from-tri}, building the quadrifocal tensor from trifocal tensors gives fewer failures and much lower errors than the direct estimate. Both have the same cause: three views offer more data per unknown. A triplet has a median of $56$ correspondences and a
quadruple a median of $20$, since a four-view correspondence must be
matched consistently in all four images. The triplet route therefore
fails less often: it needs eight correspondences in each of the four
triplets, whereas $35.5\%$ of the quadruples have fewer than eight
four-view correspondences. At the medians, a trifocal tensor is
constrained by $56\cdot4=224$ independent equations for $26$ unknowns,
and the quadrifocal tensor by $20\cdot16=320$ equations for $80$
unknowns, before mismatches are discounted. The linear estimate also
ignores more internal constraints for four views, $51$ against $8$. We
report the direct estimates in \Cref{sec:experiments} because they
test the estimators on the four-view equations themselves, in
dimension $81$ and with groups of $16$ vectors; for obtaining four
cameras on this data, the triplet route is the better choice.

\subsection{Additional Experiments with SuperPoint + LightGlue}
\label{sec:splg}

The main experiments use SIFT matches. Here we repeat the two- and three-view experiments with SuperPoint~\citep{detone2018superpoint}
keypoints matched by LightGlue~\citep{lindenberger2023lightglue}, a learning-based detector and matcher (SIFT is hand-crafted),
to check that the comparison does not depend on the matcher. We need a detector-based matcher because three-view
correspondences are formed by chaining pairwise matches: a point must be the same keypoint in the matches of all three pairs of
views. Detector-free matchers return pairwise matches at locations that differ from pair to pair, so these matches cannot be chained into correspondences across three views. SuperPoint extracts a single set of keypoints per image, shared by all pairs, so that such chains exist. \Cref{tab:splg_fund} gives results for estimating fundamental matrices on the ETH3D SLAM datasets.

\begin{table}[h]
\centering\small
\caption{Results for fundamental matrices with SuperPoint+LightGlue matches on ETH3D SLAM, pooled over all camera pairs, \textbf{failures counted as $180^\circ$}.}
\label{tab:splg_fund}
\begin{tabular}{@{}lcccccccc@{}}
\toprule
 & \multicolumn{2}{c}{Rotation $(\downarrow)$} & \multicolumn{2}{c}{Translation $(\downarrow)$} & \multicolumn{3}{c}{mAA $(\uparrow)$} & Failures $(\downarrow)$ \\
\cmidrule(lr){2-3}\cmidrule(lr){4-5}\cmidrule(lr){6-8}
Method & median & mean & median & mean & $5^\circ$ & $10^\circ$ & $20^\circ$ & (\%)\\
\midrule
RANSAC & 0.556 & 1.21 & N/A & N/A & 94.2 & 96.8 & 98.2 & 0.2\\
LO-RANSAC & 0.391 & 1.03 & N/A & N/A & 95.6 & 97.5 & 98.6 & 0.2\\
GC-RANSAC & \textbf{0.390} & 1.05 & N/A & N/A & 95.5 & 97.5 & 98.6 & 0.2\\
MAGSAC++ & 0.393 & 1.06 & N/A & N/A & 95.7 & 97.6 & 98.6 & 0.2\\
LMedS & 0.512 & 1.26 & N/A & N/A & 94.8 & 97.1 & 98.4 & 0.3\\
STE & 0.467 & 0.938 & N/A & N/A & 95.9 & 97.8 & 98.7 & \textbf{0.1}\\
LOTTERY & 0.399 & \textbf{0.847} & N/A & N/A & \textbf{96.5} & \textbf{98.1} & \textbf{98.9} & \textbf{0.1}\\
\bottomrule
\end{tabular}
\end{table}

With SuperPoint+LightGlue matches, only $41.9\%$ of the $28{,}119$ sampled triplets have at least $8$ loop-consistent
correspondences, the minimum we require for any method to run (the median is $125$ among those that do). The remaining
$58.1\%$ count as failures for every method. If failures are counted as $180^\circ$, as in the other tables, the pooled median
rotation and translation errors of all methods are therefore exactly $180^\circ$, the mean errors are $113^\circ$--$118^\circ$
(rotation) and $115^\circ$--$126^\circ$ (translation), and the mAA at $10^\circ$ is at most $27.3$, so the table mostly measures
how many triplets have enough correspondences, a property of the matches and not of the methods (with SIFT, $79.1\%$ of the
triplets reach this number). We therefore report \Cref{tab:splg-trifocal} on the triplets with at least $8$ correspondences
($11{,}786$ triplets, i.e.\ $35{,}358$ camera pairs). All methods return an estimate for each of them, so the comparison is
one of estimation accuracy. 

\begin{table}[h]
\centering\small
\caption{Results for trifocal tensors with SuperPoint+LightGlue matches on ETH3D Stereo, for triplets with at least $8$ correspondences ($11{,}786$ of $28{,}119$),  pooled over all camera pairs, \textbf{failures counted as $180^\circ$}.}
\label{tab:splg-trifocal}
\begin{tabular}{@{}lcccccccc@{}}
\toprule
 & \multicolumn{2}{c}{Rotation $(\downarrow)$} & \multicolumn{2}{c}{Translation $(\downarrow)$} & \multicolumn{3}{c}{mAA $(\uparrow)$} & Failures $(\downarrow)$ \\
\cmidrule(lr){2-3}\cmidrule(lr){4-5}\cmidrule(lr){6-8}
Method & median & mean & median & mean & $5^\circ$ & $10^\circ$ & $20^\circ$ & (\%)\\
\midrule
RANSAC & 1.51 & 25.2 & 3.37 & 39.3 & 45.5 & 49.8 & 53.4 & \textbf{0.0}\\
SD-RANSAC & 5.18 & 31.0 & 26.9 & 50.4 & 35.1 & 38.5 & 41.6 & \textbf{0.0}\\
Group DPCP & 0.448 & 22.3 & 0.766 & 31.1 & 58.8 & 61.3 & 63.4 & \textbf{0.0}\\
Group SFMS & 0.448 & 22.3 & 0.766 & 31.1 & 58.8 & 61.3 & 63.4 & \textbf{0.0}\\
STE & 1.27 & 25.0 & 2.50 & 37.3 & 48.2 & 51.9 & 55.2 & \textbf{0.0}\\
LOTTERY & \textbf{0.366} & \textbf{19.5} & \textbf{0.609} & \textbf{24.5} & \textbf{62.1} & \textbf{65.0} & \textbf{67.6} & \textbf{0.0}\\
\bottomrule
\end{tabular}
\end{table}

\begin{table*}
\centering\scriptsize
\setlength{\tabcolsep}{2.5pt}
\caption{Per-scene results for fundamental matrices (ETH3D SLAM, SIFT matches, $53$ scenes): median rotation error in degrees and rotation mAA@$10^\circ$ in percent, pooled over the image pairs of each scene, \textbf{failures counted as $180^\circ$}; best per row in bold, ties included.}
\label{tab:per-scene-two}
\begin{tabular}{@{}lcccccccccccccc@{}}
\toprule
 & \multicolumn{2}{c}{RANSAC} & \multicolumn{2}{c}{LO-RANSAC} & \multicolumn{2}{c}{GC-RANSAC} & \multicolumn{2}{c}{MAGSAC++} & \multicolumn{2}{c}{LMedS} & \multicolumn{2}{c}{STE} & \multicolumn{2}{c}{LOTTERY}\\
\cmidrule(lr){2-3}\cmidrule(lr){4-5}\cmidrule(lr){6-7}\cmidrule(lr){8-9}\cmidrule(lr){10-11}\cmidrule(lr){12-13}\cmidrule(lr){14-15}
Scene & med. & mAA & med. & mAA & med. & mAA & med. & mAA & med. & mAA & med. & mAA & med. & mAA\\
\midrule
cables 1 & 0.764 & 97.7 & 0.595 & 98.4 & 0.587 & 98.4 & \textbf{0.577} & 98.4 & 0.588 & \textbf{98.5} & 0.688 & 98.1 & 0.643 & 98.4\\
cables 2 & 1.35 & 89.4 & \textbf{1.27} & 91.1 & \textbf{1.27} & 90.8 & \textbf{1.27} & 90.4 & 1.36 & 91.2 & 1.35 & \textbf{91.5} & 1.38 & 91.1\\
cables 3 & 1.17 & 91.2 & 0.901 & 93.7 & \textbf{0.852} & \textbf{94.0} & 0.909 & 93.5 & 1.08 & 92.4 & 0.912 & 93.2 & 0.936 & \textbf{94.0}\\
camera shake 1 & 1.27 & 75.3 & 1.24 & 77.2 & 1.25 & 77.4 & 1.29 & 78.0 & 1.27 & 73.8 & \textbf{1.00} & \textbf{81.2} & 1.07 & 78.1\\
camera shake 2 & 1.67 & 66.2 & 1.55 & 70.1 & 1.54 & 70.2 & 1.44 & 71.2 & 2.06 & 57.2 & 1.37 & \textbf{71.5} & \textbf{1.33} & 70.7\\
camera shake 3 & 2.05 & 57.6 & 1.81 & \textbf{61.4} & 1.81 & 61.1 & \textbf{1.77} & 61.0 & 3.24 & 50.0 & 1.84 & 60.7 & 1.82 & 60.3\\
ceiling 1 & 0.804 & 77.1 & 0.739 & 79.0 & 0.743 & 79.1 & 0.729 & 79.8 & 0.858 & 69.7 & 0.688 & 80.1 & \textbf{0.677} & \textbf{81.9}\\
ceiling 2 & 0.785 & 69.3 & 0.731 & 72.9 & 0.730 & 73.0 & 0.727 & 72.9 & 0.791 & 61.4 & \textbf{0.675} & 72.7 & 0.687 & \textbf{74.0}\\
desk 3 & 0.827 & 94.1 & 0.476 & 96.4 & 0.464 & 96.5 & 0.507 & 96.4 & 0.481 & 95.5 & 0.426 & 96.5 & \textbf{0.399} & \textbf{97.2}\\
desk changing 1 & 0.683 & 95.5 & 0.569 & 96.2 & 0.569 & 96.2 & 0.586 & 96.0 & 0.522 & 95.3 & 0.534 & 96.7 & \textbf{0.502} & \textbf{97.1}\\
einstein 1 & 0.608 & 95.8 & 0.538 & 96.4 & 0.532 & 96.7 & 0.528 & 96.7 & \textbf{0.471} & 96.3 & 0.535 & 96.2 & 0.475 & \textbf{98.2}\\
einstein 2 & 0.648 & 94.1 & 0.573 & 95.3 & 0.573 & 95.3 & 0.571 & 95.4 & 0.537 & 94.0 & \textbf{0.527} & 95.8 & 0.537 & \textbf{96.3}\\
einstein dark & 4.12 & 49.8 & 1.49 & 55.4 & 1.49 & 55.2 & 1.40 & 55.7 & 180 & 44.1 & 1.23 & 57.9 & \textbf{1.13} & \textbf{58.8}\\
einstein flashlight & 0.969 & 56.8 & 0.869 & 57.6 & 0.811 & 57.8 & 0.806 & 57.8 & 0.922 & 55.5 & \textbf{0.707} & 58.7 & 0.732 & \textbf{59.0}\\
einstein global light changes 1 & 0.808 & 75.8 & 0.650 & 79.9 & 0.649 & 79.8 & 0.666 & 79.3 & 0.826 & 62.8 & 0.725 & 81.4 & \textbf{0.643} & \textbf{81.9}\\
einstein global light changes 2 & 0.624 & 97.8 & 0.495 & 99.1 & 0.473 & 99.4 & 0.475 & 99.3 & 0.439 & 99.1 & \textbf{0.424} & \textbf{99.6} & 0.444 & 99.5\\
einstein global light changes 3 & 0.702 & 72.1 & 0.596 & 72.5 & 0.592 & 72.5 & 0.600 & 72.7 & 0.643 & 65.3 & \textbf{0.550} & 75.2 & 0.551 & \textbf{75.8}\\
kidnap 1 & 0.478 & 97.7 & 0.357 & \textbf{98.4} & 0.353 & \textbf{98.4} & 0.368 & 98.3 & 0.350 & 98.2 & 0.358 & \textbf{98.4} & \textbf{0.342} & \textbf{98.4}\\
kidnap dark & 1.20 & 72.2 & 1.29 & 75.8 & 1.14 & 76.3 & 1.05 & 76.6 & 5.47 & 47.4 & \textbf{0.959} & 80.8 & 0.977 & \textbf{81.6}\\
large loop 1 & 0.583 & 88.8 & 0.566 & 88.6 & 0.562 & 88.8 & 0.566 & 88.7 & 0.543 & 86.8 & \textbf{0.512} & \textbf{90.2} & 0.545 & \textbf{90.2}\\
mannequin 1 & 0.708 & 94.1 & 0.613 & 94.9 & 0.614 & 95.1 & 0.599 & 94.5 & 0.676 & 88.9 & 0.562 & 96.6 & \textbf{0.551} & \textbf{97.1}\\
mannequin 3 & 0.673 & 90.2 & 0.604 & 90.0 & 0.598 & 90.0 & 0.595 & 90.2 & 0.635 & 81.7 & 0.557 & \textbf{94.8} & \textbf{0.546} & 93.7\\
mannequin 4 & 0.331 & 95.9 & 0.299 & 94.4 & 0.300 & 94.3 & 0.277 & 95.2 & 0.274 & 92.8 & 0.272 & \textbf{97.3} & \textbf{0.268} & 97.2\\
mannequin 5 & 0.537 & 83.7 & 0.494 & 83.3 & 0.502 & 83.5 & 0.506 & 82.9 & 0.565 & 75.8 & 0.486 & 86.9 & \textbf{0.471} & \textbf{87.8}\\
mannequin 7 & 0.856 & 87.5 & 0.862 & 86.6 & 0.850 & 87.0 & 0.833 & 87.1 & 0.890 & 83.7 & 0.768 & 91.0 & \textbf{0.760} & \textbf{91.3}\\
mannequin face 1 & 0.414 & 97.0 & 0.271 & 97.9 & 0.255 & 97.9 & 0.277 & 97.4 & 0.224 & 98.3 & \textbf{0.175} & 98.5 & 0.250 & \textbf{98.7}\\
mannequin face 2 & 0.433 & 97.4 & 0.361 & 98.3 & 0.353 & 98.4 & 0.366 & 98.1 & 0.305 & 98.4 & \textbf{0.273} & \textbf{99.1} & 0.302 & 98.9\\
mannequin face 3 & 0.767 & 83.9 & 0.519 & 87.2 & 0.514 & 87.4 & 0.563 & 87.9 & 0.568 & 81.0 & \textbf{0.402} & \textbf{89.7} & 0.488 & 89.1\\
mannequin head & 1.08 & 84.0 & 0.960 & 84.9 & 0.976 & 84.9 & 0.915 & 85.4 & 1.07 & 80.6 & 0.908 & 85.8 & \textbf{0.878} & \textbf{86.3}\\
motion 1 & 0.499 & 97.2 & 0.453 & 97.8 & 0.450 & 97.7 & 0.459 & 97.9 & 0.431 & 98.0 & \textbf{0.412} & \textbf{98.3} & 0.429 & 98.2\\
planar 2 & 0.530 & 99.6 & 0.159 & 99.9 & 0.160 & 99.9 & \textbf{0.157} & 99.9 & 0.235 & \textbf{100.0} & 0.329 & 99.9 & 0.223 & 99.9\\
planar 3 & 0.450 & 99.7 & 0.148 & \textbf{99.8} & \textbf{0.147} & \textbf{99.8} & 0.152 & \textbf{99.8} & 0.254 & \textbf{99.8} & 0.282 & \textbf{99.8} & 0.229 & \textbf{99.8}\\
plant 1 & 1.06 & 92.5 & 0.503 & 97.6 & 0.550 & 97.2 & 0.540 & 97.9 & 0.776 & 95.5 & 0.500 & \textbf{98.3} & \textbf{0.433} & \textbf{98.3}\\
plant 2 & 0.609 & 98.4 & 0.188 & 99.6 & 0.216 & 99.5 & 0.277 & 99.2 & 0.235 & \textbf{99.9} & \textbf{0.154} & 99.5 & 0.180 & \textbf{99.9}\\
plant 3 & 0.827 & 95.0 & 0.554 & 97.9 & 0.565 & 97.6 & \textbf{0.539} & 98.1 & 0.602 & 97.1 & 0.717 & 97.7 & 0.584 & \textbf{98.5}\\
plant 4 & 0.569 & 97.9 & 0.220 & 99.5 & 0.199 & 99.6 & 0.277 & 99.4 & 0.316 & 99.6 & \textbf{0.176} & 99.5 & 0.212 & \textbf{99.7}\\
plant 5 & 0.762 & 96.4 & 0.423 & \textbf{98.5} & 0.423 & \textbf{98.5} & 0.485 & 97.9 & 0.479 & 98.2 & 0.441 & 97.3 & \textbf{0.419} & \textbf{98.5}\\
plant scene 1 & 0.773 & 87.2 & 0.643 & 88.8 & 0.623 & 88.8 & 0.629 & 88.8 & 0.768 & 75.1 & 0.655 & 92.2 & \textbf{0.605} & \textbf{92.5}\\
plant scene 2 & 0.398 & 97.0 & 0.362 & 95.3 & 0.363 & 95.4 & 0.363 & 95.1 & 0.406 & 93.3 & 0.362 & \textbf{99.1} & \textbf{0.347} & 98.8\\
plant scene 3 & 0.733 & 95.6 & 0.719 & 96.1 & 0.735 & 95.9 & 0.724 & 95.8 & \textbf{0.654} & 96.2 & 0.802 & 96.0 & 0.697 & \textbf{96.5}\\
reflective 1 & 0.683 & 94.0 & 0.694 & 93.2 & 0.690 & 93.2 & 0.707 & 93.1 & 0.637 & 94.3 & 0.632 & \textbf{95.6} & \textbf{0.629} & 95.3\\
repetitive & 0.653 & 85.5 & 0.494 & 86.8 & 0.486 & 86.9 & 0.487 & 87.0 & \textbf{0.433} & 81.2 & 0.442 & 88.1 & 0.443 & \textbf{88.4}\\
sfm bench & 0.956 & 90.8 & 0.619 & 93.7 & \textbf{0.612} & \textbf{94.4} & 0.622 & 94.0 & 0.617 & 92.4 & 0.937 & 90.7 & 0.676 & 93.2\\
sfm garden & 0.647 & 94.8 & 0.408 & 95.2 & 0.396 & 94.9 & 0.412 & 95.2 & 0.192 & 94.4 & 0.213 & 96.9 & \textbf{0.173} & \textbf{97.1}\\
sfm house loop & 0.248 & 97.1 & 0.186 & 96.9 & 0.185 & 96.7 & 0.203 & 96.7 & 0.108 & 96.9 & 0.0885 & \textbf{97.7} & \textbf{0.0858} & \textbf{97.7}\\
sfm lab room 1 & 0.506 & 94.2 & 0.468 & 95.0 & 0.485 & 94.9 & 0.466 & 95.2 & 0.505 & 89.5 & \textbf{0.333} & \textbf{96.7} & 0.422 & 95.2\\
sfm lab room 2 & 0.580 & 95.5 & 0.572 & 91.6 & 0.530 & 91.3 & 0.553 & 92.9 & 0.561 & 90.7 & \textbf{0.481} & 95.6 & 0.496 & \textbf{96.8}\\
sofa 1 & 4.49 & 49.0 & 1.47 & 61.8 & 1.47 & 61.8 & 1.51 & 61.9 & 180 & 13.5 & 1.38 & 63.8 & \textbf{1.24} & \textbf{65.6}\\
table 3 & 0.336 & 99.8 & 0.263 & \textbf{99.9} & 0.263 & \textbf{99.9} & 0.258 & \textbf{99.9} & \textbf{0.235} & \textbf{99.9} & 0.269 & \textbf{99.9} & 0.237 & \textbf{99.9}\\
table 4 & 0.313 & 99.8 & 0.225 & \textbf{99.9} & 0.225 & \textbf{99.9} & 0.228 & \textbf{99.9} & \textbf{0.207} & \textbf{99.9} & 0.232 & \textbf{99.9} & 0.221 & \textbf{99.9}\\
table 7 & 0.550 & 98.2 & 0.487 & 98.2 & 0.482 & 98.1 & 0.492 & 98.1 & 0.471 & 98.0 & 0.485 & 98.8 & \textbf{0.446} & \textbf{98.9}\\
vicon light 1 & 0.940 & 94.2 & 0.876 & 95.5 & 0.871 & 95.5 & \textbf{0.869} & 95.5 & 0.884 & 95.1 & 0.912 & \textbf{96.1} & 0.898 & 96.0\\
vicon light 2 & 0.865 & 94.8 & 0.801 & 95.8 & 0.802 & 96.1 & 0.794 & 96.0 & 0.780 & 95.5 & 0.790 & \textbf{96.4} & \textbf{0.759} & 96.3\\
\midrule
Scene average & 0.885 & 88.2 & 0.646 & 89.6 & 0.640 & 89.6 & 0.642 & 89.7 & 7.51 & 85.1 & 0.613 & 90.7 & \textbf{0.593} & \textbf{91.0}\\
\bottomrule
\end{tabular}
\end{table*}

\begin{table*}
\centering\scriptsize
\setlength{\tabcolsep}{2.5pt}
\caption{Per-scene results for trifocal tensors (ETH3D Stereo, loop-consistent SIFT matches): median rotation error (rot.) and median translation-direction error (tr.) in degrees and pose mAA@$10^\circ$ in percent, pooled over the camera pairs of each scene, \textbf{failures counted as $180^\circ$}; best per row in bold, ties included.}
\label{tab:per-scene-three}
\begin{tabular}{@{}lcccccccccccccccccc@{}}
\toprule
 & \multicolumn{3}{c}{RANSAC} & \multicolumn{3}{c}{SD-RANSAC} & \multicolumn{3}{c}{Group DPCP} & \multicolumn{3}{c}{Group SFMS} & \multicolumn{3}{c}{STE} & \multicolumn{3}{c}{LOTTERY}\\
\cmidrule(lr){2-4}\cmidrule(lr){5-7}\cmidrule(lr){8-10}\cmidrule(lr){11-13}\cmidrule(lr){14-16}\cmidrule(lr){17-19}
Scene & rot. & tr. & mAA@$10^\circ$ & rot. & tr. & mAA@$10^\circ$ & rot. & tr. & mAA@$10^\circ$ & rot. & tr. & mAA@$10^\circ$ & rot. & tr. & mAA@$10^\circ$ & rot. & tr. & mAA@$10^\circ$\\
\midrule
courtyard & 20.6 & 86.0 & 31.4 & 29.4 & 100 & 25.0 & 24.0 & 95.1 & 29.9 & 24.0 & 95.1 & 29.9 & 25.4 & 86.1 & 28.8 & \textbf{3.39} & \textbf{6.47} & \textbf{47.7}\\
delivery area & 0.273 & 0.812 & 73.4 & 0.417 & 1.22 & 58.5 & 0.172 & 0.661 & 71.6 & 0.172 & 0.661 & 71.6 & 0.214 & 0.703 & 73.1 & \textbf{0.123} & \textbf{0.430} & \textbf{82.6}\\
electro & 0.315 & 1.00 & 63.6 & 0.628 & 2.22 & 52.8 & 0.268 & 0.837 & 64.1 & 0.268 & 0.837 & 64.1 & 0.395 & 1.44 & 58.2 & \textbf{0.225} & \textbf{0.694} & \textbf{70.6}\\
facade & 0.216 & 0.502 & 62.9 & 0.366 & 0.772 & 56.2 & 0.202 & 0.441 & 60.6 & 0.202 & 0.441 & 60.6 & 0.248 & 0.557 & 62.0 & \textbf{0.132} & \textbf{0.337} & \textbf{69.9}\\
kicker & 0.725 & 1.25 & 63.7 & 2.41 & 5.89 & 46.8 & 0.452 & 0.942 & 64.6 & 0.452 & 0.942 & 64.6 & 0.711 & 1.34 & 60.3 & \textbf{0.338} & \textbf{0.690} & \textbf{72.1}\\
meadow & 24.8 & 119 & 20.7 & 50.8 & 105 & 13.7 & 47.1 & 103 & 19.1 & 47.1 & 103 & 19.1 & 34.1 & 122 & 15.7 & \textbf{15.0} & \textbf{46.6} & \textbf{34.0}\\
office & 0.677 & 2.84 & 51.7 & 5.22 & 47.1 & 29.6 & \textbf{0.417} & \textbf{1.90} & 56.8 & \textbf{0.417} & \textbf{1.90} & 56.8 & 1.83 & 9.77 & 43.0 & 0.541 & 2.15 & \textbf{57.1}\\
pipes & 3.35 & 8.58 & 45.3 & 13.9 & 81.8 & 27.1 & 1.81 & 5.37 & 47.1 & 1.81 & 5.37 & 47.1 & 7.87 & 31.2 & 40.3 & \textbf{1.41} & \textbf{2.97} & \textbf{53.1}\\
relief & 0.204 & 0.195 & 99.8 & 0.184 & 0.181 & 96.8 & 0.150 & 0.144 & 94.8 & 0.150 & 0.144 & 94.8 & 0.151 & 0.161 & \textbf{100.0} & \textbf{0.141} & \textbf{0.137} & \textbf{100.0}\\
relief 2 & \textbf{180} & \textbf{180} & 29.2 & \textbf{180} & \textbf{180} & 23.2 & \textbf{180} & \textbf{180} & 29.8 & \textbf{180} & \textbf{180} & 29.8 & \textbf{180} & \textbf{180} & 27.4 & \textbf{180} & \textbf{180} & \textbf{31.9}\\
terrace & 0.212 & 0.699 & 68.4 & 0.287 & 1.17 & 56.9 & 0.174 & 0.536 & 70.8 & 0.174 & 0.536 & 70.8 & 0.219 & 0.755 & 66.9 & \textbf{0.147} & \textbf{0.440} & \textbf{81.7}\\
terrains & 0.420 & 0.520 & 61.5 & 8.24 & 21.0 & 45.1 & 0.422 & 0.469 & 59.7 & 0.422 & 0.469 & 59.7 & 0.629 & 0.839 & 56.6 & \textbf{0.240} & \textbf{0.302} & \textbf{69.7}\\
\midrule
Scene average & 19.3 & 33.4 & 56.0 & 24.3 & 45.6 & 44.3 & 21.2 & 32.4 & 55.7 & 21.2 & 32.4 & 55.7 & 20.9 & 36.2 & 52.7 & \textbf{16.8} & \textbf{20.1} & \textbf{64.2}\\
\bottomrule
\end{tabular}
\end{table*}

\begin{table*}
\centering\scriptsize
\setlength{\tabcolsep}{1.2pt}
\caption{Per-scene results for quadrifocal tensors (ETH3D Stereo, loop-consistent SIFT matches): median rotation error (rot.) and median translation-direction error (tr.) in degrees and pose mAA@$10^\circ$ in percent, pooled over the camera pairs of each scene, \textbf{failures counted as $180^\circ$}; best per row in bold, ties included.}
\label{tab:per-scene-four}
\begin{tabular}{@{}lccccccccccccccccccccc@{}}
\toprule
 & \multicolumn{3}{c}{Hartley iter.} & \multicolumn{3}{c}{RANSAC} & \multicolumn{3}{c}{SD-RANSAC} & \multicolumn{3}{c}{Group DPCP} & \multicolumn{3}{c}{Group SFMS} & \multicolumn{3}{c}{STE} & \multicolumn{3}{c}{LOTTERY}\\
\cmidrule(lr){2-4}\cmidrule(lr){5-7}\cmidrule(lr){8-10}\cmidrule(lr){11-13}\cmidrule(lr){14-16}\cmidrule(lr){17-19}\cmidrule(lr){20-22}
Scene & rot. & tr. & mAA@$10^\circ$ & rot. & tr. & mAA@$10^\circ$ & rot. & tr. & mAA@$10^\circ$ & rot. & tr. & mAA@$10^\circ$ & rot. & tr. & mAA@$10^\circ$ & rot. & tr. & mAA@$10^\circ$ & rot. & tr. & mAA@$10^\circ$\\
\midrule
courtyard & \textbf{180} & \textbf{180} & 2.4 & \textbf{180} & \textbf{180} & 1.3 & \textbf{180} & \textbf{180} & 0.8 & \textbf{180} & \textbf{180} & 2.4 & \textbf{180} & \textbf{180} & 2.4 & \textbf{180} & \textbf{180} & 6.2 & \textbf{180} & \textbf{180} & \textbf{12.0}\\
delivery area & 10.2 & 25.3 & 21.3 & 9.92 & 35.2 & 17.7 & 18.0 & 83.6 & 10.0 & 8.06 & 15.5 & 29.4 & 8.06 & 15.5 & 29.4 & 3.74 & 8.77 & 44.7 & \textbf{0.364} & \textbf{1.14} & \textbf{58.7}\\
electro & 17.0 & 43.6 & 27.0 & 24.2 & 61.1 & 21.6 & 178 & 165 & 13.2 & 23.8 & 69.7 & 23.6 & 23.8 & 69.7 & 23.6 & 64.9 & 80.2 & 33.5 & \textbf{12.3} & \textbf{37.1} & \textbf{42.4}\\
facade & 46.9 & 77.2 & 27.2 & 70.8 & 115 & 22.8 & 180 & 180 & 18.6 & 35.1 & 95.8 & 28.0 & 35.1 & 95.8 & 28.0 & 154 & 101 & 38.4 & \textbf{10.6} & \textbf{38.4} & \textbf{46.5}\\
kicker & 38.3 & 88.1 & 11.0 & 161 & 123 & 7.1 & 177 & 159 & 3.4 & 42.7 & 96.7 & 11.4 & 42.7 & 96.7 & 11.4 & 175 & 126 & 27.4 & \textbf{19.4} & \textbf{44.0} & \textbf{38.3}\\
meadow & \textbf{180} & \textbf{180} & 0.0 & \textbf{180} & \textbf{180} & 0.0 & \textbf{180} & \textbf{180} & 0.0 & \textbf{180} & \textbf{180} & 0.1 & \textbf{180} & \textbf{180} & 0.1 & \textbf{180} & \textbf{180} & 0.4 & \textbf{180} & \textbf{180} & \textbf{5.5}\\
office & \textbf{37.4} & \textbf{92.9} & 16.2 & 172 & 112 & 12.3 & 180 & 180 & 3.2 & 108 & 113 & 13.2 & 108 & 113 & 13.2 & 178 & 133 & 19.2 & 48.2 & 128 & \textbf{25.3}\\
pipes & \textbf{180} & \textbf{180} & 10.5 & \textbf{180} & \textbf{180} & 17.0 & \textbf{180} & \textbf{180} & 3.1 & \textbf{180} & \textbf{180} & 18.9 & \textbf{180} & \textbf{180} & 18.9 & \textbf{180} & \textbf{180} & 22.5 & \textbf{180} & \textbf{180} & \textbf{23.5}\\
relief & 3.94 & 3.59 & 43.4 & 3.23 & 3.46 & 47.4 & 3.47 & 3.33 & 46.3 & 1.02 & 0.969 & 77.3 & 1.02 & 0.969 & 77.3 & 0.145 & 0.143 & 99.0 & \textbf{0.142} & \textbf{0.142} & \textbf{99.4}\\
relief 2 & \textbf{180} & \textbf{180} & 9.3 & \textbf{180} & \textbf{180} & 9.3 & \textbf{180} & \textbf{180} & 7.6 & \textbf{180} & \textbf{180} & 10.3 & \textbf{180} & \textbf{180} & 10.3 & \textbf{180} & \textbf{180} & 13.1 & \textbf{180} & \textbf{180} & \textbf{14.8}\\
terrace & 2.30 & 5.57 & 44.5 & 3.95 & 9.73 & 36.4 & 11.0 & 61.9 & 23.9 & 2.35 & 6.04 & 44.9 & 2.35 & 6.04 & 44.9 & 0.252 & 1.72 & 56.1 & \textbf{0.174} & \textbf{0.951} & \textbf{63.5}\\
terrains & 25.8 & 53.2 & 24.3 & 31.6 & 70.7 & 19.8 & 123 & 119 & 16.5 & 24.7 & 53.7 & 25.6 & 24.7 & 53.7 & 25.6 & 63.3 & 84.9 & 32.7 & \textbf{18.4} & \textbf{38.1} & \textbf{43.5}\\
\midrule
Scene average & 75.1 & 92.4 & 19.8 & 99.8 & 104 & 17.7 & 132 & 139 & 12.2 & 80.5 & 97.6 & 23.8 & 80.5 & 97.6 & 23.8 & 113 & 104 & 32.8 & \textbf{69.1} & \textbf{84.0} & \textbf{39.4}\\
\bottomrule
\end{tabular}
\end{table*}

\subsection{Synthetic Experiments}

\begin{figure*}[h]
\centering
\includegraphics[width=\textwidth]{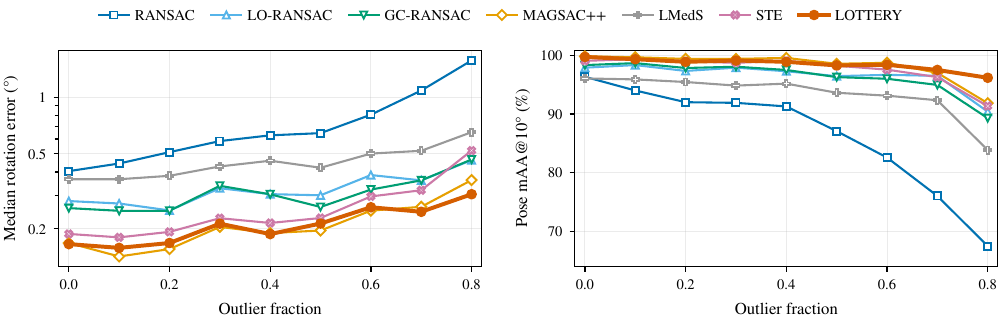}
\caption{Synthetic experiments with realistic (mixed) outliers, two views: median rotation error (left, log scale) and
pose mAA at $10^\circ$ (right) against the outlier fraction, pooled over the $180$ image pairs of the $12$ scenes of each
outlier fraction; \textbf{failures count as $180^\circ$.}}
\label{fig:sim-mixed-two}
\end{figure*}

\begin{figure*}
\centering
\includegraphics[width=\textwidth]{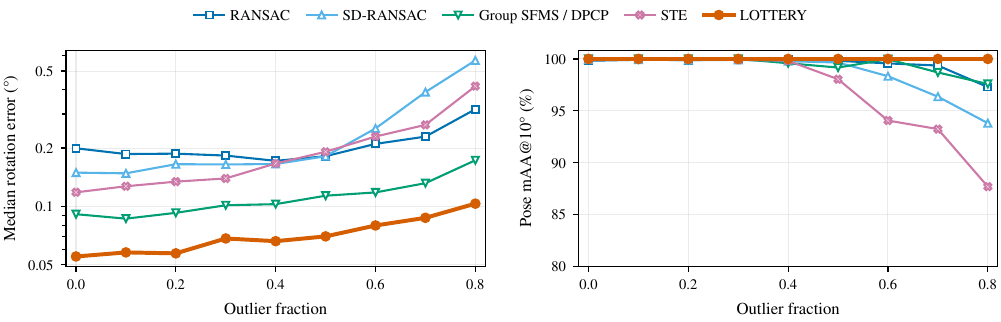}
\caption{Synthetic experiments with realistic (mixed) outliers, three views: median rotation error (left, log scale) and
pose mAA at $10^\circ$ (right) against the outlier fraction, pooled over the $720$ camera pairs of the $240$ triplets
of each outlier fraction; \textbf{failures count as $180^\circ$}. Group SFMS coincides with group DPCP and is drawn as one curve.}
\label{fig:sim-mixed-three}
\end{figure*}

\begin{figure*}[t]
\centering
\includegraphics[width=\textwidth]{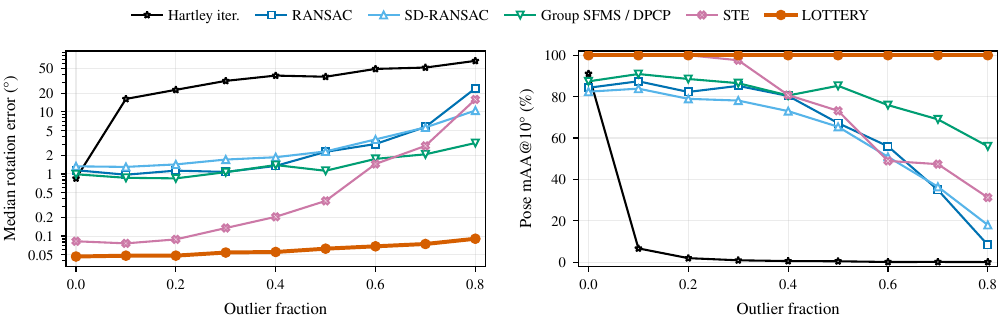}
\caption{Synthetic experiments with realistic (mixed) outliers, four views: median rotation error (left, log scale) and
pose mAA at $10^\circ$ (right) against the outlier fraction, pooled over the $1{,}080$ camera pairs of the $180$
quadruples of each outlier fraction; \textbf{failures count as $180^\circ$}. Group SFMS coincides with group DPCP and is drawn
as one curve.}
\label{fig:sim-mixed-four}
\end{figure*}

Each scene has six cameras with a focal length of
$1200$\,px and images of $1600\times1200$\,px, placed on a $60^\circ$ arc of radius $5$ around a box
$[-2,2]\times[-1.5,1.5]\times[-2,2]$ of 3D points and looking at its centre (camera heights uniform in $[-0.6,0.6]$,
roll uniform in $[-5^\circ,5^\circ]$, viewing target perturbed by $\mathcal{N}(0,0.2^2)$ per coordinate). Each scene has
$150$ points that are visible in all six images, at least $10$\,px from the border, and cover about $80\%$ of every
image. Every point is a track observed in all images. Inliers are perturbed by Gaussian noise with a standard deviation
of $1$\,px. Outliers are assigned per track, so that they are consistent across image pairs and pass the loop-consistency
check, as real outliers do: a \emph{partial} outlier has one view replaced by a uniformly random image point, a
\emph{near miss} has Gaussian noise of $8$\,px in every view, and a \emph{gross} outlier consists of uniformly random
points in all views. We vary the outlier fraction from $0$ to
$0.8$ in steps of $0.1$, with $12$ random scenes per fraction. A scene yields $15$ image pairs, $20$ triplets and $15$
quadruples, so every fraction is evaluated on $180$ image pairs, $240$ triplets ($720$ camera pairs) and $180$
quadruples ($1{,}080$ camera pairs). The metrics are pooled over camera pairs, with failures counted as $180^\circ$
(\Cref{fig:sim-mixed-two,fig:sim-mixed-three,fig:sim-mixed-four}).

\end{document}